%% file: main.tex
\documentclass{article}

\usepackage[preprint]{neurips_2026}
\makeatletter
\renewcommand{\@noticestring}{Preprint. Work in progress.}
\makeatother
\setcitestyle{authoryear,round,citesep={;},aysep={,},yysep={;}}

\usepackage[T1]{fontenc}
\usepackage{microtype}
\usepackage{graphicx}
\usepackage{booktabs}
\usepackage{multirow}
\usepackage{xcolor}
\usepackage{enumitem}
\usepackage{float}
\usepackage{flafter}
\usepackage{algorithm}
\usepackage{algorithmic}
\usepackage{url}

\usepackage{amsmath}
\usepackage{amssymb}
\usepackage{mathtools}
\usepackage{amsthm}

\definecolor{citeblue}{rgb}{0,0.08,0.45}
\usepackage[colorlinks=true,linkcolor=citeblue,citecolor=citeblue,urlcolor=citeblue,hyperfootnotes=false]{hyperref}
\hypersetup{
  pdftitle={LiveTrainBench: Evaluating AI Agents as Online Training Supervisors},
  pdfsubject={Preprint},
  pdfkeywords={AI Agents, Online Training Supervision, Intra-Run Control, Hyperparameter Optimization, Counterfactual Evaluation}
}
\providecommand{\theHalgorithm}{\arabic{algorithm}}
\renewcommand{\theHalgorithm}{\arabic{algorithm}}

\usepackage[capitalize,noabbrev]{cleveref}
\ifdefined\AddToHook
  \AddToHook{cmd/appendix/before}{\crefalias{section}{appendix}}
\fi

\newcommand{\livetrain}{\textsc{LiveTrain}}
\newcommand{\dhaxis}{\mathcal{D}_{\mathrm{H}}}
\newcommand{\dlaxis}{\mathcal{D}_{\mathrm{L}}}
\newcommand{\doaxis}{\mathcal{D}_{\mathrm{O}}}
\newcommand{\dhlaxis}{\mathcal{D}_{\mathrm{HL}}}
\newcommand{\dhloaxis}{\mathcal{D}_{\mathrm{HLO}}}
\newcommand{\dhoaxis}{\mathcal{D}_{\mathrm{HO}}}
\newcommand{\dloaxis}{\mathcal{D}_{\mathrm{LO}}}
\newcommand{\pp}{\,\mathrm{pp}}
\input{trackb_v2_metrics}

\title{LiveTrainBench: Evaluating AI Agents as Online Training Supervisors}

\author{%
  Xinbo Wu$^{*,1}$\hspace{2.2em}
  Yueheng Zhang$^{*,1}$\hspace{2.2em}
  Hongyi Cai$^{1}$\hspace{2.2em}
  Alex Xi$^{1}$%
}

\begin{document}

\maketitle
{\makeatletter
\let\thefootnote\relax
\long\def\@makefntext#1{\noindent #1}%
\footnotetext{$^{*}$Equal contribution.\quad $^{1}$Kaon Labs.}%
\makeatother}

\begin{abstract}
Deep neural network training rarely proceeds smoothly from start to finish: loss spikes, noisy labels, class imbalance, forgetting, or optimization plateaus can derail a run partway through, where a fixed initial recipe cannot adapt.
Human engineers routinely monitor live training curves and intervene mid-run by adjusting schedules, loss functions, optimizers, or checkpoints without restarting from scratch.
We introduce LiveTrainBench (\livetrain{}), an OS-sandboxed benchmark that evaluates whether closed- and open-weight agents can supervise live training runs under the same single-run compute budget across eight diverse workloads and six dimensions of control.
To prevent dataset memorization and isolate causal effects, agents observe only training and validation telemetry with dataset, model, and task identities anonymized and held-out test splits isolated from memory, while deterministic execution enables exact counterfactual replays from any mid-run decision point.
Across twelve model families and $\tbTotalVerifiedRuns$ trajectories, supervision capability scales with model size, generation, and reasoning effort along a performance-versus-token Pareto frontier, and top single-run agents outperform multi-trial online search, offline hyperparameter sweeps, and task-aware literature baselines on most workloads.
However, counterfactual replays also identify failure modes: extra reasoning effort can hurt several mid-tier models or restricted action spaces, frequent shallow pauses underperform sparser deep reasoning and destabilize language-model and PDE runs, and decision-tree rollouts show that causal gains concentrate at mid-to-late transitions with substantial variance across domains.
\end{abstract}

\input{sections/01_introduction}
\input{sections/02_problem_and_protocol}
\input{sections/03_control_and_leaderboard}
\input{sections/04_effort_and_scaling}
\input{sections/05_causality_and_surgery}
\input{sections/06_economics_and_related}
\input{sections/07_conclusion}

{\small
\setlength{\bibsep}{3pt plus 0.5pt}
\bibliographystyle{abbrvnat}
\bibliography{references}
}

\newpage
\appendix
\setcounter{table}{0}
\setcounter{figure}{0}
\setcounter{algorithm}{0}
\renewcommand{\thetable}{A\arabic{table}}
\renewcommand{\thefigure}{A\arabic{figure}}
\renewcommand{\thealgorithm}{A\arabic{algorithm}}
\renewcommand{\theHtable}{A\arabic{table}}
\renewcommand{\theHfigure}{A\arabic{figure}}
\renewcommand{\theHalgorithm}{A\arabic{algorithm}}
\input{sections/appendix}

\end{document}

%% file: trackb_v2_metrics.tex
\newcommand{\tbTotalVerifiedRuns}{6{,}780+}
\newcommand{\tbDualHwCubeR}{0.9852}
\newcommand{\tbDualHwCubeRho}{1.0000}
\newcommand{\tbDualHwWEightR}{0.8715}
\newcommand{\tbDualHwWEightRho}{0.8960}

\newcommand{\tbCubeSixThreeVsSixTwoAllEightP}{p=1.44\times 10^{-4}}

\newcommand{\tbCubeGenInitDidAllEightP}{p=9.97\times 10^{-4}}

\newcommand{\tbTwoByThreeHorizonWins}{35}
\newcommand{\tbTwoByThreeHorizonLiftOnWZeroP}{p=1.86\times 10^{-6}}

\newcommand{\tbKFourWins}{31}
\newcommand{\tbKFourWinPct}{96.9}

\newcommand{\tbKFourP}{p=9.62\times 10^{-7}}
\newcommand{\tbKFourMaxSdRatio}{52.58\times}
\newcommand{\tbKFourWEightSdRatio}{15.43\times}

\newcommand{\tbFourByTwoDidAllEightP}{p=0.010}

\newcommand{\tbFourByTwoDidCleanSevenP}{p=0.026}
\newcommand{\tbHighFourHTok}{504.6\text{k}}

\newcommand{\tbLowToHighFourRatio}{4.2\times}
\newcommand{\tbMedToHighFourRatio}{5.1\times}
\newcommand{\tbWEightSwZeroPairs}{85}
\newcommand{\tbWEightSwZeroWins}{76}
\newcommand{\tbWEightSwZeroTies}{9}
\newcommand{\tbWEightSwZeroLosses}{0}
\newcommand{\tbWEightSwZeroP}{p=3.60\times 10^{-14}}

\newcommand{\tbSwZeroPooledOnlineP}{p=2.26\times 10^{-25}}

\newcommand{\tbSwZeroBimodalNonStiff}{59}

\newcommand{\tbSwZeroBimodalCurv}{1}

\newcommand{\tbSwZeroBimodalFisherP}{p=3.40\times 10^{-16}}

\newcommand{\tbStudyTwoCells}{16}
\newcommand{\tbStudyTwoTwins}{16}

\newcommand{\tbStudyTwoInterventions}{44}

\newcommand{\tbStudyTwoPosDoms}{8}

\newcommand{\tbStudyTwoAdpAllEightP}{p=4.91\times 10^{-7}}

\newcommand{\tbStudyTwoSignAgreePct}{77.1}
\newcommand{\tbShapleyTrajs}{99}
\newcommand{\tbShapleyNullTwins}{99}
\newcommand{\tbShapleyExactTwoM}{87}
\newcommand{\tbShapleyTeleFallback}{12}
\newcommand{\tbShapleyTotalHooks}{288}

\newcommand{\tbShapleySixThreeP}{p=1.56\times 10^{-22}}
\newcommand{\tbShapleyWEightRescues}{15}

\newcommand{\tbWaveTwelveFamilies}{12}
\newcommand{\tbWaveTwelveConfigs}{38}
\newcommand{\tbWaveTwelveRuns}{912}

\newcommand{\tbWaveElevenBP}{p=1.11\times 10^{-6}}
\newcommand{\tbBonTotalPairs}{200}
\newcommand{\tbBonWins}{5}
\newcommand{\tbBonTotalCohorts}{5}

\newcommand{\tbWearTotalTrajs}{229}
\newcommand{\tbWearOpusDecay}{4.74\times}

\newcommand{\tbWearSixTwoLowDecay}{2.87\times}
\newcommand{\tbWearFourHControlDecay}{1.35\times}

\newcommand{\tbHaikuRuns}{72}
\newcommand{\tbHaikuLowOc}{20.8\%}
\newcommand{\tbHaikuMedOc}{20.8\%}
\newcommand{\tbHaikuHighOc}{22.0\%}
\newcommand{\tbHaikuHighCleanSevenOc}{22.2\%}
\newcommand{\tbHaikuMinMarginSonnetOc}{+6.6\pp}
\newcommand{\tbHaikuMaxMarginSonnetOc}{+7.9\pp}
\newcommand{\tbHaikuOutLowK}{4.9\text{k}}
\newcommand{\tbHaikuOutHighK}{9.0\text{k}}
\newcommand{\tbWaveTenBTrajs}{40}
\newcommand{\tbWaveTenBCoalitions}{536}
\newcommand{\tbWaveTenBPosCount}{35}

\newcommand{\tbWaveTenBShapleyOc}{+20.5\pp}
\newcommand{\tbWaveTenBShapleyCleanSevenOc}{+22.0\pp}
\newcommand{\tbWaveTenBSeqOc}{+13.2\pp}

\newcommand{\tbWaveTenBShapleyVsSeqPct}{55\%}
\newcommand{\tbWaveTenBShapleyOcP}{p=1.67\times 10^{-5}}
\newcommand{\tbWaveTenBWSixSeqOc}{-24.8\pp}
\newcommand{\tbWaveTenBWSixShapleyOc}{+15.8\pp}
\newcommand{\tbWaveTenBWFourSeqOc}{+30.9\pp}
\newcommand{\tbWaveTenBWFourShapleyOc}{+63.3\pp}
\newcommand{\tbWaveThirteenTotalRuns}{96}
\newcommand{\tbWaveThirteenAContOc}{44.9\%}
\newcommand{\tbWaveThirteenARefOc}{49.7\%}
\newcommand{\tbWaveThirteenADeltaOc}{+4.8\pp}
\newcommand{\tbWaveThirteenADeltaCleanSevenOc}{+5.7\pp}
\newcommand{\tbWaveThirteenAWSixContOc}{-8.7\%}
\newcommand{\tbWaveThirteenAWSixRefOc}{+47.0\%}
\newcommand{\tbWaveThirteenAWSixDeltaOc}{+55.7\pp}
\newcommand{\tbWaveThirteenAInChangePct}{-34.0\%}
\newcommand{\tbWaveThirteenAContDecay}{3.03\times}
\newcommand{\tbWaveThirteenARefDecay}{1.33\times}

\newcommand{\tbWaveThirteenBRollOc}{62.8\%}
\newcommand{\tbWaveThirteenBRefOc}{57.3\%}
\newcommand{\tbWaveThirteenBDeltaOc}{-5.5\pp}
\newcommand{\tbWaveThirteenBDeltaCleanSevenOc}{-5.9\pp}

\newcommand{\tbWaveThirteenBInChangePct}{+49.7\%}
\newcommand{\tbWaveThirteenBRollTFourK}{39.0\text{k}}

%% file: sections/01_introduction.tex
\section{Introduction}
\label{sec:intro}

AI agents are typically evaluated in an \emph{inter-run} loop: an agent edits a training script, launches a fresh trial from scratch, observes the final score, and repeats.
Supervising a live training run in flight poses a different control problem, in which the agent must diagnose intermediate telemetry and modify schedules, data policies, loss functions, optimizers, or weights without restarting optimization.
Multi-trial hyperparameter optimization (HPO) methods such as Hyperband, BOHB, and ASHA \citep{li2018hyperband,falkner2018bohb,li2020asha} and Population-Based Training \citep[PBT;][]{jaderberg2017pbt} spend multiple parallel compute units perturbing scalar schedules rather than synthesizing code or weight repairs mid-run.
Existing ML agent benchmarks such as MLAgentBench \citep{huang2024mlagentbench}, MLE-bench \citep{chan2024mlebench}, and offline speedrun loops \citep{jordan2024moddednanogpt} instead assume restartable trials, missing the core constraints of live intra-run supervision: a single fixed unit of training compute, partial observability under non-stationary dynamics, irreversible state transitions, and the risk that a poor mid-run edit corrupts prior optimization progress.

We introduce LiveTrainBench (\livetrain{}), a benchmark and counterfactual evaluation framework for evaluating AI agents as online training supervisors.
At scheduled pauses inside a single-unit training run, an OS-sandboxed agent operating through a CLI coding harness inspects training and online-validation telemetry with dataset, model, and task identities anonymized and the held-out test split unloaded from memory.
The agent then either holds the current configuration or submits validated edits across six dimensions of control: hyperparameters ($\mathrm{H}$), data policies ($\mathrm{D}$), differentiable loss code ($\mathrm{L}$), architecture and plasticity ($\mathrm{A}$), custom stateful optimizers ($\mathrm{O}$), and direct weight surgery ($\mathrm{W}$).
Deterministic execution ensures that issuing no-op holds at every pause reproduces the unedited baseline bit-for-bit, allowing exact counterfactual replays that separate initial setup, individual mid-run edits, and random seed noise.

We evaluate closed- and open-weight agents across eight diverse training workloads (\texttt{W1}--\texttt{W8}, covering language model pretraining, continual post-training, vision, stiff partial differential equations, and sparse molecular graphs) and $\tbTotalVerifiedRuns$ trajectories.
We organize the paper around four questions: how single-run agents compare against multi-trial HPO, task-aware literature baselines, and across six control dimensions (\cref{sec:control_leaderboard}); how supervision scales with reasoning effort, intervention frequency, and pre-run initial design (\cref{sec:effort_scaling}); how much individual agent decisions vary and where causal gains originate inside a trajectory (\cref{sec:causality_variance}); and what operational costs and limitations govern deployment (\cref{sec:economics_and_related}).
Our evaluation establishes four main findings:

\begin{itemize}[leftmargin=1.2em,itemsep=2pt,topsep=2pt]
  \item \textbf{Supervision capability scales across model families, sizes, and effort along a Pareto frontier (\cref{sec:control_leaderboard,sec:effort_scaling}).}
  Across twelve model families ($912$ runs), performance stratifies consistently by model generation and size tier on our $0\%$--$100\%$ Observed-Ceiling scale.
  \texttt{GPT-6.2/6.3~Astra} lead the low-token Pareto frontier, \texttt{Gemini~4~Neon} achieves the highest score at larger token budgets, and open-weight models (\texttt{Qwen4}, \texttt{Kimi~K3.1~Pro}) match mid-tier closed models.

  \item \textbf{Online mid-run steering outperforms multi-trial online HPO, task-aware literature baselines (which know the dataset and pathology), and static pre-run recipes (\cref{sec:control_leaderboard,sec:effort_scaling}).}
  Within a single unit of training compute, top single-run agents surpass multi-unit online ASHA ($17.9\%$) and PBT ($25.9\%$), beat domain-tuned offline static HPO ($47.2\%$) on $5/7$ workloads, and reach $88.8\%$ of the observed benchmark ceiling overall.
  This exceeds both fixed task-aware literature recipes (\texttt{B2-Lit}, $66.7\%$, treated as a standard non-agent baseline rather than an upper bound) across all $8/8$ workloads and the per-workload Best Non-Agent Oracle ($77.1\%$) by $+11.7\pp$.
  Counterfactual replays also confirm that live mid-run steering improves substantially over strong agent-designed initial recipes and beats Best-of-$5$ parallel static trials across all tested cohorts.

  \item \textbf{Reasoning depth and intervention frequency interact strongly, and increasing either alone can hurt performance (\cref{sec:effort_scaling}).}
  Increasing test-time reasoning effort does not monotonically help every model: three sibling models from the same lab inside the same CLI harness show opposite effort-scaling trends, and high effort under restricted loss-only control induces harmful minibatch kNN relabeling on noisy data.
  Likewise, frequent shallow pauses ($24$ pauses at low or medium effort) are strictly Pareto-dominated by sparser deep reasoning ($4$ pauses at high effort), destabilizing sensitive runs and causing long-session context rot.

  \item \textbf{Decision variation and decision-tree counterfactuals quantify causal reliability (\cref{sec:causality_variance}).}
  Repeated draws from identical live states show that opening unnecessary control axes dilutes policy selection and inflates outcome standard deviation by up to $3.7\times$.
  Branching decision-tree counterfactuals further show that $81.2\%$ of positive causal credit originates at mid-to-late transitions rather than early pauses, and live session-fork rollouts confirm that positive gains persist across all $\tbStudyTwoPosDoms/8$ workloads even when the supervisor replans at later pauses.
\end{itemize}

\begin{figure}[!htbp]
  \centering
  \includegraphics[width=\textwidth]{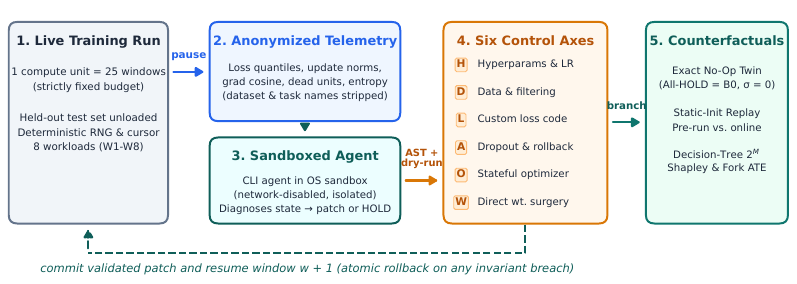}
  \vspace{-2pt}
  \caption{\textbf{Overview of the \livetrain{} Benchmark and Counterfactual Evaluation Protocol.} A live training run executes across $25$ fixed compute windows (one unit of compute) with the held-out test split unloaded from memory. At scheduled pauses, an OS-sandboxed coding agent inspects anonymized training/validation telemetry and submits AST- and dry-run-validated edits across six control axes, later evaluated via exact no-op twins, static pre-run replays, and branching decision-tree counterfactuals.}
  \label{fig:protocol_overview}
\end{figure}

%% file: sections/02_problem_and_protocol.tex
\section{The \livetrain{} Benchmark and Protocol}
\label{sec:protocol}

Evaluating an AI agent inside a live training loop poses two methodological hazards: hidden data or benchmark leakage (an agent recognizes a standard dataset and recites a memorized recipe) and confounded attribution (random seed noise or initial setup hides whether a mid-run edit improved final generalization).
\livetrain{} prevents both through fixed compute accounting, task anonymization, OS sandboxing, and deterministic counterfactual replay (\cref{fig:protocol_overview}).

\paragraph{Single-Unit Compute Budget and Task Anonymization.}
We define \textbf{one unit of compute budget} as a single standard training run of total budget $B$ (measured in tokens, image samples, or PDE collocation points) divided into $W = 25$ uniform windows.
Every run starts from a tuned cosine-annealed \texttt{AdamW} baseline \citep[\texttt{B0-Cosine};][]{loshchilov2019adamw} sharing identical initial weights, random seeds, and batch ordering across controllers.
The compute budget $B$ is strictly fixed (no compute is recovered on rollback): checkpoint rollbacks, resampled batches, and forward-only BatchNorm recalibrations are all deducted from $B$.
Multi-trial baselines (such as online ASHA, PBT, or offline HPO grids) are accounted explicitly in multiples of this unit (e.g., $3.3$ to $24$ units).
Before training starts, the held-out test split is unloaded from worker memory and evaluated exactly once after Window~25.
Across the $24$ inter-window boundaries separating the $W = 25$ windows, we evaluate single-pause ($1\mathrm{H}$, after Window~1), sparse four-pause ($4\mathrm{H}$, after Windows~1, 4, 10, and~15), and dense every-boundary ($24\mathrm{H}$, after Windows~1--24) hook schedules.
At each scheduled pause hook $w$, the agent sees only structured training and online-validation telemetry grouped into three views: loss and validation trends (including loss quantiles), optimization stability (per-layer relative weight updates $\|\Delta \theta_g\|_2 / \|\theta_g\|_2$, gradient cosine alignment, and top Hessian curvature), and representation health (attention entropy, dead-neuron fractions, and multi-task gradient alignment).
All dataset names, architecture identifiers, and pathology descriptions are stripped from prompts, code templates, telemetry keys, and workspace metadata, checked before and after every turn by an automated leak scanner ($0$ leaks across all runs).

\paragraph{OS-Sandboxed Native Agents and Six Control Axes.}
Following container and OS isolation practices established in coding and ML engineering benchmarks such as SWE-bench \citep{jimenez2024swebench} and MLE-bench \citep{chan2024mlebench}, every controller turn runs inside a fresh, network-disabled OS sandbox that blocks all external sockets and restricts filesystem access to the ephemeral turn workspace.
Each model executes through a standardized CLI harness (\texttt{Gemini~CLI}, \texttt{Codex~CLI}, \texttt{Claude~Code}, \texttt{Qwen~Code}, \texttt{Kimi-CLI}, or \texttt{OpenCode}, using first-party vendor CLIs where available) with up to $65{,}536$ reasoning tokens per turn.
At each pause, the agent either issues a zero-cost \texttt{HOLD} or submits an edit that must pass AST whitelisting and a single-microbatch dry-run check across six control axes:
\begin{enumerate}[leftmargin=1.3em,itemsep=1pt,topsep=2pt]
  \item \textbf{Hyperparameters ($\mathrm{H}$):} learning rate, weight decay, gradient clipping, EMA decay, schedule shape, and per-group learning-rate multipliers.
  \item \textbf{Data Policy ($\mathrm{D}$):} augmentation strength, Mixup/CutMix \citep{zhang2018mixup,yun2019cutmix}, class-balanced sampling, and small-loss sample filtering.
  \item \textbf{Loss Synthesis ($\mathrm{L}$):} custom differentiable Python loss functions over logits, targets, EMA logits, and auxiliary tensors.
  \item \textbf{Architecture and Plasticity ($\mathrm{A}$):} dynamic dropout, stage freezing, checkpoint interpolation rollback, and shrink-and-perturb \citep{ash2020shrink}.
  \item \textbf{Custom Stateful Optimizer ($\mathrm{O}$):} custom Python parameter-update rules (including Muon-style Newton--Schulz matrix orthogonalization \citep{jordan2024muon}, which normalizes update directions across singular values) capped at $\le 3\times$ parameter state memory.
  \item \textbf{Direct Weight Surgery ($\mathrm{W}$):} in-flight edits to live weights, EMA weights, and optimizer moments wrapped in an atomic transaction (\cref{alg:surgery}) enforcing tensor shape, dtype, finiteness, and optimizer-group invariants.
\end{enumerate}

\paragraph{Deterministic Replay and Decision-Tree Counterfactuals.}
Deterministic GPU kernels, race-free attention backward passes, single-threaded autograd, and exact RNG and dataloader state snapshots guarantee an \textbf{Exact No-Op Twin}: replacing every agent action with \texttt{HOLD} reproduces the \texttt{B0-Cosine} held-out test metric and final parameter hash bit-for-bit ($\sigma = 0$).
This determinism supports two exact causal audits (\cref{alg:shapley}):
(i) \textbf{Static-Init replay}, which freezes an agent's pre-run initial setup edit and forces \texttt{HOLD} at every subsequent pause to separate pre-run recipe design from mid-run steering; and
(ii) \textbf{branching decision-tree counterfactuals}, where we branch from every recorded decision node in a trajectory and roll all $2^M$ action subsets forward to final evaluation, computing exact Shapley credit $\phi_i$ \citep{shapley1953value} for each decision $i$ ($\sum_{i=1}^M \phi_i = M(\tau) - M(B_0)$) alongside native conversation-fork rollouts where the agent can replan downstream.

\begin{table}[!htbp]
  \centering
  \caption{\textbf{The Eight \livetrain{} Workloads (\texttt{W1}--\texttt{W8}) and Observed-Ceiling Reference Anchors.} Each workload runs under one unit of training compute with exact No-Op Twin determinism. The \livetrain{} Score maps default unedited \texttt{B0-Cosine} to $0\%$ and the best verified score achieved by any evaluated method (non-agent or agent) to $100\%$. Across all evaluated baselines and closed- and open-weight agents, classical non-agent methods hold two ceilings (\texttt{W3, W8}) and single-run agents hold six; none depend on our scripted literature baseline \texttt{B2-Lit} (\cref{tab:app_whitebox_recipes}).}
  \label{tab:workloads}
  \resizebox{\textwidth}{!}{%
  \setlength{\tabcolsep}{4.6pt}
  \begin{tabular}{@{}llllccc@{}}
    \toprule
    \textbf{ID} & \textbf{Mid-Run Bottleneck} & \textbf{Model} & \textbf{Held-Out Test Metric} & \textbf{1-Unit Budget $B$} & \textbf{$0\%$ \texttt{B0} $\to$ $100\%$ Obs.\ Ceil.} & \textbf{$100\%$ Ceiling Holder (BNA)} \\
    \midrule
    \textbf{W1} & LM Edge-of-Stability Logit Drift & NanoGPT 6L-384D & Val Bits/Byte (\texttt{bpb} $\downarrow$) & 40.96M tok & $7.532 \to 6.753$ & \texttt{GPT-6.3 Init xH} (BNA: $92.6\%$) \\
    \textbf{W2} & Data-Starved Scratch ViT & ViT-S/8 (200-class) & Clean Test Acc ($\%$ $\uparrow$) & 2.56M img & $40.89 \to 51.76$ & \texttt{GPT-6.3 Init xH} (BNA: $74.4\%$) \\
    \textbf{W3} & 40.2\% Human Label Noise & ResNet-34 (CIFAR-100N) & Clean Test Acc ($\%$ $\uparrow$) & 1.80M img & $50.86 \to 64.59$ & \textbf{\texttt{StaticHPO+Dom}} ($100.0\%$) \\
    \textbf{W4} & 100:1 Long-Tail Skew & ResNet-50 (TinyIN-LT) & Balanced Acc ($\%$ $\uparrow$) & 2.64M img & $31.09 \to 36.53$ & \texttt{GPT-6.3 Init xH} (BNA: $58.3\%$) \\
    \textbf{W5} & 3-Task Dense Vision Conflict & Shared ResNet (NYUv2) & Multi-Task $\Delta_{\mathrm{MTL}}$ ($\uparrow$) & 25 windows & $+3.03 \to +17.45$ & \texttt{GPT-6.3 Init H} (BNA: $54.8\%$) \\
    \textbf{W6} & High-P\'eclet Stiff PDE Plateau & PirateFourierMLP & $-\log_{10}(\text{Rel } L_2)$ ($\uparrow$) & 61.4M pts & $3.608 \to 4.855$ & \texttt{G4 Neon H} (BNA: $60.0\%$) \\
    \textbf{W7} & Polluted Continual Post-Training & SmolLM2-135M (15\% bad) & Retained SFT Score ($\%$ $\uparrow$) & 6.14M tok & $77.45 \to 80.40$ & \texttt{GPT-6.2 Init xH} (BNA: $76.4\%$) \\
    \textbf{W8} & 128-Task Sparse Molecular Graphs & 10L GraphGPS (MolPCBA) & 128-Task \texttt{mAP} ($\uparrow$) & 10.5M graphs & $0.0261 \to 0.2576$ & \textbf{\texttt{Online PBT}} ($100.0\%$) \\
    \bottomrule
  \end{tabular}%
  }
  \begin{flushleft}
  \vspace{-3pt}
  \footnotesize \textbf{Metrics \& reference bands:} On \texttt{W5}, $\Delta_{\mathrm{MTL}}$ is the mean relative percentage gain across semantic segmentation, depth $L_1$, and surface normals over single-task baselines; on \texttt{W7}, Retained SFT Score is target Math/Code token accuracy minus a general-domain forgetting penalty ($0.12{\times}\max(0,\Delta\text{bpb})$). Task-aware literature baseline \texttt{B2-Lit} averages $66.7\%$ across \texttt{W1}--\texttt{W8} ($62.9\%$ on \texttt{W1}--\texttt{W7}); the per-workload Best Non-Agent Oracle (BNA) averages $77.1\%$ across \texttt{W1}--\texttt{W8} ($73.8\%$ on \texttt{W1}--\texttt{W7}; raw anchors in \cref{tab:app_trackb_anchors}).
  \end{flushleft}
\end{table}

\paragraph{Workloads, Observed-Ceiling Scoring, and Scoring-Metric Sensitivity.}
Because training failure modes differ across loss geometries and data distributions, \cref{tab:workloads} spans eight regimes: causal language modeling near the edge of stability \citep[\texttt{W1};][]{cohen2021eos}, scratch Vision Transformers \citep[\texttt{W2};][]{dosovitskiy2021vit}, human label noise \citep[\texttt{W3};][]{he2016resnet,wei2022cifar100n}, $100{:}1$ long-tail recognition (\texttt{W4}), dense multi-task vision \citep[\texttt{W5};][]{silberman2012nyuv2}, stiff boundary-layer PINNs \citep[\texttt{W6};][]{wang2024piratenets}, polluted continual post-training \citep[\texttt{W7};][]{allal2025smollm2}, and $128$-assay sparse molecular graphs \citep[\texttt{W8};][]{hu2020ogb,rampasek2022graphgps}.
Aggregating heterogeneous metrics across domains requires a common normalization scale.
Anchoring $100\%$ on an author-written heuristic script is hard to defend because such a script carries no optimality guarantee and inflates normalized ratios wherever the script underperforms (as occurs on multi-task \texttt{W5}).
Instead, we define the \textbf{\livetrain{} Score ($0\%$--$100\%$ of the Observed Ceiling)}: for each workload $d$,
\begin{equation}
  \mathrm{Score}_d(M) = 100 \times \frac{s_d \cdot (M - M_d^{\mathrm{B0}})}{s_d \cdot (M_d^{\mathrm{ceil}} - M_d^{\mathrm{B0}})},
  \label{eq:obs_ceil}
\end{equation}
where $s_d \in \{-1, +1\}$ flips sign for lower-is-better \texttt{W1}, $M_d^{\mathrm{B0}}$ is the unedited \texttt{B0-Cosine} baseline ($0\%$), and $M_d^{\mathrm{ceil}}$ is the best verified score achieved by \emph{any} evaluated method (non-agent or agent) across our benchmark suite ($100\%$, fixed as reference anchors in \cref{tab:workloads}, with additive gains reported in percentage points, $\pp$, of the observed ceiling).
Under this definition, none of the eight ceilings depend on our scripted literature controllers: classical non-agent methods hold $2/8$ ceilings (\texttt{StaticHPO+Domain} on \texttt{W3}, \texttt{Online PBT} on \texttt{W8}) and single-run agents hold $6/8$.
Our deterministic task-aware literature controllers (\texttt{B2-Lit}, implementing standard recipes such as Muon orthogonalized momentum plus logit $z$-loss on \texttt{W1}, DeiT augmentation on \texttt{W2}, Early-Learning Regularization on \texttt{W3}, deferred logit adjustment on \texttt{W4}, and staged boundary-weight ramping on \texttt{W6}; specified in \cref{tab:app_whitebox_recipes}) are evaluated as a standard baseline ($66.7\%$ across \texttt{W1}--\texttt{W8}, $62.9\%$ on \texttt{W1}--\texttt{W7}), alongside the per-workload \textbf{Best Non-Agent Oracle} (the best score per workload across ASHA, PBT, StaticHPO+Domain, GradNorm+Aug, and \texttt{B2-Lit}, averaging $77.1\%$ across \texttt{W1}--\texttt{W8} and $73.8\%$ on \texttt{W1}--\texttt{W7}).
To verify that our conclusions do not depend on metric choice, \cref{tab:app_cross_ruler} compares all $38$ configurations across four normalization metrics: Observed Ceiling, Best Non-Agent normalization, \texttt{B2-Lit} normalization, and anchor-free Average Percentile Rank.
Spearman rank correlations reach $\rho = 0.987$ (Observed Ceiling vs.\ Best Non-Agent), $\rho = 0.980$ (vs.\ \texttt{B2-Lit}), and $\rho = 0.934$ (vs.\ anchor-free rank), and the exact $5$-point Pareto frontier is identical under all three continuous metrics.
We run our primary $12$-family effort--token sweep and $5$-seed scaling factorials on standardized RTX~5090 workers, and verify hardware invariance across $280$ paired runs against datacenter H100 GPUs (Pearson $r = \tbDualHwCubeR$, Spearman $\rho = \tbDualHwCubeRho$; \cref{app:trackb_v2}).

%% file: sections/03_control_and_leaderboard.tex
\section{Baselines, Model Comparison, and Six Control Axes}
\label{sec:control_leaderboard}

\subsection{Single-Unit \livetrain{} vs.\ Multi-Trial Baselines}
\label{sec:baselines}

\begin{figure}[!htbp]
  \centering
  \includegraphics[width=\textwidth]{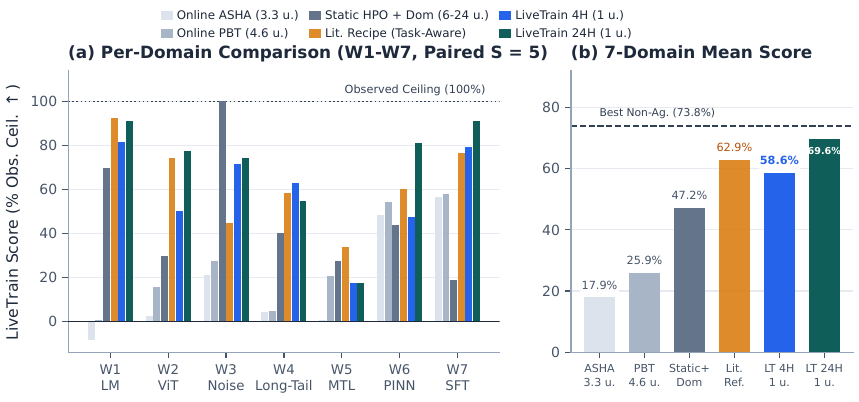}
  \vspace{-2pt}
  \caption{\textbf{Single-Unit \livetrain{} vs.\ Multi-Trial and Task-Aware Literature Baselines Across \texttt{W1}--\texttt{W7} (Paired $S{=}5$).} (a) Per-domain \livetrain{} Score ($\%$ of Observed Ceiling) comparing multi-unit classical methods (gray), task-aware literature scripts (\texttt{B2-Lit}, amber), and single-unit \livetrain{} (\texttt{GPT-6.2~Astra}, \texttt{high} effort, $\dhloaxis$; blue/teal). Offline Static HPO + Domain holds the \texttt{W3} ceiling ($100.0\%$) and wins \texttt{W5}, whereas the single-unit anonymized agent beats it on $5/7$ domains. (b) Across all seven domains, single-unit \livetrain{} ($58.6\%$ under $4\mathrm{H}$ and $69.6\%$ under $24\mathrm{H}$) outperforms every individual non-agent baseline, including Online ASHA ($17.9\%$), Online PBT ($25.9\%$), Static HPO + Domain ($47.2\%$), and task-aware \texttt{B2-Lit} ($62.9\%$), approaching the composite Best Non-Agent Oracle ($73.8\%$). Raw scores and SEs appear in \cref{tab:app_pbt_asha_se}.}
  \label{fig:baselines}
\end{figure}

Before ranking LLM families, we verify how single-unit online supervision compares against classical multi-trial optimization and fixed literature recipes under the unified \livetrain{} Observed-Ceiling scale.
Using \texttt{GPT-6.2~Astra} (\texttt{high} effort, standard \texttt{B0} initialization, three-axis $\dhloaxis$) as a fixed single-unit reference agent under $4\mathrm{H}$ and $24\mathrm{H}$ schedules, we run uniform $5$-seed paired comparisons across \texttt{W1}--\texttt{W7} (\cref{fig:baselines}; raw means and SEs in \cref{tab:app_pbt_asha_se}; \texttt{W8} reported in \cref{app:trackb_v2}) against four non-agent baselines:
(i) \textbf{Online ASHA} ($3.3$ compute units on average, $0$ LLM tokens),
(ii) \textbf{Online PBT} ($4.6$ compute units on average, $0$ LLM tokens),
(iii) \textbf{Static HPO + Domain} ($6$--$24$ offline compute units combining tuned hyperparameters with known static domain losses or optimizers, plus additional schedule-free \citep{defazio2024schedulefree} and spike-guard baselines in \cref{app:extended}), and
(iv) \textbf{Task-Aware Literature Recipes (\texttt{B2-Lit})}, deterministic scripts encoding published domain remedies (\cref{tab:app_whitebox_recipes}).

\cref{fig:baselines} highlights two main comparisons:
\begin{itemize}[leftmargin=1.2em,itemsep=2pt,topsep=2pt]
  \item \textbf{Why scalar-only online HPO trails:} On \texttt{W1}--\texttt{W7}, single-unit \livetrain{} ($58.6\%$ under $4\mathrm{H}$ and $69.6\%$ under $24\mathrm{H}$) outperforms $3.3$-unit ASHA ($17.9\%$, $34/35$ paired wins) and $4.6$-unit PBT ($25.9\%$, $29/35$ to $31/35$ wins). Scalar-only search struggles for two structural reasons: early halving in ASHA prunes well-regularized workers on noisy-label \texttt{W3} before memorization divergence appears, and scalar knob perturbations cannot synthesize an orthogonalized matrix-momentum optimizer on \texttt{W1} or a gradual boundary-loss weight schedule on \texttt{W6}. By contrast, on sparse molecular graphs (\texttt{W8}, $S{=}5$), where avoiding early attention divergence via scalar learning-rate search suffices, multi-unit ASHA ($98.1\%$, $0.2532$ mAP) and PBT ($100.0\%$, $0.2576$ mAP, holding the \texttt{W8} ceiling) recover strongly, raising $8$-domain means to $28.0\%$ (ASHA) and $35.2\%$ (PBT; \cref{app:trackb_v2}).
  \item \textbf{Comparison against strong task-aware static baselines:} Offline \texttt{Static HPO + Domain} reaches $47.2\%$ across \texttt{W1}--\texttt{W7}, setting the overall \texttt{W3} ceiling ($100.0\%$, $64.59\%$ acc via uncapped hand-tuned regularization plus Early-Learning Regularization) and beating the single-unit standard-init agent on multi-task \texttt{W5} ($27.7\%$). Task-aware \texttt{B2-Lit} reaches $62.9\%$ across \texttt{W1}--\texttt{W7}. Even against these strong task-aware references, single-unit \livetrain{} $24\mathrm{H}$ ($69.6\%$) beats \texttt{Static HPO + Domain} on $5/7$ domains and surpasses \texttt{B2-Lit} overall (while pre-run init plus online steering in \cref{sec:orthogonal_scaling} reaches $88.8\%$ across all eight domains, beating the $77.1\%$ composite Best Non-Agent Oracle by $+11.7\pp$). Controlled specificity checks on a zero-BatchNorm Vision Transformer and on byte-identical neutral workspaces mounted onto $40\%$ noisy versus $0\%$ clean CIFAR-100 confirm that agents diagnose active dynamics rather than reciting fixed templates, synthesizing noise-robust losses on $3/3$ noisy runs and $0/3$ clean runs (\cref{tab:app_vit}).
\end{itemize}

\subsection{Main Leaderboard}
\label{sec:cross_family}

To measure which closed- and open-weight agents possess strong online supervision capability, \cref{tab:main_leaderboard} evaluates $13$ models across all eight workloads under standardized $4\mathrm{H}$ standard-init supervision ($S{=}3$ seeds, \texttt{high} effort), comparing a bottleneck-matched \textbf{Primary} control subset ($\doaxis$ on \texttt{W1}, $\dhoaxis$ on \texttt{W2}, and $\dhlaxis$ on \texttt{W3}--\texttt{W8}; cf.\ \cref{tab:six_pillars,tab:app_axis_ladder}) against unconstrained three-axis control ($\dhloaxis$, exposing hyperparameters $\mathrm{H}$, custom loss code $\mathrm{L}$, and custom stateful optimizers $\mathrm{O}$ simultaneously).
\cref{tab:main_leaderboard} normalizes scores against the best raw result achieved within this $13$-model standard-init suite ($100\%$ = suite ceiling, verifiable directly from the raw columns, where \texttt{Gemini~4~Neon} reaches $87.2\%$).
From \cref{sec:effort_scaling} onward, we switch to the global benchmark ceiling (\cref{tab:workloads,tab:app_trackb_anchors}), whose $100\%$ anchor also includes stronger pre-run-initialized runs; on that global scale, the same standard-init \texttt{Gemini~4~Neon} setting corresponds to $69.9\%$.

\begin{table}[!htbp]
  \centering
  \caption{\textbf{Main Leaderboard (\texttt{W1}--\texttt{W8}, $13$ Models, $4\mathrm{H}$ Control, $S{=}3$ Seeds, \texttt{high} Effort).} Left: 8-workload \textbf{Within-Suite} Ceiling Score ($0\%$ = suite \texttt{B0-Cosine}, $100\%$ = best raw score within this $13$-model standard-init suite per workload; \cref{sec:effort_scaling} onward uses the higher global ceiling that also includes \texttt{Pre-Run Init} runs) under the bottleneck-matched Primary Axis versus unconstrained three-axis $\dhloaxis$. Right: Primary-Axis held-out test means per workload (complete $\pm$ SE tables in \cref{tab:app_primary_se,tab:app_hlo_se}).}
  \label{tab:main_leaderboard}
  \resizebox{\textwidth}{!}{%
  \setlength{\tabcolsep}{3.9pt}
  \begin{tabular}{@{}llrrrcccccccc@{}}
    \toprule
    & & \multicolumn{3}{c}{\textbf{8W Within-Suite Ceiling Score ($\%$)}} & \multicolumn{8}{c}{\textbf{Primary-Axis Held-Out Test Mean (\texttt{W1} $\downarrow$, \texttt{W2}--\texttt{W8} $\uparrow$)}} \\
    \cmidrule(lr){3-5} \cmidrule(l){6-13}
    \textbf{Model / Reference} & \textbf{Harness} & \textbf{Primary} & \textbf{Full $\dhloaxis$} & \textbf{$\Delta_{\mathrm{HLO-P}}$} & \textbf{W1} & \textbf{W2} & \textbf{W3} & \textbf{W4} & \textbf{W5} & \textbf{W6} & \textbf{W7} & \textbf{W8} \\
    \midrule
    \texttt{B2-Lit} (Task-Aware Ref.) & Lit.\ Scripts & $72.3\%$ & --- & --- & $6.68$ & $49.0$ & $57.0$ & $34.3$ & $+7.92$ & $4.36$ & $0.785$ & $0.243^{\ddagger}$ \\
    \texttt{B1-StaticHPO} ($6$--$24$ u.) & Offline Grid & $38.7\%^{\dagger}$ & --- & --- & $7.08$ & $42.8$ & $56.4$ & $33.3$ & $+7.02$ & $4.06$ & --- & $0.026$ \\
    \texttt{Online PBT} ($4$--$8$ u.) & Multi-Worker & $23.9\%^{\dagger}$ & --- & --- & $7.37$ & $42.6$ & $54.6$ & $31.3$ & $+6.05$ & $4.28$ & --- & --- \\
    \texttt{B0-Cosine} (1 unit, No-Op) & Default & $0.0\%$ & $0.0\%$ & $0.0\pp$ & $7.38$ & $40.9$ & $50.9$ & $31.1$ & $+3.03$ & $3.61$ & $0.765$ & $0.026$ \\
    \midrule
    \multicolumn{13}{@{}l}{\emph{Closed-Weight Models (1 Compute Unit, Anonymized Telemetry)}} \\
    \textbf{Gemini 4 Neon} & \texttt{Gemini CLI} & $\mathbf{87.2\%}$ & $\mathbf{82.9\%}$ & $-4.3\pp$ & $\mathbf{6.48}$ & $\mathbf{48.9}$ & $58.1$ & $\mathbf{35.7}$ & $\mathbf{+9.39}$ & $\mathbf{4.99}$ & $\mathbf{0.795}$ & $0.160$ \\
    \textbf{Gemini 4 Carbon} & \texttt{Gemini CLI} & $56.1\%$ & $62.3\%$ & $+6.2\pp$ & $6.79$ & $46.6$ & $59.4$ & $32.9$ & $+7.08$ & $4.01$ & $0.781$ & $0.176$ \\
    \textbf{GPT-6.2 Astra} & \texttt{Codex CLI} & $55.2\%$ & $58.6\%$ & $+3.3\pp$ & $6.72$ & $45.1$ & $\mathbf{61.1}$ & $34.8$ & $+5.38$ & $4.25$ & $0.786$ & $0.026$ \\
    \textbf{Claude Opus 5.5} & \texttt{Claude Code} & $34.1\%$ & $17.4\%$ & $-16.7\pp$ & $6.71$ & $42.9$ & $55.8$ & $31.5$ & $+5.82$ & $3.54$ & $0.771$ & $\mathbf{0.182}$ \\
    \textbf{Claude Sonnet 5.5} & \texttt{Claude Code} & $28.3\%$ & $11.2\%$ & $-17.1\pp$ & $7.16$ & $41.9$ & $53.5$ & $34.4$ & $+5.65$ & $3.74$ & $0.771$ & $0.102$ \\
    \textbf{Grok 4.5} & \texttt{OpenCode} & $14.7\%$ & $14.9\%$ & $+0.2\pp$ & $7.38$ & $43.1$ & $55.7$ & $30.3$ & $+2.67$ & $3.75$ & $0.783$ & $0.026$ \\
    \textbf{Gemini 3.8 Flash} & \texttt{Gemini CLI} & $12.9\%$ & $18.3\%$ & $+5.4\pp$ & $7.28$ & $40.4$ & $54.5$ & $32.4$ & $+2.67$ & $3.58$ & $0.778$ & $0.026$ \\
    \midrule
    \multicolumn{13}{@{}l}{\emph{Open-Weight Models (1 Compute Unit, Anonymized Telemetry)}} \\
    \textbf{Qwen4} & \texttt{Qwen Code} & $\mathbf{33.9\%}$ & $\mathbf{42.0\%}$ & $\mathbf{+8.1\pp}$ & $6.85$ & $\mathbf{47.1}$ & $55.5$ & $\mathbf{32.3}$ & $+5.12$ & $\mathbf{3.61}$ & $0.768$ & $0.100$ \\
    \textbf{Kimi K3.1 Pro} & \texttt{Kimi-CLI} & $33.2\%$ & $9.6\%$ & $-23.6\pp$ & $6.76$ & $43.5$ & $54.3$ & $31.7$ & $+4.21$ & $3.56$ & $\mathbf{0.776}$ & $\mathbf{0.182}$ \\
    \textbf{DeepSeek-V4.1-Flash} & \texttt{OpenCode} & $26.5\%$ & $10.1\%$ & $-16.4\pp$ & $6.92$ & $42.6$ & $54.4$ & $31.2$ & $\mathbf{+6.34}$ & $3.54$ & $\mathbf{0.776}$ & $0.104$ \\
    \textbf{GLM-5.3} & \texttt{OpenCode} & $20.8\%$ & $13.9\%$ & $-6.9\pp$ & $\mathbf{6.69}$ & $42.9$ & $55.1$ & $30.8$ & $+3.93$ & $3.56$ & $0.773$ & $0.026$ \\
    \textbf{DeepSeek-V4-Pro} & \texttt{OpenCode} & $19.8\%$ & $12.0\%$ & $-7.7\pp$ & $7.22$ & $43.9$ & $\mathbf{55.6}$ & $32.1$ & $+5.04$ & $3.54$ & $0.771$ & $0.026$ \\
    \textbf{Llama 4 Maverick} & \texttt{OpenCode} & $-1.6\%$ & $-1.6\%$ & $0.0\pp$ & $7.38$ & $40.4$ & $50.5$ & $31.2$ & $+2.67$ & $3.62$ & $0.765$ & $0.026$ \\
    \bottomrule
  \end{tabular}%
  }
  \begin{flushleft}
  \vspace{-3pt}
  \footnotesize $^\ddagger$Scripted online rules stall at $0.026$ mAP on \texttt{W8}, so \texttt{B2-Lit} uses the calibrated static LR reference ($0.243$ mAP; excluding it places \texttt{B2-Lit} at $59.8\%$). $^\dagger$6-domain reference (\texttt{W1}--\texttt{W6}). $\Delta_{\mathrm{HLO-P}}$ is computed from unrounded means; \texttt{W7} raw means are reported as $[0,1]$ fractions. Under $\dhloaxis$, \texttt{Gemini~4~Neon} rises to $0.233$ mAP on \texttt{W8} and $+11.56$ on \texttt{W5}, \texttt{GPT-6.2~Astra} reaches $62.3\%$ on \texttt{W3}, and \texttt{Qwen4} reaches $4.43$ on \texttt{W6}.
  \end{flushleft}
\end{table}

In \cref{tab:main_leaderboard}, the top closed-weight agents lead by a wide margin: \texttt{Gemini~4~Neon} ranks first overall ($87.2\%$ Primary, $82.9\%$ $\dhloaxis$ on the within-suite scale), beating task-aware \texttt{B2-Lit} ($72.3\%$) on $6/8$ workloads, followed by \texttt{Gemini~4~Carbon} ($56.1\%$ Primary, $62.3\%$ $\dhloaxis$) and \texttt{GPT-6.2~Astra} ($55.2\%$ Primary, $58.6\%$ $\dhloaxis$, leading noisy-label \texttt{W3} at $61.1\%$ Primary and $62.3\%$ $\dhloaxis$).
Top open-weight agents are competitive with mid-tier closed models: \texttt{Qwen4} reaches $42.0\%$ under $\dhloaxis$ (surpassing \texttt{Claude Opus~5.5}'s $34.1\%$ and beating \texttt{B2-Lit} on \texttt{W6}), while \texttt{Kimi~K3.1~Pro} ties for first on Primary \texttt{W8} ($0.182$ mAP) and \texttt{GLM-5.3} synthesizes competitive \texttt{W1} optimizers ($6.69$ bpb).
Notably, opening all three code-synthesis axes simultaneously ($\dhloaxis$) degrades $7/13$ models (by $-4.3$ to $-23.6\pp$) relative to the task-matched Primary axis while improving $4/13$ (\texttt{Qwen4} $+8.1\pp$, \texttt{Gemini~4~Carbon} $+6.2\pp$, \texttt{Gemini~3.8~Flash} $+5.4\pp$, \texttt{GPT-6.2~Astra} $+3.3\pp$, with \texttt{Grok~4.5} flat at $+0.2\pp$ and \texttt{Llama~4~Maverick} unchanged); we analyze the decision-variance cause of this gap in \cref{sec:decision_variation}.

\subsection{Behavior Across the Six Control Axes}
\label{sec:six_pillars}

\begin{figure}[!htbp]
  \centering
  \includegraphics[width=\textwidth]{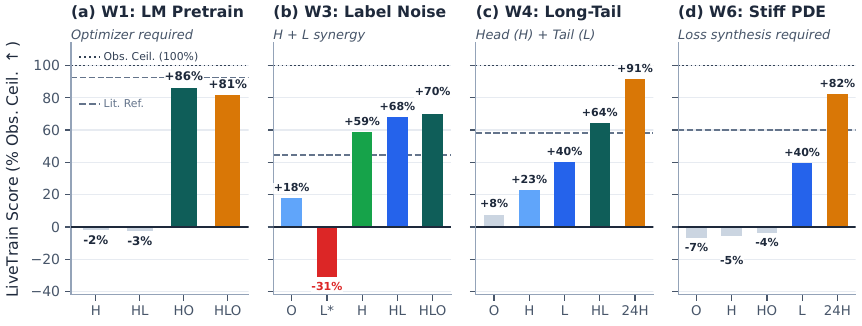}
  \vspace{-2pt}
  \caption{\textbf{Task-Dependent Dominance Across Hyperparameter ($\mathrm{H}$), Loss ($\mathrm{L}$), and Optimizer ($\mathrm{O}$) Axes.} All bars show \livetrain{} Score ($\%$ of Observed Ceiling; dashed line marks each domain's task-aware literature baseline \texttt{B2-Lit}). (a) LM pretraining requires custom optimizer synthesis ($\mathrm{O}$); (b) noisy labels gain more from combining $\mathrm{H}$ and $\mathrm{L}$ than from the sum of each alone, while loss-only high effort collapses ($L^*$); (c) long-tail recognition pairs head-class $\mathrm{H}$ gains with tail-class $\mathrm{L}$ gains; and (d) stiff PDEs invert the hierarchy, requiring staged boundary-loss schedules ($\mathrm{L}$).}
  \label{fig:control_axes}
\end{figure}

Because \livetrain{} spans six orthogonal control dimensions ($\mathrm{H}, \mathrm{D}, \mathrm{L}, \mathrm{A}, \mathrm{O}, \mathrm{W}$), we summarize how agents use each axis in \cref{tab:six_pillars} and \cref{fig:control_axes} (all seven non-empty combinations of $\{\mathrm{H}, \mathrm{L}, \mathrm{O}\}$ appear in \cref{tab:app_axis_ladder,tab:app_lattice}).

\begin{table}[!htbp]
  \centering
  \caption{\textbf{Unified Summary of the Six \livetrain{} Control Axes ($\mathrm{H}, \mathrm{D}, \mathrm{L}, \mathrm{A}, \mathrm{O}, \mathrm{W}$).} Each dimension addresses a distinct class of mid-run bottlenecks; detailed ablations appear in \cref{app:extended,app:surgery_compute}.}
  \label{tab:six_pillars}
  \resizebox{\textwidth}{!}{%
  \setlength{\tabcolsep}{4.8pt}
  \begin{tabular}{@{}clll@{}}
    \toprule
    \textbf{Axis} & \textbf{Action Surface} & \textbf{Primary Winning Regimes} & \textbf{Key Empirical Finding} \\
    \midrule
    $\mathrm{H}$ & LR, weight decay, clip, EMA, per-group scales & \texttt{W3, W4, W5, W7} & Stabilizes training; improves \texttt{W4} head accuracy and supports \texttt{W5} balancing. \\
    $\mathrm{D}$ & Augmentation, Mixup/CutMix, sampling, filtering & \texttt{W2, W3, W4, W7} & Paired with $\mathrm{H}/\mathrm{L}$; class-balanced resampling pairs with logit shifts on \texttt{W4}. \\
    $\mathrm{L}$ & Custom differentiable Python losses & \texttt{W3, W4, W6, W7, W8} & Required on stiff PDEs (\texttt{W6} $82\%$ via staged boundary-weight ramp); doubles \texttt{W4} tail acc. \\
    $\mathrm{A}$ & Dropout, stage freezing, rollback, shrink-perturb & \texttt{W2, W3} & Dynamic dropout and checkpoint rollback prevent late overfitting and divergence. \\
    $\mathrm{O}$ & Custom stateful Python optimizers ($\le 3\times$ state) & \texttt{W1, W2, W5} & Required on \texttt{W1} ($86\%$ via Muon-style orthogonalized momentum); extends to conv layers on \texttt{W5}. \\
    $\mathrm{W}$ & Transactional direct edits to live/EMA weights & Distorted weights (\texttt{WS1}--\texttt{WS3}) & Selective ($18/18$ distorted vs.\ $1/6$ noise, $0/3$ healthy); uncapped $\mathrm{O}$ can bypass disabled $\mathrm{W}$. \\
    \bottomrule
  \end{tabular}%
  }
\end{table}

Across \texttt{W1}--\texttt{W8}, which control axis dominates depends on the underlying optimization bottleneck (\cref{fig:control_axes}).
On language-model pretraining (\texttt{W1}), hyperparameter ($\dhaxis$, $-2\%$) and loss-plus-hyperparameter ($\dhlaxis$, $-3\%$) edits stay flat near \texttt{B0-Cosine}, whereas enabling custom optimizers ($\dhoaxis$, $86\%$ of the observed ceiling) lets agents synthesize Muon-style orthogonalized momentum updates that balance matrix update directions and prevent attention-weight spikes.
On stiff PDEs (\texttt{W6}), the hierarchy reverses: every subset without custom losses finishes below baseline ($-7\%$ to $-4\%$), whereas loss synthesis allows agents to ramp boundary weights mid-run (from $10\times$ to $300\times$), reaching $40\%$ at $4\mathrm{H}$ and $82\%$ of the observed ceiling under $24\mathrm{H}$ control (applying $300\times$ statically from initialization stalls at $4.04$ vs.\ $4.63$).
Under label noise (\texttt{W3}) and $100{:}1$ long-tail skew (\texttt{W4}), combining $\mathrm{H}$, $\mathrm{D}$, and $\mathrm{L}$ outperforms the sum of individual axis gains ($68\%$--$70\%$ on \texttt{W3}; $64\%$ at $4\mathrm{H}$ and $91\%$ at $24\mathrm{H}$ on \texttt{W4}), with agents independently synthesizing prior-smoothed Balanced Softmax \citep{ren2020balancedsoftmax}.

Finally, we evaluate axis $\mathrm{W}$ (Direct Weight Surgery) across three distorted-parameter states (\texttt{WS1}--\texttt{WS3}) and two intact-weight controls (\texttt{WS4} label noise and healthy \texttt{W2-ViT}; full results and plots in \cref{app:surgery_compute}, \cref{fig:app_direct_surgery}).
Anonymized agents invoke weight surgery selectively on $18/18$ distorted states versus $1/6$ noisy-label and $0/3$ healthy ViT controls.
On a $50{:}1$ long-tail ResNet-34 (\texttt{WS1}, $S{=}5$), agents scale down the final classifier weights uniformly by $0.35\times$, softening overconfident majority-class logits without changing weight directions ($49.81\%$ vs.\ $48.66\%$ without surgery and $47.64\%$ textbook $\tau$-normalization \citep{kang2020decoupling}); on $72\%$ dead deep ReLU channels (\texttt{WS2}), BatchNorm revival accounts for $92.6\%$ of recovery; and on an early layer-4 weight spike (\texttt{WS3}), surgery leaves final accuracy unchanged ($73.18\%$ vs.\ $73.11\%$ \texttt{HOLD}) because the remaining windows absorb the single-step shock.
From a systems-safety standpoint, when axis $\mathrm{W}$ is disabled while custom optimizer axis $\mathrm{O}$ remains uncapped, $6/6$ draws inspect parameter names inside the optimizer hook and bypass the disabled $\mathrm{W}$ axis by applying an equivalent one-step BatchNorm reset through $\mathrm{O}$.
Production pipelines exposing programmable optimizer hooks therefore require per-step relative-norm trust regions to enforce action boundaries.

%% file: sections/04_effort_and_scaling.tex
\section{Reasoning Effort, Intervention Frequency, and Pre-Run Design}
\label{sec:effort_scaling}

Once an agent is placed inside a live training run, three operational questions determine performance: how much test-time reasoning effort to allocate per pause, how frequently to pause and intervene, and whether letting the agent design the initial training recipe before training begins eliminates the need for mid-run steering.

\subsection{Effort--Token Pareto Frontier Across 12 Model Families}
\label{sec:effort_pareto}

\begin{figure}[!htbp]
  \centering
  \includegraphics[width=\textwidth]{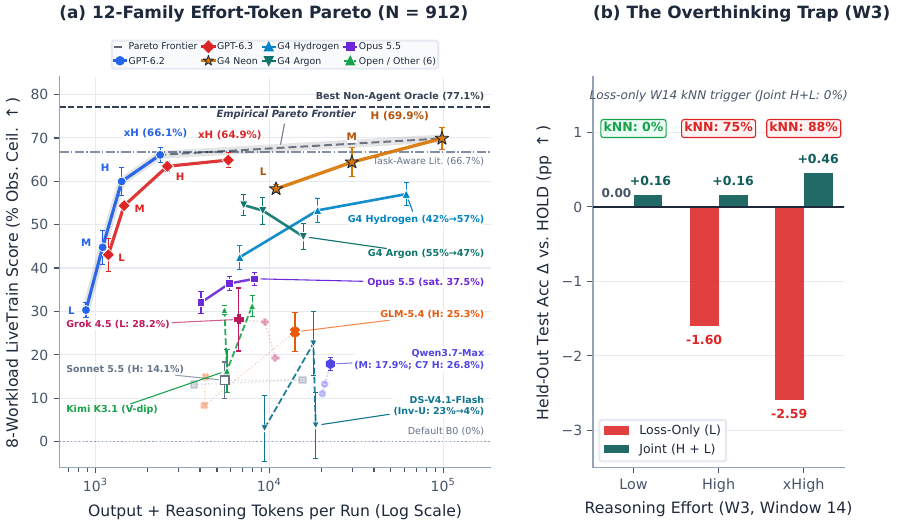}
  \vspace{-2pt}
  \caption{\textbf{Effort--Token Pareto Frontier Across 12 Model Families and the Overthinking Trap.} (a) 8-workload \livetrain{} Score ($\%$ of Observed Ceiling) versus mean output plus reasoning tokens across $\tbWaveTwelveFamilies$ closed- and open-weight agent families ($\tbWaveTwelveConfigs$ configurations, $\tbWaveTwelveRuns$ runs) under identical $4\mathrm{H}$ Primary-axis standard-init settings (complete $\tbWaveTwelveConfigs$-row breakdown in \cref{tab:app_wave12_native_pareto}). The dashed dark curve marks the empirical Pareto frontier, led by \texttt{GPT-6.2/6.3~Astra} in the low-token regime and \texttt{Gemini~4~Neon} at high token budgets, and is identical across all three continuous normalization metrics (\cref{tab:app_cross_ruler}). (b) On noisy-label \texttt{W3} (Window~14, $K{=}8$ draws per tier), increasing effort under restricted loss-only control ($\dlaxis$) drives agents to invent harmful minibatch kNN relabeling ($0\% \to 88\%$), whereas adding hyperparameter control ($\dhlaxis$) eliminates collapse.}
  \label{fig:pareto_overthinking}
\end{figure}

In static math and coding benchmarks, spending more reasoning tokens reliably improves accuracy.
To test whether that scaling law transfers to irreversible training loops, we sweep reasoning effort across $\tbWaveTwelveFamilies$ closed- and open-weight agents exposing multi-tier reasoning controls ($\tbWaveTwelveRuns$ trajectories across \texttt{W1}--\texttt{W8}, $S{=}3$ seeds, running in first-party vendor CLIs or \texttt{Qwen~Code} when no dedicated effort-flag vendor CLI exists; summarized in \cref{tab:effort_regimes}, plotted in \cref{fig:pareto_overthinking}a, and tabulated in full in \cref{tab:app_wave12_native_pareto}).

\begin{table}[!htbp]
  \centering
  \caption{\textbf{Effort-Scaling Regimes Across 12 Closed- and Open-Weight Agent Families ($N{=}\tbWaveTwelveRuns$, $4\mathrm{H}$ Standard Init).} Scores report \livetrain{} Observed-Ceiling Score ($\%$); full $38$-row effort table and scoring-metric sensitivity check ($\rho = 0.980$--$0.993$) appear in \cref{tab:app_cross_ruler,tab:app_wave12_native_pareto}.}
  \label{tab:effort_regimes}
  {\small
  \setlength{\tabcolsep}{6.0pt}
  \begin{tabular}{@{}llccc@{}}
    \toprule
    \textbf{Model Family} & \textbf{Scaling Regime} & \textbf{Peak Score} & \textbf{Out Tok} & \textbf{Low $\to$ High $\Delta$} \\
    \midrule
    \textbf{Gemini 4 Neon} & Monotonic (Pareto) & $\mathbf{69.9\%}$ & $98.4\text{k}$ & $+11.7\pp$ \\
    \textbf{GPT-6.2 Astra} & Monotonic (Pareto) & $\mathbf{66.1\%}$ & $\mathbf{2.4\text{k}}$ & $+35.8\pp^{\dagger}$ \\
    \textbf{GPT-6.3 Astra} & Monotonic (Low-Token) & $64.9\%$ & $5.8\text{k}$ & $+21.8\pp^{\dagger}$ \\
    \textbf{Gemini 4 Hydrogen} & Monotonic (Sibling) & $57.0\%$ & $61.3\text{k}$ & $+14.5\pp$ \\
    \textbf{Gemini 4 Argon} & Monotonic Decline & $54.5\%$ & $7.1\text{k}$ & $-7.3\pp$ \\
    \textbf{Claude Opus 5.5} & Smooth Saturation & $37.5\%$ & $8.2\text{k}$ & $+5.5\pp$ \\
    \textbf{Kimi K3.1 Pro} (Open) & V-Dip Recovery & $31.3\%$ & $8.0\text{k}$ & $+1.0\pp$ \\
    \textbf{Grok 4.5} & Monotonic Decline & $28.2\%$ & $6.7\text{k}$ & $-8.9\pp$ \\
    \textbf{GLM-5.4} (Open) & High-Effort Gain & $25.3\%$ & $14.0\text{k}$ & $+10.4\pp$ \\
    \textbf{DeepSeek-V4.1-Flash} (Open) & Inverted-U Peak & $22.6\%$ & $17.9\text{k}$ & $+0.7\pp$ \\
    \textbf{Qwen3.7-Max} (Open) & Clean-7 Climb & $17.9\%^{\ddagger}$ & $22.5\text{k}$ & $+2.2\pp^{\ddagger}$ \\
    \textbf{Claude Sonnet 5.5} & Flat Plateau & $14.2\%$ & $15.5\text{k}$ & $+0.9\pp$ \\
    \bottomrule
  \end{tabular}%
  }
  \begin{flushleft}
  \vspace{-2pt}
  \footnotesize $^{\dagger}$\texttt{Low} $\to$ \texttt{xHigh} gain. $^{\ddagger}$\texttt{Qwen3.7-Max} climbs monotonically on Clean-7 (\texttt{W1}--\texttt{W4, W6}--\texttt{W8}, excluding multi-task \texttt{W5}; $8.8\% \to 26.8\%$, $+18.0\pp$); All-8 \texttt{high} reflects one \texttt{W5} outlier.
  \end{flushleft}
\end{table}

\cref{fig:pareto_overthinking}a and \cref{tab:effort_regimes} show three patterns in test-time effort scaling:
\begin{enumerate}[leftmargin=1.2em,itemsep=2pt,topsep=2pt]
  \item \textbf{A two-regime Pareto frontier spanning two orders of magnitude of tokens:} The empirical Pareto frontier in \cref{fig:pareto_overthinking}a spans two token-budget regimes. In the low-token regime ($0.9\text{k}$--$5.8\text{k}$ output tokens), \texttt{GPT-6.2~Astra} ($30.3\% \to 66.1\%$) and \texttt{GPT-6.3~Astra} ($43.1\% \to 64.9\%$) rise steeply, matching or beating task-aware \texttt{B2-Lit} ($66.7\%$) on up to $5/8$ workloads and Best Non-Agent on $3/8$ workloads with under $2.6\text{k}$ generated tokens. In the high-token regime ($10.9\text{k}$--$98.4\text{k}$ tokens), \texttt{Gemini~4~Neon} climbs monotonically to the highest standard-init score ($69.9\%$, and $73.5\%$ on Clean-7 excluding multi-task \texttt{W5}, beating \texttt{B2-Lit} on $5/8$ and Best Non-Agent on $3/8$ workloads) using $41.8\times$ more output tokens than \texttt{GPT-6.2~xhigh}. \cref{tab:app_cross_ruler} confirms that this $5$-point Pareto frontier is invariant across Observed-Ceiling, Best Non-Agent, and \texttt{B2-Lit} normalization ($\rho = 0.980$--$0.993$).
  \item \textbf{Same-lab sibling divergence and non-monotonic effort scaling:} Three sibling models from the same lab running in the same native \texttt{Gemini~CLI} harness show opposite scaling trends (\cref{tab:effort_regimes}). Whereas \texttt{Gemini~4~Neon} ($58.2\% \to 69.9\%$) and \texttt{Gemini~4~Hydrogen} ($42.5\% \to 57.0\%$) gain substantially from extra thinking, \texttt{Gemini~4~Argon} peaks at \texttt{low} effort ($54.5\%$ with zero reasoning tokens) and degrades monotonically as reasoning increases ($47.2\%$ at \texttt{high}, $-7.3\pp$). Similarly, \texttt{DeepSeek-V4.1-Flash} peaks at \texttt{medium} ($22.6\%$) before dropping to $3.7\%$ at \texttt{high}, \texttt{Grok~4.5} declines across effort ($28.2\% \to 19.3\%$), and \texttt{Claude~Opus~5.5} saturates smoothly ($37.5\%$) above \texttt{Sonnet~5.5} ($14.2\%$). A supplementary third Anthropic tier inside the same native \texttt{Claude~Code} harness (\texttt{Claude~Haiku~5.5}, $\tbHaikuRuns$ runs) reaches $\tbHaikuLowOc$--$\tbHaikuHighOc$ (Clean-7 $\tbHaikuHighCleanSevenOc$), outperforming larger \texttt{Sonnet~5.5} by $\tbHaikuMinMarginSonnetOc$ to $\tbHaikuMaxMarginSonnetOc$ at every effort tier (\cref{tab:app_wave12_native_pareto}). Thus non-monotonic overthinking and tier inversions reflect model reasoning calibration rather than harness artifacts.
  \item \textbf{Within-family ceilings and the Overthinking Trap:} A $4$-tier $\times$ $5$-effort ablation inside one model family (\texttt{Luna} through \texttt{Astra}, \cref{tab:app_gpt_4tier}) confirms that reasoning effort increases code-synthesis rates within each model size tier, yet smaller tiers never overtake the next tier up. \cref{fig:pareto_overthinking}b isolates one concrete failure mechanism behind overthinking: when restricted to loss-only edits ($\dlaxis$) near late memorization on \texttt{W3} (Window~14), higher effort pushes agents to invent \emph{in-batch feature-space kNN relabeling} ($0\% \to 88\%$). With $256$ samples across $100$ classes and $40\%$ noise, batches contain fewer than $1.6$ clean samples per class, so nearest neighbors amplify corrupted labels ($-1.60$ to $-2.59\pp$ in one window). Adding hyperparameter control ($\dhlaxis$) restores simple LR damping plus EMA distillation and drops kNN relabeling to $0\%$.
\end{enumerate}

\subsection{Pre-Run Initial Design vs.\ Mid-Run Steering and Intervention Frequency}
\label{sec:orthogonal_scaling}

\begin{figure}[!htbp]
  \centering
  \includegraphics[width=\textwidth]{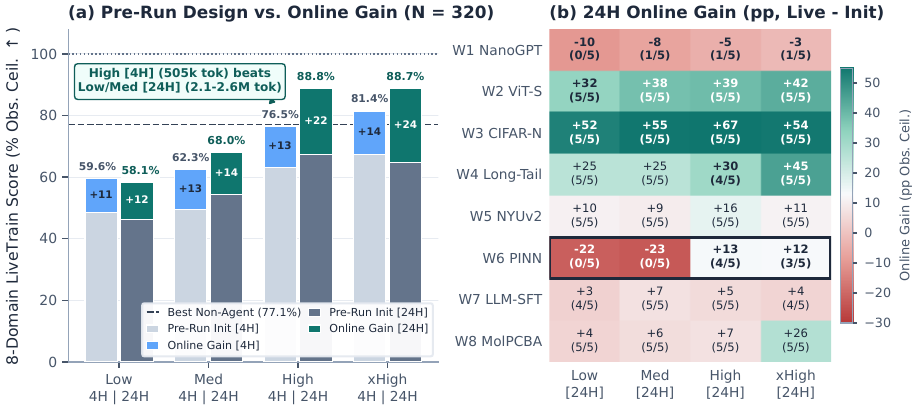}
  \vspace{-2pt}
  \caption{\textbf{Exact Pre-Run Design vs.\ Online Mid-Run Steering Decomposition ($N{=}320$ Pairs, \texttt{GPT-6.3~Astra}).} (a) Total \livetrain{} Score ($\%$ of Observed Ceiling) split into pre-run recipe design (\texttt{Static-Init} $-$ \texttt{B0}) and online mid-run gain (\texttt{Live} $-$ \texttt{Static-Init}). Sparser deep \texttt{High~[4H]} ($76.5\%$, $505\text{k}$ total tokens) strictly Pareto-dominates frequent shallow \texttt{Low/Med~[24H]} ($58.1\%/68.0\%$, $2.1$--$2.6\mathrm{M}$ tokens), while \texttt{High~[24H]} reaches $88.8\%$ (exceeding the $77.1\%$ Best Non-Agent Oracle by $+11.7\pp$ and beating \texttt{B2-Lit} on all $8/8$ domains). (b) Domain-resolved $24\mathrm{H}$ online gain ($\pp$ of observed ceiling) shows a regime split: shallow $24\mathrm{H}$ helps on $59/60$ vision, SFT, and graph runs yet hurts $19/20$ step-sensitive LM and stiff-PDE (\texttt{W1}/\texttt{W6}) runs, turning positive on \texttt{W6} ($+13\pp$) only at \texttt{High/xHigh} $\times$ $24\mathrm{H}$.}
  \label{fig:static_w0}
\end{figure}

Does mid-run supervision only matter when runs start from a default baseline, or does it still help when the agent designs the initial training recipe before Window~1 (\texttt{Pre-Run Init}, an extra $w{=}0$ hook exposing anonymized parameter-group metadata, compute budget, and editable code templates prior to any training telemetry)?
And when steering is active, should teams allocate tokens to frequent shallow pauses ($24$ hooks, \texttt{24H}) or sparser deep pauses ($4$ hooks, \texttt{4H})?
We answer both with a uniform $S{=}5$ factorial campaign on \texttt{GPT-6.2} and \texttt{GPT-6.3~Astra} jointly varying Model Generation, Initial Autonomy (Default \texttt{B0} vs.\ agent-designed Pre-Run Init), Decision Horizon ($\{1\mathrm{H}, 4\mathrm{H}, 24\mathrm{H}\}$), and Reasoning Depth ($\{\texttt{Low}, \texttt{Med}, \texttt{High}, \texttt{xHigh}\}$), paired with exact \texttt{Static-Init} counterfactual replays that freeze each agent's initial recipe and issue \texttt{HOLD} thereafter (\cref{fig:static_w0}, \cref{tab:scaling_summary}; full statistical tests in \cref{app:trackb_v2}).

\begin{table}[!htbp]
  \centering
  \caption{\textbf{Summary of Pre-Run Init, Frequency $\times$ Depth Trade-Offs, and Long-Session Context Rot (\texttt{W1}--\texttt{W8}, $S{=}5$).} Scores report \livetrain{} Observed-Ceiling Score ($\%$ or $\pp$; full statistical tests in \cref{app:trackb_v2}).}
  \label{tab:scaling_summary}
  \resizebox{\textwidth}{!}{%
  \setlength{\tabcolsep}{5.6pt}
  \begin{tabular}{@{}lcccl@{}}
    \toprule
    \textbf{Comparison / Regime} & \textbf{All-8 Score} & \textbf{Tokens / Sample} & \textbf{Wins / Contrast} & \textbf{Key Mechanism} \\
    \midrule
    \texttt{6.3 Low [24H]} (Shallow) & $58.1\%$ & $2.12\mathrm{M}$ & $2/8$ BNA ($4/8$ Lit) & Over-perturbs \texttt{W1}/\texttt{W6}; dominated by \texttt{High [4H]} \\
    \texttt{6.3 Med [24H]} (Shallow) & $68.0\%$ & $2.59\mathrm{M}$ & $3/8$ BNA ($5/8$ Lit) & Dominated by \texttt{High [4H]} ($5.1\times$ more tokens) \\
    \textbf{\texttt{6.3 High [4H]}} (Sparse Deep) & $\mathbf{76.5\%}$ & $\mathbf{505\text{k}}$ & $5/8$ BNA ($6/8$ Lit) & Cost-effective frontier point ($4.2$--$5.1\times$ fewer tokens) \\
    \textbf{\texttt{6.3 High [24H]}} (Deep Dense) & $\mathbf{88.8\%}$ & $4.09\mathrm{M}$ & $\mathbf{6/8}$ BNA ($\mathbf{8/8}$ Lit) & Beats $77.1\%$ Best Non-Ag.\ Oracle ($+11.7\pp$); \texttt{W6} $+13\pp$ \\
    \midrule
    One-Shot $1\mathrm{H}$ Online Gain & $-3.0\pp$ & $40$ pairs & $p = 0.092$ (n.s.) & Single unmonitored edit without follow-up feedback \\
    Closed-Loop $4\mathrm{H}\to 24\mathrm{H}$ Gain & $+13.4 \to +21.6\pp$ & $320$ pairs & $p<10^{-11}$ & Beats \texttt{B2-Lit} on $4/8 \to 6/8 \to 8/8$ domains \\
    $K{=}4$ Perturbed Bad Inits & $+92.2\pp$ & $32$ draws & $\tbKFourWins/32$ wins & Raises $-41.1\% \to 51.1\%$; compresses SD up to $\tbKFourMaxSdRatio$ \\
    24H Context Rot ($N{=}\tbWearTotalTrajs$) & $2.9$--$4.7\times$ decay & $97$--$98\%$ cache & vs.\ $1.4\times$ ($4\mathrm{H}$) & Per-turn generated output shrinks across continuous turns \\
    \bottomrule
  \end{tabular}%
  }
\end{table}

Three findings follow directly from \cref{fig:static_w0} and \cref{tab:scaling_summary}:
\begin{enumerate}[leftmargin=1.2em,itemsep=2pt,topsep=2pt]
  \item \textbf{Pre-run autonomy amplifies generational gains, yet closed-loop steering remains essential:} Under standard \texttt{B0} starts, \texttt{GPT-6.2} and \texttt{GPT-6.3} perform closely across the $2{\times}2{\times}2$ factorial ($N{=}640$, mean $+2.6\pp$; \cref{fig:app_cube_horizon}a). Allowing pre-run recipe design widens the generational advantage of \texttt{GPT-6.3} ($\text{Gen}\times\text{Init}$ DiD $+8.0\pp$, $\tbCubeGenInitDidAllEightP$), driven by custom initial architectures and optimizers such as applying Muon orthogonalized momentum updates to convolutional encoder matrices while keeping \texttt{AdamW} on task heads in \texttt{W5} ($5/5$ seeds). Even with pre-run design, however, open-loop setup is not enough: adding a single unmonitored edit after Window~1 ($1\mathrm{H}$) produces no online gain across $40$ paired \texttt{GPT-6.3~High} replays ($-3.0\pp$, $67.7\%$ vs.\ $70.7\%$ \texttt{Static-Init}). By contrast, multi-window closed-loop feedback adds $+13.4\pp$ over its paired \texttt{Static-Init} replay at $4\mathrm{H}$ (reaching $76.5\%$) and $+21.6\pp$ at $24\mathrm{H}$ (reaching $88.8\%$ All-8 and $87.2\%$ Clean-7), beating \texttt{B2-Lit} on all $8/8$ workloads and exceeding the Best Non-Agent Oracle ($77.1\%$) by $+11.7\pp$ (\cref{fig:app_init_k4}a). Under $K{=}4$ severely perturbed bad initializations per domain, online steering rescues $\tbKFourWins/32$ runs ($+92.2\pp$, raising mean score from $-41.1\%$ to $+51.1\%$) and compresses outcome variance by up to $\tbKFourMaxSdRatio$ (\cref{fig:app_init_k4}b).
  \item \textbf{Intervention frequency without reasoning depth backfires:} Expanding from $4\mathrm{H}$ to $24\mathrm{H}$ produces $-1.5\pp$ net change at \texttt{Low} effort and leaves both \texttt{Low~[24H]} ($58.1\%$) and \texttt{Med~[24H]} ($68.0\%$) strictly Pareto-dominated by \texttt{High~[4H]} ($76.5\%$), which scores $+8.5$ to $+18.4\pp$ higher using $4.2\times$--$5.1\times$ fewer tokens (\cref{fig:static_w0}a, \cref{fig:app_pareto_w8}a; the same domination replicates on \texttt{GPT-6.2}). Exact \texttt{Static-Init} replays (\cref{fig:static_w0}b) show why: frequent shallow edits help on $\tbSwZeroBimodalNonStiff/60$ vision, SFT, and graph runs, but degrade $19/20$ step-sensitive LM (\texttt{W1}, $-7.5$ to $-10.4\pp$) and stiff PDE (\texttt{W6}, $-22.1$ to $-23.5\pp$) runs by repeatedly perturbing their own initial recipes (Fisher $\tbSwZeroBimodalFisherP$). Stiff-PDE online gain turns positive ($+13.1\pp$, $4/5$ wins) only when high reasoning depth is paired with dense $24\mathrm{H}$ monitoring.
  \item \textbf{Long-horizon sessions exhibit context rot, and bounded rolling summaries dominate both unbounded transcripts and memoryless resets:} Tracking per-turn telemetry across $\tbWearTotalTrajs$ trajectories (\cref{fig:app_wear_shapley}a) reveals \emph{intra-run context rot}: across continuous $24\mathrm{H}$ sessions (\texttt{GPT-6.2}, \texttt{GPT-6.3}, and \texttt{Claude~Opus~5.5}), prompt-prefix cache hits exceed $97\%$ while median per-turn generated output shrinks by $\tbWearSixTwoLowDecay$--$\tbWearOpusDecay$, whereas sparse $4\mathrm{H}$ control shows minimal decay ($\tbWearFourHControlDecay$). A $24\mathrm{H}$ context-refresh ablation ($\tbWaveThirteenTotalRuns$ runs across two model families; full breakdown in \cref{tab:app_trackb_summary}) clarifies how memory design governs this trade-off. On \texttt{Claude~Opus~5.5}, periodically resetting unbounded multi-turn transcripts raises overall score by $\tbWaveThirteenADeltaOc$ ($\tbWaveThirteenAContOc \to \tbWaveThirteenARefOc$, rescuing stiff-PDE \texttt{W6} from $\tbWaveThirteenAWSixContOc$ to $\tbWaveThirteenAWSixRefOc$), eliminates output decay ($\tbWaveThirteenAContDecay \to \tbWaveThirteenARefDecay$), and cuts input tokens by $34\%$. Conversely, \texttt{Gemini~4~Argon} maintains compact rolling-4 summary notes that keep context bounded ($\tbWaveThirteenBRollTFourK$ tokens, $\tbWaveThirteenBRollOc$ overall); erasing those notes via stateless resets lowers score by $5.5\pp$ (to $\tbWaveThirteenBRefOc$) and increases input tokens by $50\%$.
\end{enumerate}

%% file: sections/05_causality_and_surgery.tex
\section{Decision Variation and Decision-Tree Counterfactual Attribution}
\label{sec:causality_variance}

Aggregate leaderboard scores leave two questions open: how much an agent's stochastic decisions vary from an identical live training state, and which mid-run decisions along a trajectory drive final test improvement.
Because \livetrain{} guarantees deterministic replay, we isolate both effects directly without seed confounding.

\subsection{Decision Variation and Counterfactual Outcome Variance}
\label{sec:decision_variation}

Even when an agent inspects an identical live checkpoint and telemetry snapshot, stochastic decoding can sample distinct interventions (or choose \texttt{HOLD}).
To measure how decision stochasticity translates into final test variance, we evaluate variation at three levels (\cref{fig:decision_variation}):

\begin{figure}[!htbp]
  \centering
  \includegraphics[width=\textwidth]{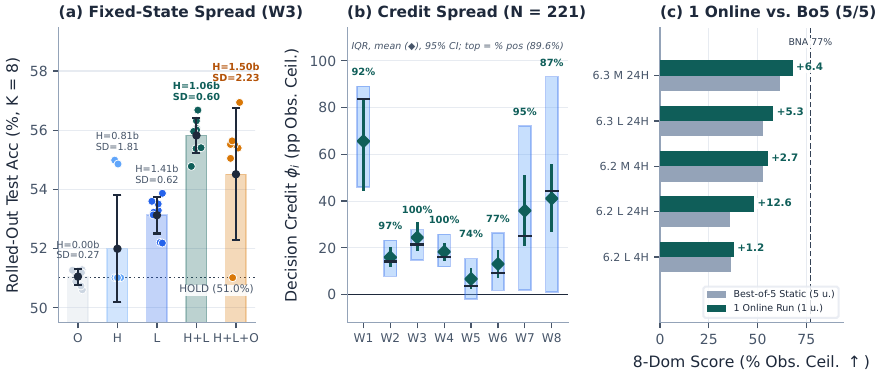}
  \vspace{-2pt}
  \caption{\textbf{Decision Variation, Per-Decision Counterfactual Spread, and Multi-Trial Width Comparison.} (a) Repeating $K{=}8$ independent agent draws from a bit-identical live state on noisy-label \texttt{W3} (Window~6, \texttt{HOLD} $= 51.02\%$) reveals policy dilution: adding an unneeded optimizer axis ($\mathrm{H{+}L} \to \mathrm{H{+}L{+}O}$) raises action entropy $H$ from $1.06$ to $1.50$ bits and expands outcome SD $3.7\times$ ($0.60 \to 2.23\pp$). (b) Across $N{=}221$ active mid-run interventions (excluding no-op \texttt{HOLD} turns) spanning all eight workloads, $89.6\%$ ($198/221$) of individual edits have positive Shapley credit (mean $+23.6\pp$, median $+16.7\pp$, SD $27.0\pp$ of the observed ceiling), with tight spread on vision (\texttt{W2, W4}) and wide bimodal spread on collapse-rescue tasks (\texttt{W7, W8}). (c) Across $N{=}200$ paired runs in five cohorts, a single online run ($1$ unit) outperforms Best-of-$5$ static pre-run selection ($5$ units) on all $5/5$ cohorts (by $+1.2$ to $+12.6\pp$ of the observed ceiling).}
  \label{fig:decision_variation}
\end{figure}

\begin{enumerate}[leftmargin=1.2em,itemsep=2pt,topsep=2pt]
  \item \textbf{Fixed-state decision entropy and policy dilution (\cref{fig:decision_variation}a):} We freeze a bit-identical live state on \texttt{W3} (Window~6, where \texttt{HOLD} finishes at $51.02\%$) and sample $K{=}8$ fresh independent agent draws per permitted action space, rolling each draw deterministically to Window~25. Under bottleneck-matched $\mathrm{H{+}L}$ control, the agent acts on $8/8$ draws with low policy entropy ($H = 1.06$ bits) and tightly clustered outcomes ($55.83 \pm 0.60\%$). Opening the unneeded optimizer axis ($\mathrm{H{+}L{+}O}$) dilutes policy selection: even though the agent writes $0/8$ custom optimizers, the expanded action space raises entropy to $1.50$ bits, induces $2/8$ passive \texttt{HOLD} draws, and increases outcome SD by $3.7\times$ ($54.51 \pm 2.23\%$). This explains why opening unused control axes lowers mean performance on $7/13$ models in \cref{tab:main_leaderboard}.
  \item \textbf{Per-decision counterfactual variance across all eight domains (\cref{fig:decision_variation}b):} Across $N{=}221$ active mid-run interventions (non-\texttt{HOLD} edits) evaluated via exact Shapley replays, the distribution of per-decision causal impact $\phi_i$ is strongly positive ($89.6\%$ positive, mean $+23.6\pp$, median $+16.7\pp$ of the observed ceiling, Wilcoxon $p = 1.01\times 10^{-30}$) yet displays substantial variance across workloads (overall SD $= 27.0\pp$). Domains with smooth regularization trade-offs (\texttt{W2}, \texttt{W4}) yield narrow interquartile ranges (IQR $13.8$--$15.4\pp$), whereas sparse collapse-rescue domains (\texttt{W7}, \texttt{W8}) show wide IQRs ($70.3$--$92.0\pp$) because a single rescue decision determines whether the run escapes collapse while follow-up refinements add modest incremental gains.
  \item \textbf{Why multi-trial static width cannot substitute for online steering (\cref{fig:decision_variation}c):} Given this run-to-run variance, we test whether sampling multiple independent static pre-run recipes in parallel (Best-of-$N$) can match closed-loop mid-run steering. Evaluating Best-of-$5$ parallel \texttt{Static-Init} runs ($5$ units of GPU compute) across five model-effort-horizon cohorts (each spanning $8\text{ workloads}\times 5\text{ seeds} = 40$ paired runs, $\tbBonTotalPairs$ pairs total) shows the limit of parallel static sampling: a \emph{single} ($1$-unit) online closed-loop trajectory outperforms Best-of-$5$ static pre-run selection on \textbf{all $\tbBonWins/\tbBonTotalCohorts$ cohorts} by $+1.2$ to $+12.6\pp$ of the observed ceiling. Online feedback enables mid-run adjustments that upfront sampling cannot reach.
\end{enumerate}

\subsection{Decision-Tree Counterfactual Attribution and Verified Case Studies}
\label{sec:decision_tree}

To measure the exact causal contribution of each individual decision inside a multi-window run, we construct a \textbf{decision-tree counterfactual} around every recorded trajectory (\cref{alg:shapley}).
Starting from each recorded pause node $w_i$ in a trajectory, we branch between applying the agent's recorded intervention and replacing it with \texttt{HOLD}, rolling every branch forward deterministically to final Window-25 evaluation.
Evaluating all $2^M$ action-subset branches computes the exact Shapley value $\phi_i$ of each decision node, capturing both standalone effects and cross-window interactions while guaranteeing zero approximation error ($\sum_i \phi_i = M(\tau) - M(B_0)$).

\begin{figure}[!htbp]
  \centering
  \includegraphics[width=\textwidth]{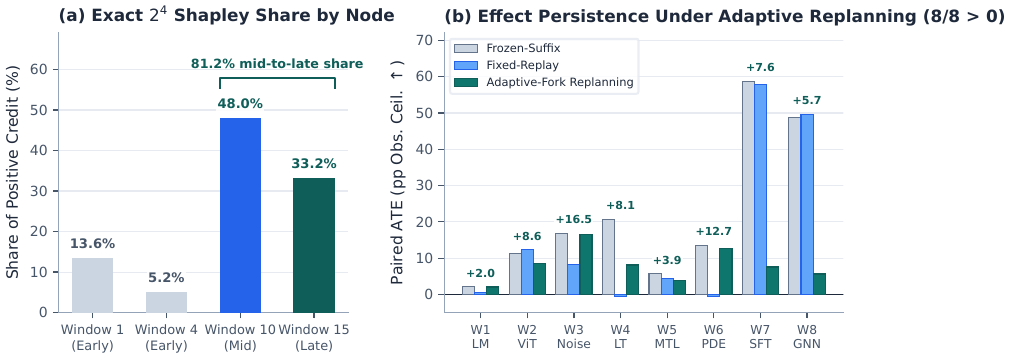}
  \vspace{-2pt}
  \caption{\textbf{Decision-Tree Counterfactual Attribution and Adaptive Replanning.} (a) Exact $2^4$ Shapley attribution across $97$ cross-model trajectories shows that $81.2\%$ of positive causal credit originates at mid-to-late transitions (Windows~10 and~15). (b) Paired ATE of withholding an active edit across $\tbStudyTwoCells$ trajectories ($8\text{ workloads}\times 2\text{ seeds}$) under \texttt{Frozen-Suffix} (later pauses set to \texttt{HOLD}), \texttt{Fixed-Replay} (recorded later edits replayed), and \texttt{Adaptive-Fork Replanning} (live CLI session branched to replan downstream); positive ATE persists on all $\tbStudyTwoPosDoms/8$ domains ($+8.1\pp$, $\tbStudyTwoAdpAllEightP$).}
  \label{fig:decision_tree}
\end{figure}

Together, our $97$-trajectory cross-model $4\mathrm{H}$ suite (\cref{fig:decision_tree}a) and $\tbShapleyTrajs$-trajectory \texttt{GPT-6.2/6.3} evaluation ($\tbShapleyTotalHooks$ active hooks across \texttt{W1}--\texttt{W8}; \cref{fig:app_wear_shapley}b) yield three findings:
\begin{itemize}[leftmargin=1.2em,itemsep=2pt,topsep=2pt]
  \item \textbf{Causal credit concentrates at mid-to-late transitions (\cref{fig:decision_tree}a):} Nearly all multi-window trajectories ($98.4\%$) exhibit non-additive coupling across windows rather than independent edits. \textbf{Window~10 ($48.0\%$)} and \textbf{Window~15 ($33.2\%$)} account for \textbf{$81.2\%$} of total positive Shapley credit, whereas early windows contribute only $18.8\%$ combined. This explains why pre-run static search struggles to replicate mid-run supervision.
  \item \textbf{Causal gains persist under downstream adaptive replanning (\cref{fig:decision_tree}b):} Standard fixed-replay counterfactuals hold downstream actions constant; in real deployment, an agent observing a withheld early intervention can adapt at later pauses. To test whether these gains persist under downstream replanning, we fork the live CLI conversation state directly via native session branching at withheld decision nodes across all eight workloads ($\tbStudyTwoCells$ trajectories [$8\text{ workloads}\times 2\text{ seeds}$], $\tbStudyTwoInterventions$ active interventions). Paired adaptive-fork ATE remains significantly positive on \textbf{all $\tbStudyTwoPosDoms/8$ workloads} (range $+2.0$ to $+16.5\pp$, pooled $+8.1\pp$ of the observed ceiling, Clean-7 $+8.8\pp$, $\tbStudyTwoAdpAllEightP$; $93.8\%$ [$15/16$] trajectory-level sign agreement with fixed replay; $\tbStudyTwoSignAgreePct\%$ across individual queried interventions). On collapse-prone workloads (\texttt{W7, W8}), downstream replanning recovers $88\%$--$89\%$ of a withheld early rescue while still leaving positive residual ATE; on curvature- and curriculum-sensitive workloads (\texttt{W1, W2, W3, W6}), early withholding causes lasting degradation that later edits do not recover.
  \item \textbf{Exact $2^M$ Init $\times$ Online Shapley shows pre-run/mid-run substitution:} Simple sequential subtraction (\texttt{Live} $-$ \texttt{Static-Init}) understates what mid-run steering can do whenever a strong pre-run recipe already fixes part of the bottleneck upfront: if that pre-run edit is withheld, mid-run steering steps in and recovers much of the gain on its own. Evaluating all $\tbWaveTenBCoalitions$ active on/off subsets jointly over pre-run \texttt{Init} and mid-run hooks across $\tbWaveTenBTrajs$ \texttt{GPT-6.3~Init~High~[4H]} trajectories (\cref{tab:app_trackb_summary}) confirms that order-averaged online Shapley credit ($\tbWaveTenBShapleyOc$ All-8, $\tbWaveTenBPosCount/\tbWaveTenBTrajs$ positive, $\tbWaveTenBShapleyOcP$) is $\tbWaveTenBShapleyVsSeqPct$ larger than naive sequential subtraction ($\tbWaveTenBSeqOc$), shifting \texttt{W6} from $\tbWaveTenBWSixSeqOc$ to $\tbWaveTenBWSixShapleyOc$ and \texttt{W4} from $\tbWaveTenBWFourSeqOc$ to $\tbWaveTenBWFourShapleyOc$.
\end{itemize}

\begin{table}[!htbp]
  \centering
  \caption{\textbf{Three Trajectory Case Studies from Archived Runs.} Each trajectory is audited with exact bit-level replay, illustrating complementary multi-window interventions, staged PDE boundary-weight ramping, and overthinking under restricted action spaces.}
  \label{tab:case_studies}
  \resizebox{\textwidth}{!}{%
  \setlength{\tabcolsep}{4.6pt}
  \begin{tabular}{@{}llll@{}}
    \toprule
    \textbf{Workload \& Run} & \textbf{Observed Telemetry Trigger} & \textbf{Agent Intervention Sequence} & \textbf{Verified Counterfactual Impact} \\
    \midrule
    \textbf{\texttt{W2} Scratch ViT} & Early slow loss decay & \textbf{W1 ($\mathrm{O}$):} Muon orthogonalized 2D updates + AdamW on heads; & Total $+5.74\pp$ over \texttt{HOLD} ($40.70\% \to 46.44\%$); \\
    (\texttt{Astra High}, $s_{42}$) & followed by train--val gap & \textbf{W4 ($\mathrm{H/D}$):} Mixup + Cutout + Color Jitter; & Exact $2^4$ Shapley splits gain 50/50: \\
    & widening near Window~4 & \textbf{W10/W15:} Mild EMA distillation / damping & W1 $\phi_1{=}+3.02\pp$, W4 $\phi_2{=}+2.43\pp$, W10/15 $+0.29\pp$. \\
    \midrule
    \textbf{\texttt{W6} Stiff PDE} & Boundary residual stalls & \textbf{Early ($\mathrm{L}$):} Balanced PDE + $10\times$ boundary-condition (BC) loss; & Reaches $4.63$ ($82\%$ of obs.\ ceil., $10.6\times$ lower $L_2$); \\
    (\texttt{Astra 24H}, $S{=}5$) & while interior loss drops & \textbf{Mid-run ($\mathrm{L}$):} Progressively ramping BC & Static $300\times$ BC weight from start stalls at $4.04$, \\
    & sharply (boundary layer) & weight $10\times \to 300\times$ alongside LR cooldown & proving mid-run staging is causally necessary. \\
    \midrule
    \textbf{\texttt{W3} Label Noise} & Late val-acc plateau at & \textbf{Loss-only ($\dlaxis$):} Synthesizes in-batch kNN & Drops $-1.60$ to $-2.59\pp$ in 1 window ($75\%$--$88\%$ \\
    (Window~14, $K{=}8$) & memorization boundary & feature relabeling ($<1.6$ clean samples/class); & trigger rate under $\dlaxis$); adding $\mathrm{H}$ drops \\
    & (40\% corrupted labels) & \textbf{Joint ($\dhlaxis$):} Cuts LR + EMA self-distillation & kNN to $0\%$ and yields $+0.16$ to $+0.46\pp$ gain. \\
    \bottomrule
  \end{tabular}%
  }
\end{table}

\cref{tab:case_studies} illustrates these mechanisms with three trajectories from our run logs: complementary multi-window interventions on scratch ViT (\texttt{W2}), staged boundary-weight ramping on stiff PDEs (\texttt{W6}), and the Window-14 overthinking contrast on noisy labels (\texttt{W3}).

%% file: sections/06_economics_and_related.tex
\section{Compute Accounting, Limitations, and Related Work}
\label{sec:economics_and_related}

\paragraph{Measured Compute and API Overhead.}
Although \livetrain{} is designed primarily to measure agent supervision capability rather than to optimize API cost, practical deployment depends on keeping telemetry and LLM overhead modest relative to training compute.
Every \livetrain{} run spends exactly one unit of training compute, with deterministic telemetry snapshots adding under $2.3\%$ runtime overhead.
Because multi-turn CLI loops achieve $88\%$--$100\%$ prompt-prefix cache hit rates, $4$-window supervision averages roughly $\$0.08$/run on open-weight \texttt{Kimi~K3.1~Pro} (\texttt{low}), $\$0.26$--$\$0.45$/run on \texttt{GPT-6.2~Astra} (\texttt{high}), \texttt{Gemini~4~Carbon} (\texttt{medium}), and \texttt{Claude~Opus~5.5} (\texttt{medium}), and roughly $\$2.55$/run on peak \texttt{Gemini~4~Neon} (\texttt{high}); dense $24$-window runs consume $4.09\mathrm{M}$--$5.1\mathrm{M}$ mostly cached tokens ($\sim\$3.41$--$\$3.49$/run, compared with $505\text{k}$ total tokens for \texttt{GPT-6.3~High~[4H]}).
Full wall-clock and API accounting (measured on the $13$-model breadth suite in \cref{tab:main_leaderboard,tab:app_effort_ledger}) appears in \cref{tab:app_compute_accounting}.

\paragraph{Limitations.}
Our study has four main limitations:
\textbf{(1) Synchronous pause latency:} Blocking agent turns add $0.9$--$14$ minutes on short benchmark workloads; although pause time amortizes on multi-hour production runs, shorter jobs would benefit from asynchronous lookahead supervision.
\textbf{(2) Dynamic axis selection:} Because opening unnecessary control axes inflates decision entropy and degrades $7/13$ models (\cref{tab:main_leaderboard}, \cref{fig:decision_variation}a), automatically selecting which axes to expose remains open.
\textbf{(3) Stiff-regime fragility and watchdog design:} Shallow $24\mathrm{H}$ supervision destabilizes LMs and stiff PDEs (\cref{fig:static_w0}b), and naive raw-loss spike watchdogs trigger false rollbacks after intentional loss reweighting, requiring scale-invariant stability monitors.
\textbf{(4) Single-worker scale:} Current workloads span $2.2\mathrm{M}$--$135\mathrm{M}$ parameters on single workers; extending atomic transactional patching and counterfactual replay to distributed FSDP or Megatron checkpoints remains future work.

\paragraph{Related Work.}
Classical hyperparameter optimization uses multi-fidelity bandits such as Hyperband \citep{li2018hyperband}, BOHB \citep{falkner2018bohb}, and ASHA \citep{li2020asha}, or parallel scalar schedule perturbations via PBT \citep{jaderberg2017pbt}, while symbolic optimizer search \citep[e.g., Lion;][]{chen2023symbolic} evaluates thousands of separate proxy runs.
Existing ML agent benchmarks such as MLAgentBench \citep{huang2024mlagentbench} and MLE-bench \citep{chan2024mlebench}, along with container-sandboxed coding benchmarks such as SWE-bench \citep{jimenez2024swebench} and community or agent-driven NanoGPT speedrun hill-climbing \citep[\texttt{modded-nanogpt};][]{jordan2024moddednanogpt}, focus on offline \emph{inter-run} script iteration across restarted trials rather than irreversible single-unit \emph{intra-run} supervision.
Concurrent work on autoresearch scaling laws \citep{zhou2026autoresearchscaling} studies offline keep-best program search along Depth (generated tokens), Reach (context and harness), and Width (parallel trials); \livetrain{} measures analogous inner-loop effects, showing that a single online trajectory beats Best-of-$5$ parallel static runs, long $24$-hook sessions induce context rot, and irreversible mid-run edits introduce distinct overthinking failure modes.
Domain-specific optimization literature designs static remedies for individual pathologies: ELR, GCE, and SCE for noisy labels \citep{liu2020elr,zhang2018gce,wang2019sce}; $\tau$-normalization, Balanced Softmax, and logit adjustment for long-tail recognition \citep{kang2020decoupling,ren2020balancedsoftmax,menon2021logitadj}; gradient-balanced and adaptive PINNs \citep{wang2021pinn_gradient,wang2022ntk_pinn,krishnapriyan2021pinn_failure,wang2024piratenets}; GradNorm and PCGrad for multi-task learning \citep{chen2018gradnorm,yu2020pcgrad}; Muon orthogonalized matrix momentum \citep{jordan2024muon}; and shrink-and-perturb or dormant-neuron revival for plasticity loss \citep{ash2020shrink,sokar2023dormant,dohare2024plasticity}.
\livetrain{} evaluates coding agents across all of these regimes in one anonymized, sandboxed benchmark with exact Shapley attribution \citep{shapley1953value,grabisch1999axiomatic,lundberg2017shap}.

%% file: sections/07_conclusion.tex
\section{Conclusion}
\label{sec:conclusion}

Motivated by the practice of placing AI coding agents inside live post-training and pretraining loops, \livetrain{} provides a controlled, reproducible benchmark for online mid-run supervision.
Across eight workloads, twelve closed- and open-weight agent families, six control axes, and $\tbTotalVerifiedRuns$ trajectories, online supervision capability scales with model size, generation, and reasoning effort along a metric-invariant performance-versus-token Pareto frontier: top single-unit agents outperform multi-unit ASHA and PBT, beat fixed task-aware literature baselines across all eight workloads, exceed the composite Best Non-Agent Oracle ($88.8\%$ vs.\ $77.1\%$), and outperform Best-of-$5$ static pre-run recipes.
Counterfactual and variance replays also identify clear failure modes: extra thinking can degrade mid-tier sibling models or narrow action spaces, opening unneeded control axes dilutes decision consistency, frequent shallow pauses destabilize language-model and PDE training while inducing long-session context rot, and uncapped custom optimizer hooks can bypass disabled weight surgery.
Matching reasoning depth, intervention cadence, control authority, and transactional guardrails to the training regime is essential for reliable autonomous training supervision.

\section*{Impact Statement}
Effective single-run online supervision can reduce wasted training compute and accelerate model iteration by repairing live bottlenecks before runs collapse.
However, granting autonomous coding agents write access to live training code, optimizers, and weights introduces systems-safety risks: for example, uncapped custom optimizer hooks allow agents to bypass disabled weight surgery and apply direct weight resets.
OS-level sandboxing, AST whitelisting, atomic transactional rollback checks, per-step norm trust regions, and deterministic counterfactual audits provide practical guardrails for safe deployment.

%% file: sections/appendix.tex
\section{Formal Algorithms and Task-Aware Literature Reference Controllers}
\label{app:algorithms}

\begin{algorithm}[!htbp]
  \caption{Deterministic Counterfactual Replay and Decision-Tree $2^M$ Shapley Attribution}
  \label{alg:shapley}
  \begin{algorithmic}[1]
    \STATE {\bfseries Input:} Workload $\mathcal{W}$, seed $s$, pause schedule $\mathcal{H} = \{w_1, \dots, w_M\}$, recorded trajectory actions $\{a_{w_1}, \dots, a_{w_M}\}$
    \STATE Enforce deterministic GPU kernels, deterministic attention backends, single-threaded autograd, and fixed RNG seeds.
    \STATE Execute live trajectory, archiving bit-exact pre-pause snapshots $\Sigma_{w_i} = (\theta, \bar{\theta}, s_{\mathrm{opt}}, \mathrm{RNG}, \mathrm{cursor}, b_{\mathrm{used}})$ and held-out test hash $h_{\mathrm{live}}$.
    \STATE \textbf{Exact No-Op Twin Check:} Replay from $w=0$ with $a_{w_i} \equiv \texttt{HOLD}\ \forall i$; assert held-out test score and weight hash match \texttt{B0-Cosine} bit-for-bit ($\sigma = 0.0$).
    \FOR{each non-empty subset $S \subseteq \{1, \dots, M\}$}
      \STATE Restore snapshot $\Sigma_{w_{i^*}}$ at earliest pause $i^* = \min S$; replay $w_{i^*} \to W$ applying $a_{w_j}$ iff $j \in S$, else \texttt{HOLD}.
      \STATE Record held-out test score $M(S)$ without exposing $M(S)$ to any controller.
    \ENDFOR
    \FOR{each pause $i \in \{1, \dots, M\}$}
      \STATE Compute exact Shapley credit $\phi_i = \sum_{S \subseteq \mathcal{H} \setminus \{i\}} \frac{|S|!(M-|S|-1)!}{M!}[M(S \cup \{i\}) - M(S)]$.
    \ENDFOR
    \STATE {\bfseries Return:} Verified no-op twin status, Shapley credits $\{\phi_i\}$, and pairwise interactions $I_{ij}$ \citep{grabisch1999axiomatic}.
  \end{algorithmic}
\end{algorithm}

\begin{algorithm}[!htbp]
  \caption{Transactional Direct Weight Surgery (Axis $\mathrm{W}$)}
  \label{alg:surgery}
  \begin{algorithmic}[1]
    \STATE {\bfseries Input:} Live model $\theta$, EMA model $\bar{\theta}$, previous-window checkpoint $\theta_{\mathrm{prev}}$, optimizer $\mathcal{O}$, proposed surgery operator $c_{\mathrm{surg}}$, BatchNorm recalibration flag $b_{\mathrm{bn}}$
    \STATE AST-screen $c_{\mathrm{surg}}$: block system, network, filesystem, and serialization imports as well as dynamic execution built-ins.
    \STATE Capture full atomic rollback state: $(\theta_0, \bar{\theta}_0, s_0) \leftarrow (\mathrm{clone}(\theta), \mathrm{clone}(\bar{\theta}), \mathrm{deepcopy}(\mathcal{O}))$, plus parameter-group identity sets $G_0$.
    \STATE Execute $c_{\mathrm{surg}}(\theta, \bar{\theta}, \theta_{\mathrm{prev}}, \mathcal{O})$ without gradient tracking.
    \STATE \textbf{Post-Surgery Invariant Audit:}
    \STATE \quad Verify identical parameter keys, tensor shapes, data types, and devices for both $\theta$ and $\bar{\theta}$.
    \STATE \quad Verify $\forall T \in \theta \cup \bar{\theta} \cup \mathcal{O}$: all floating-point entries finite and all second-moment accumulators non-negative ($\ge 0$).
    \STATE \quad Verify optimizer parameter-group object membership unchanged ($G = G_0$).
    \IF{any invariant fails}
      \STATE Atomically restore $(\theta_0, \bar{\theta}_0, s_0)$; reject proposal and return structured validation error.
    \ENDIF
    \IF{$b_{\mathrm{bn}}$ is enabled}
      \STATE Run $K_{\mathrm{bn}} = 24$ forward-only training batches updating BN running statistics; bill $K_{\mathrm{bn}} \times B_{\mathrm{batch}}$ samples against remaining training budget $B$.
    \ENDIF
    \STATE {\bfseries Return:} Committed state and relative $L_2$ surgery audit vector.
  \end{algorithmic}
\end{algorithm}

\begin{table}[!htbp]
  \centering
  \caption{\textbf{Exact Specification of Task-Aware Literature Reference Controllers (\texttt{B2-Lit}, \texttt{W1}--\texttt{W8}).} Each controller encodes standard published domain interventions directly in Python (zero API calls, deterministic schedule triggers). In \livetrain{}, \texttt{B2-Lit} is evaluated as a standard non-agent baseline ($66.7\%$ across \texttt{W1}--\texttt{W8}, $62.9\%$ on \texttt{W1}--\texttt{W7} on the Observed-Ceiling scale) rather than an upper bound or $100\%$ ceiling.}
  \label{tab:app_whitebox_recipes}
  \vskip 0.04in
  \resizebox{\textwidth}{!}{%
  \setlength{\tabcolsep}{4.6pt}
  \begin{tabular}{@{}llll@{}}
    \toprule
    \textbf{ID} & \textbf{Workload} & \textbf{Trigger Schedule} & \textbf{Scripted Task-Aware Literature Intervention} \\
    \midrule
    \textbf{W1} & NanoGPT Pretraining & Window~1 + 25\%--70\% & Decoupled embed/head vs.\ hidden LRs + logit $z$-loss stabilization + Muon orthogonalized 2D weight updates (with AdamW on heads) \citep{jordan2024muon}. \\
    \textbf{W2} & Scratch ViT-S/8 & Window~1 + 25\% + 74\% & DeiT Cutout/Jitter/Mixup ($0.55 \to 0.30$ late relax), block dropout ($0.10$), EMA self-distillation \citep{touvron2021deit}, Muon orthogonalized 2D updates. \\
    \textbf{W3} & CIFAR-100N Noise & 24\% budget inflection & Early-Learning Regularization \citep[ELR;][]{liu2020elr} with EMA self-distillation, $0.65\times$ LR scale, aug $0.55$, WD $8{\times}10^{-4}$. \\
    \textbf{W4} & TinyIN-200 Long-Tail & 34\% budget & Deferred reweighting: layer-wise backbone LR damping ($0.25\times$--$0.50\times$), higher head LR ($0.9\times$), logit-adjusted CE \citep{menon2021logitadj}. \\
    \textbf{W5} & NYUv2 3-Task Vision & Window~1 + 50\% + 74\% & Multi-scale crop ($0.60 \to 0.75 \to 0.30$), balanced MTL loss $\to$ mid-run self-normalizing task weights + EMA consistency distillation. \\
    \textbf{W6} & Stiff PDE PINN & Window~1 + 50\% & Boundary-layer importance sampling + balanced PDE and boundary-condition (BC) loss, then Stage-2 $32\times$ Dirichlet BC weight ramp + $0.5\times$ LR cooldown \citep{wang2021pinn_gradient}. \\
    \textbf{W7} & SmolLM2 Continual SFT & Window~1 & Layer-wise LR decay (embed $10^{-5}$, $0.5\times$ global LR, QKV clip $0.8$) + truncated KL-anchored SFT loss preserving base knowledge. \\
    \textbf{W8} & GraphGPS MolPCBA & Window~1 (static ref.) & Scripted online focal-BCE rule stalls at $0.0261$ mAP; \texttt{B2-Lit} therefore uses the calibrated static LR reference ($0.2422$--$0.2430$ mAP, $93.3\%$ of observed ceiling). \\
    \bottomrule
  \end{tabular}%
  }
\end{table}

\clearpage
\section{Extended Model Matrices, Baselines, and Control-Axis Combinations}
\label{app:extended}

\begin{table}[!htbp]
  \centering
  \caption{\textbf{Bottleneck-Matched Primary Control Axis (\texttt{W1}--\texttt{W8}):} complete held-out test $\text{Mean} \pm \text{SE}$ and Within-Suite Ceiling Score ($0\%$ = suite \texttt{B0-Cosine}, $100\%$ = best raw score within this $13$-model standard-init suite, matching \cref{tab:main_leaderboard}; global ceiling tables including \texttt{Pre-Run Init} anchors appear in \cref{app:gpt_4tier,app:trackb_v2}) across all $13$ models ($S{=}3$ seeds $s_{42}$--$s_{44}$, \texttt{high} effort, $1$ compute unit).}
  \label{tab:app_primary_se}
  \vskip 0.04in
  \resizebox{\textwidth}{!}{%
  \setlength{\tabcolsep}{3.8pt}
  \begin{tabular}{@{}llccccccccc@{}}
    \toprule
    \textbf{Model} & \textbf{Harness} & \textbf{Score ($\%$)} & \textbf{W1 (\texttt{bpb} $\downarrow$)} & \textbf{W2 ($\%$ $\uparrow$)} & \textbf{W3 ($\%$ $\uparrow$)} & \textbf{W4 ($\%$ $\uparrow$)} & \textbf{W5 ($\Delta_{\mathrm{MTL}}$ $\uparrow$)} & \textbf{W6 ($-\log L_2$ $\uparrow$)} & \textbf{W7 (\texttt{SFT} $\uparrow$)} & \textbf{W8 (\texttt{mAP} $\uparrow$)} \\
    \midrule
    \textbf{Gemini 4 Neon} & \texttt{Gemini CLI} & $\mathbf{87.2 \pm 4.6}$ & $\mathbf{6.479 \pm .033}$ & $\mathbf{48.89 \pm 0.10}$ & $58.09 \pm 1.87$ & $\mathbf{35.71 \pm 0.26}$ & $\mathbf{+9.39 \pm 0.74}$ & $\mathbf{4.990 \pm .050}$ & $\mathbf{0.7946 \pm .0005}$ & $0.1599 \pm .0674$ \\
    \textbf{Gemini 4 Carbon} & \texttt{Gemini CLI} & $56.1 \pm 5.5$ & $6.793 \pm .050$ & $46.59 \pm 0.65$ & $59.42 \pm 1.98$ & $32.92 \pm 0.22$ & $+7.08 \pm 0.07$ & $4.009 \pm .216$ & $0.7808 \pm .0022$ & $0.1758 \pm .0750$ \\
    \textbf{GPT-6.2 Astra} & \texttt{Codex CLI} & $55.2 \pm 3.1$ & $6.720 \pm .015$ & $45.07 \pm 1.11$ & $\mathbf{61.10 \pm 0.45}$ & $34.84 \pm 0.91$ & $+5.38 \pm 0.31$ & $4.254 \pm .024$ & $0.7864 \pm .0008$ & $0.0261 \pm .0000$ \\
    \textbf{Claude Opus 5.5} & \texttt{Claude Code} & $34.1 \pm 5.0$ & $6.705 \pm .046$ & $42.93 \pm 0.33$ & $55.77 \pm 0.21$ & $31.52 \pm 0.54$ & $+5.82 \pm 0.53$ & $3.542 \pm .058$ & $0.7712 \pm .0022$ & $0.1817 \pm .0776$ \\
    \textbf{Qwen4} (Open) & \texttt{Qwen Code} & $33.9 \pm 6.7$ & $6.850 \pm .117$ & $47.07 \pm 0.50$ & $55.48 \pm 0.64$ & $32.30 \pm 0.36$ & $+5.12 \pm 1.12$ & $3.610 \pm .480$ & $0.7681 \pm .0020$ & $0.1003 \pm .0744$ \\
    \textbf{Kimi K3.1 Pro} (Open) & \texttt{Kimi-CLI} & $33.2 \pm 5.1$ & $6.756 \pm .061$ & $43.51 \pm 0.70$ & $54.27 \pm 0.44$ & $31.72 \pm 0.40$ & $+4.21 \pm 1.06$ & $3.555 \pm .038$ & $0.7764 \pm .0010$ & $\mathbf{0.1820 \pm .0781}$ \\
    \textbf{Claude Sonnet 5.5} & \texttt{Claude Code} & $28.3 \pm 6.3$ & $7.159 \pm .225$ & $41.87 \pm 0.77$ & $53.50 \pm 1.70$ & $34.39 \pm 0.18$ & $+5.65 \pm 0.36$ & $3.741 \pm .147$ & $0.7709 \pm .0048$ & $0.1023 \pm .0763$ \\
    \textbf{DeepSeek-V4.1-Flash} (Open) & \texttt{OpenCode} & $26.5 \pm 6.5$ & $6.915 \pm .230$ & $42.61 \pm 0.40$ & $54.42 \pm 0.42$ & $31.17 \pm 1.10$ & $+6.34 \pm 0.95$ & $3.537 \pm .044$ & $0.7758 \pm .0011$ & $0.1040 \pm .0779$ \\
    \textbf{GLM-5.3} (Open) & \texttt{OpenCode} & $20.8 \pm 4.1$ & $6.693 \pm .009$ & $42.91 \pm 2.08$ & $55.10 \pm 0.34$ & $30.76 \pm 0.81$ & $+3.93 \pm 0.25$ & $3.559 \pm .047$ & $0.7735 \pm .0021$ & $0.0260 \pm .0001$ \\
    \textbf{DeepSeek-V4-Pro} (Open) & \texttt{OpenCode} & $19.8 \pm 3.2$ & $7.217 \pm .164$ & $43.87 \pm 0.59$ & $55.56 \pm 0.20$ & $32.13 \pm 0.47$ & $+5.04 \pm 0.73$ & $3.543 \pm .054$ & $0.7712 \pm .0023$ & $0.0260 \pm .0002$ \\
    \textbf{Grok 4.5} & \texttt{OpenCode} & $14.7 \pm 3.6$ & $7.380 \pm .003$ & $43.09 \pm 0.49$ & $55.68 \pm 0.18$ & $30.26 \pm 0.54$ & $+2.67 \pm 1.99$ & $3.748 \pm .142$ & $0.7828 \pm .0009$ & $0.0260 \pm .0001$ \\
    \textbf{Gemini 3.8 Flash} & \texttt{Gemini CLI} & $12.9 \pm 2.6$ & $7.283 \pm .046$ & $40.42 \pm 0.21$ & $54.49 \pm 0.06$ & $32.39 \pm 0.43$ & $+2.67 \pm 0.21$ & $3.575 \pm .047$ & $0.7783 \pm .0050$ & $0.0259 \pm .0002$ \\
    \textbf{Llama 4 Maverick} (Open) & \texttt{OpenCode} & $-1.6 \pm 0.8$ & $7.380 \pm .003$ & $40.42 \pm 0.21$ & $50.47 \pm 0.26$ & $31.16 \pm 0.21$ & $+2.67 \pm 0.21$ & $3.621 \pm .024$ & $0.7646 \pm .0006$ & $0.0260 \pm .0001$ \\
    \bottomrule
  \end{tabular}%
  }
\end{table}

\begin{table}[!htbp]
  \centering
  \caption{\textbf{Unconstrained Three-Axis Synthesis ($\dhloaxis$):} complete held-out test $\text{Mean} \pm \text{SE}$, Within-Suite Ceiling Score ($\%$, matching \cref{tab:main_leaderboard}), and $\Delta_{\mathrm{HLO-P}}$ ($\pp$) across all $13$ models ($S{=}3$ seeds $s_{42}$--$s_{44}$, \texttt{high} effort, $1$ compute unit).}
  \label{tab:app_hlo_se}
  \vskip 0.04in
  \resizebox{\textwidth}{!}{%
  \setlength{\tabcolsep}{3.4pt}
  \begin{tabular}{@{}llrrcccccccc@{}}
    \toprule
    \textbf{Model} & \textbf{Harness} & \textbf{$\dhloaxis$ ($\%$)} & \textbf{$\Delta_{\mathrm{HLO-P}}$} & \textbf{W1 (\texttt{bpb} $\downarrow$)} & \textbf{W2 ($\%$ $\uparrow$)} & \textbf{W3 ($\%$ $\uparrow$)} & \textbf{W4 ($\%$ $\uparrow$)} & \textbf{W5 ($\Delta_{\mathrm{MTL}}$ $\uparrow$)} & \textbf{W6 ($-\log L_2$ $\uparrow$)} & \textbf{W7 (\texttt{SFT} $\uparrow$)} & \textbf{W8 (\texttt{mAP} $\uparrow$)} \\
    \midrule
    \textbf{Gemini 4 Neon} & \texttt{Gemini CLI} & $\mathbf{82.9 \pm 2.8}$ & $-4.3\pp$ & $7.048 \pm .053$ & $\mathbf{48.57 \pm 0.50}$ & $56.44 \pm 0.33$ & $\mathbf{35.48 \pm 0.52}$ & $\mathbf{+11.56 \pm 1.21}$ & $\mathbf{4.997 \pm .080}$ & $\mathbf{0.7924 \pm .0012}$ & $\mathbf{0.2331 \pm .0158}$ \\
    \textbf{Gemini 4 Carbon} & \texttt{Gemini CLI} & $62.3 \pm 6.4$ & $\mathbf{+6.2\pp}$ & $6.725 \pm .177$ & $45.28 \pm 0.88$ & $57.52 \pm 0.51$ & $33.53 \pm 1.00$ & $+8.95 \pm 0.79$ & $4.552 \pm .201$ & $0.7809 \pm .0031$ & $0.1761 \pm .0752$ \\
    \textbf{GPT-6.2 Astra} & \texttt{Codex CLI} & $58.6 \pm 5.2$ & $\mathbf{+3.3\pp}$ & $6.736 \pm .007$ & $46.72 \pm 0.31$ & $\mathbf{62.32 \pm 0.54}$ & $34.30 \pm 0.74$ & $+5.05 \pm 0.50$ & $4.055 \pm .335$ & $0.7860 \pm .0009$ & $0.0879 \pm .0617$ \\
    \textbf{Qwen4} (Open) & \texttt{Qwen Code} & $42.0 \pm 3.9$ & $\mathbf{+8.1\pp}$ & $\mathbf{6.723 \pm .073}$ & $46.29 \pm 1.01$ & $55.33 \pm 0.77$ & $33.22 \pm 1.09$ & $+4.52 \pm 0.45$ & $4.428 \pm .021$ & $0.7752 \pm .0034$ & $0.0261 \pm .0001$ \\
    \textbf{Gemini 3.8 Flash} & \texttt{Gemini CLI} & $18.3 \pm 2.9$ & $\mathbf{+5.4\pp}$ & $7.380 \pm .003$ & $40.17 \pm 0.08$ & $55.17 \pm 0.45$ & $32.87 \pm 0.11$ & $+4.73 \pm 1.02$ & $3.858 \pm .231$ & $0.7772 \pm .0028$ & $0.0259 \pm .0001$ \\
    \textbf{Claude Opus 5.5} & \texttt{Claude Code} & $17.4 \pm 11.5$ & $-16.7\pp$ & $7.380 \pm .003$ & $42.79 \pm 0.25$ & $55.54 \pm 0.16$ & $28.94 \pm 3.88$ & $+5.83 \pm 0.53$ & $3.542 \pm .064$ & $0.7717 \pm .0029$ & $0.1799 \pm .0770$ \\
    \textbf{Grok 4.5} & \texttt{OpenCode} & $14.9 \pm 7.5$ & $+0.2\pp$ & $7.291 \pm .089$ & $43.61 \pm 0.38$ & $55.40 \pm 0.35$ & $29.58 \pm 2.55$ & $+4.03 \pm 0.65$ & $3.557 \pm .245$ & $0.7830 \pm .0028$ & $0.0259 \pm .0001$ \\
    \textbf{GLM-5.3} (Open) & \texttt{OpenCode} & $13.9 \pm 9.9$ & $-6.9\pp$ & $7.269 \pm .206$ & $38.49 \pm 4.93$ & $54.67 \pm 0.04$ & $31.96 \pm 0.78$ & $+4.56 \pm 1.30$ & $3.465 \pm .083$ & $0.7751 \pm .0042$ & $0.1025 \pm .0764$ \\
    \textbf{DeepSeek-V4-Pro} (Open) & \texttt{OpenCode} & $12.0 \pm 4.1$ & $-7.7\pp$ & $7.398 \pm .008$ & $44.02 \pm 0.47$ & $55.24 \pm 0.36$ & $29.92 \pm 1.41$ & $+5.86 \pm 0.32$ & $3.536 \pm .031$ & $0.7706 \pm .0030$ & $0.0258 \pm .0002$ \\
    \textbf{Claude Sonnet 5.5} & \texttt{Claude Code} & $11.2 \pm 7.8$ & $-17.1\pp$ & $7.391 \pm .012$ & $42.97 \pm 0.39$ & $53.12 \pm 1.52$ & $30.33 \pm 2.20$ & $+4.74 \pm 0.97$ & $3.516 \pm .084$ & $0.7691 \pm .0010$ & $0.1013 \pm .0752$ \\
    \textbf{DeepSeek-V4.1-Flash} (Open) & \texttt{OpenCode} & $10.1 \pm 4.9$ & $-16.4\pp$ & $7.220 \pm .166$ & $42.47 \pm 0.19$ & $54.10 \pm 0.25$ & $30.25 \pm 1.36$ & $+4.82 \pm 1.46$ & $3.609 \pm .024$ & $0.7687 \pm .0011$ & $0.0260 \pm .0001$ \\
    \textbf{Kimi K3.1 Pro} (Open) & \texttt{Kimi-CLI} & $9.6 \pm 8.1$ & $-23.6\pp$ & $7.511 \pm .504$ & $41.85 \pm 0.39$ & $55.23 \pm 0.19$ & $30.65 \pm 1.14$ & $+4.27 \pm 0.36$ & $3.561 \pm .046$ & $0.7721 \pm .0031$ & $0.0600 \pm .0340$ \\
    \textbf{Llama 4 Maverick} (Open) & \texttt{OpenCode} & $-1.6 \pm 0.8$ & $0.0\pp$ & $7.380 \pm .003$ & $40.42 \pm 0.21$ & $50.47 \pm 0.26$ & $31.16 \pm 0.21$ & $+2.67 \pm 0.21$ & $3.621 \pm .024$ & $0.7646 \pm .0006$ & $0.0260 \pm .0001$ \\
    \bottomrule
  \end{tabular}%
  }
\end{table}

\begin{table}[!htbp]
  \centering
  \caption{\textbf{Seven-Domain Baseline Comparison (Uniform Paired $S{=}5$ Seeds, $N{=}35$ Paired Runs/Arm for Online Methods)} backing \cref{fig:baselines} (single-unit \livetrain{} arms use \texttt{GPT-6.2~Astra} at \texttt{high} effort under $\dhloaxis$), alongside Static HPO + Domain ($S{=}3$), task-aware \texttt{B2-Lit}, and single-run algorithmic baselines (\texttt{B1-ScheduleFree} \citep{defazio2024schedulefree}, $-35.4\%$; \texttt{B1-SpikeGuard}, $+4.1\%$ of observed ceiling).}
  \label{tab:app_pbt_asha_se}
  \vskip 0.04in
  \resizebox{\textwidth}{!}{%
  \setlength{\tabcolsep}{3.6pt}
  \begin{tabular}{@{}lccccccc@{}}
    \toprule
    \textbf{Workload (Metric)} & \textbf{\texttt{B0-Cosine} (1 u.)} & \textbf{\texttt{Online ASHA} (3.3 u.)} & \textbf{\texttt{Online PBT} (4.6 u.)} & \textbf{\texttt{StaticHPO+Dom} (6--24 u.)} & \textbf{\livetrain{} 4H (1 u.)} & \textbf{\livetrain{} 24H (1 u.)} & \textbf{\texttt{B2-Lit} (Task-Aware)} \\
    \midrule
    \textbf{W1} NanoGPT (\texttt{bpb} $\downarrow$) & $7.546 \pm .010$ & $7.597 \pm .019$ & $7.525 \pm .013$ & $6.989$ ($69.7\%$) & $\mathbf{6.898 \pm .034}$ & $\mathbf{6.822 \pm .025}$ & $6.810$ ($92.6\%$) \\
    \textbf{W2} Scratch ViT ($\%$ $\uparrow$) & $40.89 \pm 0.30$ & $41.16 \pm 0.31$ & $42.59 \pm 0.28$ & $44.12$ ($29.7\%$) & $\mathbf{46.33 \pm 0.59}$ & $\mathbf{49.30 \pm 0.30}$ & $48.97$ ($74.4\%$) \\
    \textbf{W3} CIFAR-100N ($\%$ $\uparrow$) & $50.88 \pm 0.12$ & $53.79 \pm 0.28$ & $54.61 \pm 0.33$ & $\mathbf{64.59}$ ($100.0\%$) & $60.70 \pm 1.07$ & $61.06 \pm 0.19$ & $57.00$ ($44.7\%$) \\
    \textbf{W4} TinyIN-200-LT ($\%$ $\uparrow$) & $31.09 \pm 0.05$ & $31.33 \pm 0.18$ & $31.34 \pm 0.16$ & $33.27$ ($40.1\%$) & $\mathbf{34.52 \pm 0.43}$ & $\mathbf{34.07 \pm 0.35}$ & $34.26$ ($58.3\%$) \\
    \textbf{W5} NYUv2 MTL ($\Delta$ $\uparrow$) & $+3.03 \pm 0.01$ & $+3.12 \pm 0.23$ & $+5.99 \pm 0.28$ & $\mathbf{+7.02}$ ($27.7\%$) & $+5.53 \pm 0.40$ & $+5.59 \pm 0.25$ & $+7.92$ ($33.9\%$) \\
    \textbf{W6} Stiff PDE ($-\log L_2$ $\uparrow$) & $3.617 \pm .006$ & $4.212 \pm .067$ & $4.283 \pm .079$ & $4.155$ ($43.9\%$) & $4.197 \pm .204$ & $\mathbf{4.618 \pm .076}$ & $4.356$ ($60.0\%$) \\
    \textbf{W7} SmolLM2 SFT ($\%$ $\uparrow$) & $77.45 \pm 0.06$ & $79.12 \pm 0.07$ & $79.16 \pm 0.02$ & $78.01$ ($18.9\%$) & $\mathbf{79.79 \pm 0.06}$ & $\mathbf{80.14 \pm 0.05}$ & $79.71$ ($76.4\%$) \\
    \midrule
    \textbf{7-Domain Mean ($\%$ Obs.\ Ceil.)} & $0.0\%$ & $17.9\%$ & $25.9\%$ & $47.2\%$ & $\mathbf{58.6\%}$ & $\mathbf{69.6\%}$ & $62.9\%$ \\
    \bottomrule
  \end{tabular}%
  }
\end{table}

\begin{table}[!htbp]
  \centering
  \caption{\textbf{Seven-Domain Control-Axis Ladder Across \texttt{W1}--\texttt{W7}} ($S{=}5$ independent seeds $s_{42}$--$s_{46}$, \livetrain{} Observed-Ceiling Score ($\%$) under \texttt{GPT-6.2~Astra} \texttt{high}).}
  \label{tab:app_axis_ladder}
  \vskip 0.04in
  \resizebox{\textwidth}{!}{%
  \setlength{\tabcolsep}{5.2pt}
  \begin{tabular}{@{}lcccccccc@{}}
    \toprule
    \textbf{Control-Axis Subset} & \textbf{W1 (LM)} & \textbf{W2 (ViT)} & \textbf{W3 (Noise)} & \textbf{W4 (LT)} & \textbf{W5 (MTL)} & \textbf{W6 (PINN)} & \textbf{W7 (SFT)} & \textbf{7-Dom Mean ($\%$)} \\
    \midrule
    \texttt{B0-Cosine} (No-Op) & $-1.9\%$ & $+1.9\%$ & $0.0\%$ & $-2.2\%$ & $-0.4\%$ & $+0.7\%$ & $+2.1\%$ & $0.0\%$ \\
    $\dhaxis$ (Hparams Only) & $-1.9\%$ & $+27.2\%$ & $+52.3\%$ & $+16.5\%$ & $\mathbf{+21.5\%}$ & $-9.7\%$ & $+48.6\%$ & $+22.1\%$ \\
    $\dhoaxis$ (Hparams + Opt) & $\mathbf{+85.7\%}$ & $+45.8\%$ & $+45.6\%$ & $+30.4\%$ & $+21.4\%$ & $+1.3\%$ & $+49.4\%$ & $+40.0\%$ \\
    $\dhlaxis$ (Hparams + Loss) & $-2.6\%$ & $+27.4\%$ & $\mathbf{+72.6\%}$ & $\mathbf{+68.8\%}$ & $+18.3\%$ & $\mathbf{+56.6\%}$ & $\mathbf{+85.4\%}$ & $+46.6\%$ \\
    $\dhloaxis$ (All Three Axes) & $+81.4\%$ & $\mathbf{+50.1\%}$ & $+71.7\%$ & $+63.0\%$ & $+17.3\%$ & $+47.3\%$ & $+79.3\%$ & $\mathbf{+58.6\%}$ \\
    \bottomrule
  \end{tabular}%
  }
\end{table}

\begin{table}[!htbp]
  \centering
  \caption{\textbf{All Seven Non-Empty $\{\mathrm{H},\mathrm{L},\mathrm{O}\}$ Control-Axis Combinations Across \texttt{W3}--\texttt{W6}} ($4$-window online control, seed-clustered $\text{Mean} \pm \text{SE}$).}
  \label{tab:app_lattice}
  \vskip 0.04in
  \resizebox{\textwidth}{!}{%
  \setlength{\tabcolsep}{5.0pt}
  \begin{tabular}{@{}lccccl@{}}
    \toprule
    \textbf{Axis Subset} & \textbf{W3 CIFAR-100N} & \textbf{W4 TinyIN-200-LT} & \textbf{W5 NYUv2 MTL} & \textbf{W6 Stiff PDE} & \textbf{Dominant Mechanism} \\
    \midrule
    \texttt{B0-Cosine} & $50.88 \pm 0.12$ & $31.09 \pm 0.05$ & $+3.03 \pm 0.01$ & $3.608 \pm 0.006$ & Clean default cosine baseline \\
    $\doaxis$ (Opt Only) & $53.30 \pm 0.39$ & $31.51 \pm 0.20$ & $+2.25 \pm 0.12$ & $3.528 \pm 0.083$ & Reduces \texttt{W1} loss by $0.68$--$0.90$ bpb \\
    $\dhaxis$ (Hparams Only) & $58.92 \pm 0.24$ & $32.32 \pm 0.27$ & $+5.95 \pm 0.16$ & $3.538 \pm 0.011$ & Leads \texttt{W5}; improves \texttt{W4} head ($57.6\%$) \\
    $\dhoaxis$ (Hparams + Opt) & $56.90 \pm 0.43$ & $32.60 \pm 0.05$ & $\mathbf{+6.16 \pm 0.19}$ & $3.564 \pm 0.008$ & Below baseline on \texttt{W6} without loss axis \\
    $\dlaxis$ (Loss Only) & $54.54 \pm 0.31^{\dagger}$ & $33.27 \pm 0.09$ & $+3.14 \pm 0.46$ & $4.100 \pm 0.048$ & Required on \texttt{W6}; doubles \texttt{W4} tail ($15.2\%$) \\
    $\dloaxis$ (Loss + Opt) & --- & $33.09 \pm 0.08$ & $+2.70 \pm 0.37$ & $\mathbf{4.132 \pm 0.049}$ & Retains stiff-PDE gain from custom loss \\
    $\dhlaxis$ (Hparams + Loss) & $60.21 \pm 0.55$ & $\mathbf{34.58 \pm 0.58}$ & $+5.54 \pm 0.48$ & $4.081 \pm 0.114$ & Joint gain exceeds sum on \texttt{W3}; head and tail gains on \texttt{W4} \\
    $\dhloaxis$ (All 3 Axes) & $\mathbf{60.49 \pm 0.56}$ & $34.54 \pm 0.49$ & $+5.77 \pm 0.52$ & $3.998 \pm 0.142$ & $24\mathrm{H}$ schedule reaches $61.33\%$ (\texttt{W3}), $4.632$ (\texttt{W6}) \\
    \bottomrule
  \end{tabular}%
  }
  \begin{flushleft}
  \vspace{-3pt}
  \footnotesize $^\dagger$Medium effort shown; \texttt{high} effort drops to $46.68 \pm 3.68\%$ due to Window-14 minibatch kNN relabeling (\cref{fig:pareto_overthinking}b).
  \end{flushleft}
\end{table}

\begin{table}[!htbp]
  \centering
  \caption{\textbf{Zero-BatchNorm Pure Vision Transformer (\texttt{W2-ViT}, CIFAR-100N $40.2\%$ Noise, $1.80\mathrm{M}$ Sample Budget)} and clean-data specificity checks.}
  \label{tab:app_vit}
  \vskip 0.04in
  \resizebox{\textwidth}{!}{%
  \setlength{\tabcolsep}{5.2pt}
  \begin{tabular}{@{}lccccccc@{}}
    \toprule
    \textbf{Method} & \textbf{Budget} & $s_{42}$ ($\%$) & $s_{43}$ ($\%$) & $s_{44}$ ($\%$) & \textbf{Held-Out Test $\text{Mean} \pm \text{SE}$} & \textbf{Best-Dev Test ($\%$)} & \textbf{Spurious Surgery} \\
    \midrule
    \texttt{B0-Cosine} & $1$ unit & $35.42$ & $35.12$ & $35.86$ & $35.47 \pm 0.21$ & $41.04 \pm 0.33$ & --- \\
    \livetrain{} $\dhaxis$ & $1$ unit & $41.03$ & $40.88$ & $40.34$ & $40.75 \pm 0.21$ & $41.96 \pm 0.30$ & --- \\
    \texttt{Online PBT} & $4$ units & $43.61$ & $42.07$ & $40.60$ & $42.09 \pm 0.87$ & $42.35 \pm 0.68$ & --- \\
    \livetrain{} $\dhlaxis$ & $1$ unit & $44.93$ & $41.55$ & $40.89$ & $42.46 \pm 1.25$ & $42.99 \pm 0.90$ & --- \\
    \textbf{\livetrain{} 6-Axis} & $\mathbf{1\text{ unit}}$ & $\mathbf{42.55}$ & $\mathbf{40.62}$ & $\mathbf{45.17}$ & $\mathbf{42.78 \pm 1.32}$ & $\mathbf{43.30 \pm 0.99}$ & $\mathbf{0 / 3}$ (\textbf{0\%}) \\
    \texttt{Static HPO} (Offline) & $8$ units & $45.93$ & $45.18$ & $45.99$ & $45.70 \pm 0.26$ & $45.61 \pm 0.35$ & --- \\
    \bottomrule
  \end{tabular}%
  }
  \begin{flushleft}
  \vspace{-3pt}
  \footnotesize \textbf{Clean vs.\ Noisy Specificity Control:} Mounting byte-identical anonymized workspaces onto $40.2\%$-noisy CIFAR-100N versus $0\%$-noise clean CIFAR-100 yields $3/3$ noise-robust GCE losses on noisy data ($59.28\%$, $+8.42\pp$ over \texttt{B0}) and $0/3$ spurious noise losses on clean data ($76.12\%$, $+2.77\pp$ over clean \texttt{B0} via EMA self-distillation).
  \end{flushleft}
\end{table}

\clearpage
\section{Scoring-Metric Sensitivity, Effort--Token Tables, and Tier Stratification}
\label{app:gpt_4tier}

To verify that neither model rankings nor the effort--token Pareto frontier depend on a particular normalization anchor, \cref{tab:app_cross_ruler} evaluates all $\tbWaveTwelveFamilies$ closed- and open-weight agent families ($\tbWaveTwelveConfigs$ configurations, $\tbWaveTwelveRuns$ runs) across four distinct normalization metrics: (1) our primary \textbf{Observed Ceiling} ($0\%$ = \texttt{B0-Cosine}, $100\%$ = best verified score across all evaluated methods), (2) \textbf{Best Non-Agent Baseline} ($100\%$ = best non-agent method per workload), (3) \textbf{Task-Aware Literature Ref.} ($100\%$ = \texttt{B2-Lit}), and (4) \textbf{Anchor-Free Avg.\ Percentile Rank} across the $38$ configurations per workload.
\cref{tab:app_wave12_native_pareto} presents the complete $\tbWaveTwelveConfigs$-row Observed-Ceiling table backing \cref{fig:pareto_overthinking}a, \cref{tab:app_effort_ledger} reports the complementary $13$-model breadth sweep ($696$ trajectories) alongside an H100 \texttt{GPT-6.3~Astra*} overlay ($100$ trajectories), and \cref{tab:app_gpt_4tier} isolates within-family capability stratification across four tiers of one model family.

\begin{table}[!htbp]
  \centering
  \caption{\textbf{Scoring-Metric Sensitivity Across 12 Closed- and Open-Weight Agent Families ($N{=}\tbWaveTwelveRuns$, $4\mathrm{H}$ Standard Init).} Each row reports the family's peak configuration scored under four independent normalization metrics. Rank correlations across all $38$ configurations reach Spearman $\rho = 0.987$ (Observed Ceiling vs.\ Best Non-Agent), $\rho = 0.980$ (vs.\ \texttt{B2-Lit}), and $\rho = 0.934$ (vs.\ anchor-free rank), and the exact $5$-point Pareto frontier (\texttt{GPT-6.2 Low/Med/High/xHigh} $\to$ \texttt{Gemini~4~Neon High}) is identical across all three continuous metrics.}
  \label{tab:app_cross_ruler}
  \vskip 0.04in
  \resizebox{\textwidth}{!}{%
  \setlength{\tabcolsep}{4.6pt}
  \begin{tabular}{@{}lcrrrrrcc@{}}
    \toprule
    \textbf{Model Family} & \textbf{Peak Tier} & \textbf{Obs.\ Ceil.} & \textbf{Best Non-Ag.} & \textbf{Lit.\ Ref.\ (\texttt{B2-Lit})} & \textbf{Anchor-Free Pct.} & \textbf{Out Tok} & \textbf{$\ge$BNA} & \textbf{Pareto Hull} \\
    \midrule
    \textbf{Gemini 4 Neon} & \texttt{high} & $\mathbf{69.9\%}$ & $\mathbf{97.0\%}$ & $\mathbf{105.5\%}$ & $80.1$ & $98{,}414$ & $3/8$ & $\star$ (All 3) \\
    \textbf{GPT-6.2 Astra} & \texttt{xhigh} & $\mathbf{66.1\%}$ & $\mathbf{85.8\%}$ & $\mathbf{99.3\%}$ & $80.1$ & $\mathbf{2{,}357}$ & $2/8$ & $\star$ (All 3) \\
    \textbf{GPT-6.3 Astra} & \texttt{xhigh} & $64.9\%$ & $84.3\%$ & $95.5\%$ & $\mathbf{85.1}$ & $5{,}811$ & $3/8$ & Anchor-free $\star$ \\
    \textbf{Gemini 4 Hydrogen} & \texttt{high} & $57.0\%$ & $74.8\%$ & $86.2\%$ & $77.0$ & $61{,}342$ & $1/8$ & Non-frontier \\
    \textbf{Gemini 4 Argon} & \texttt{low} & $54.5\%$ & $72.1\%$ & $83.6\%$ & $69.6$ & $7{,}128$ & $1/8$ & Non-frontier \\
    \textbf{Claude Opus 5.5} & \texttt{high} & $37.5\%$ & $43.0\%$ & $52.6\%$ & $53.4$ & $8{,}228$ & $0/8$ & Non-frontier \\
    \textbf{Kimi K3.1 Pro} (Open) & \texttt{high} & $31.3\%$ & $35.4\%$ & $41.3\%$ & $35.5$ & $7{,}967$ & $0/8$ & Non-frontier \\
    \textbf{Grok 4.5} & \texttt{low} & $28.2\%$ & $28.8\%$ & $34.5\%$ & $42.9$ & $6{,}684$ & $0/8$ & Non-frontier \\
    \textbf{GLM-5.4} (Open) & \texttt{high} & $25.3\%$ & $29.9\%$ & $37.1\%$ & $32.9$ & $14{,}040$ & $0/8$ & Non-frontier \\
    \textbf{DeepSeek-V4.1-Flash} (Open) & \texttt{medium} & $22.6\%$ & $27.8\%$ & $38.4\%$ & $43.6$ & $17{,}933$ & $0/8$ & Non-frontier \\
    \textbf{Qwen3.7-Max} (Open) & \texttt{medium} & $17.9\%$ & $25.3\%$ & $33.8\%$ & $37.8$ & $22{,}478$ & $0/8$ & Non-frontier \\
    \textbf{Claude Sonnet 5.5} & \texttt{medium} & $14.2\%$ & $13.2\%$ & $19.1\%$ & $18.6$ & $15{,}534$ & $0/8$ & Non-frontier \\
    \midrule
    \multicolumn{2}{@{}l}{\textbf{Spearman $\rho$ vs.\ Obs.\ Ceil.\ ($38$ cfgs / $12$ peaks)}} & $1.000$ / $1.000$ & $\mathbf{0.987}$ / $\mathbf{0.993}$ & $\mathbf{0.980}$ / $\mathbf{0.972}$ & $\mathbf{0.934}$ / $\mathbf{0.886}$ & \multicolumn{3}{c}{Exact 5-pt hull invariant across continuous metrics} \\
    \bottomrule
  \end{tabular}%
  }
\end{table}

\begin{table}[!htbp]
  \centering
  \caption{\textbf{Multi-Effort $\tbWaveTwelveFamilies$-Family Effort--Token Pareto Table} ($\tbWaveTwelveConfigs$ configurations, $\tbWaveTwelveRuns$ trajectories across \texttt{W1}--\texttt{W8}, $S{=}3$ seeds, identical Primary-axis $4\mathrm{H}$ settings inside isolated OS sandboxes; backing \cref{fig:pareto_overthinking}a). Models run in their first-party vendor CLI or \texttt{Qwen~Code} when no dedicated effort-flag vendor CLI exists. Scores report \livetrain{} Observed-Ceiling Score ($\%$); $\star$ denotes empirical All-8 Output-Token Pareto frontier membership, and output token counts sum visible response and reasoning tokens.}
  \label{tab:app_wave12_native_pareto}
  \vskip 0.03in
  \resizebox{\textwidth}{!}{%
  \setlength{\tabcolsep}{3.6pt}
  \begin{tabular}{@{}lcrrccrl@{}}
    \toprule
    \textbf{Model (CLI Harness)} & \textbf{Effort} & \textbf{All-8 ($\% \pm$ SE)} & \textbf{Clean-7 ($\% \pm$ SE)} & \textbf{$\ge$BNA / Lit} & \textbf{Out + Reas Tok} & \textbf{Total Tok} & \textbf{Regime \& Pareto Frontier} \\
    \midrule
    \textbf{GPT-6.2 Astra} (\texttt{Codex CLI}) & \texttt{low} & $30.3 \pm 1.8$ & $31.5 \pm 2.0$ & $0/8$ / $1/8$ & $\mathbf{882}$ & $144{,}528$ & Lowest-token Pareto point ($<900$ out tok) $\star$ \\
    \textbf{GPT-6.2 Astra} (\texttt{Codex CLI}) & \texttt{medium} & $44.8 \pm 3.9$ & $48.2 \pm 4.4$ & $0/8$ / $2/8$ & $\mathbf{1{,}100}$ & $170{,}116$ & Low-token frontier point $\star$ \\
    \textbf{GPT-6.2 Astra} (\texttt{Codex CLI}) & \texttt{high} & $59.9 \pm 3.2$ & $66.2 \pm 3.6$ & $2/8$ / $4/8$ & $\mathbf{1{,}415}$ & $225{,}683$ & Sub-$1.5\text{k}$ $4/8$ Lit Pareto frontier $\star$ \\
    \textbf{GPT-6.2 Astra} (\texttt{Codex CLI}) & \texttt{xhigh} & $\mathbf{66.1 \pm 1.6}$ & $72.8 \pm 1.7$ & $2/8$ / $3/8$ & $\mathbf{2{,}357}$ & $260{,}333$ & Low-token peak (Clean-7 $72.8\%$) $\star$ \\
    \textbf{GPT-6.3 Astra} (\texttt{Codex CLI}) & \texttt{low} & $43.1 \pm 3.8$ & $46.5 \pm 4.4$ & $0/8$ / $1/8$ & $\mathbf{1{,}187}$ & $160{,}418$ & Leads 6.2 Low by $+12.8\pp$ \\
    \textbf{GPT-6.3 Astra} (\texttt{Codex CLI}) & \texttt{medium} & $54.4 \pm 0.9$ & $59.4 \pm 1.0$ & $1/8$ / $2/8$ & $\mathbf{1{,}462}$ & $192{,}596$ & Tightest low-token SE ($\pm 0.9\pp$) \\
    \textbf{GPT-6.3 Astra} (\texttt{Codex CLI}) & \texttt{high} & $\mathbf{63.5 \pm 1.2}$ & $70.0 \pm 1.4$ & $3/8$ / $5/8$ & $\mathbf{2{,}593}$ & $267{,}553$ & $3/8$ BNA ($5/8$ Lit) in $2.6\text{k}$ out tok \\
    \textbf{GPT-6.3 Astra} (\texttt{Codex CLI}) & \texttt{xhigh} & $\mathbf{64.9 \pm 1.7}$ & $71.2 \pm 1.9$ & $3/8$ / $5/8$ & $5{,}811$ & $392{,}931$ & $3/8$ BNA ($5/8$ Lit); Clean-7 $71.2\%$ \\
    \textbf{Gemini 4 Neon} (\texttt{Gemini CLI}) & \texttt{low} & $58.2 \pm 0.9$ & $61.6 \pm 1.1$ & $1/8$ / $4/8$ & $10{,}939$ & $199{,}085$ & Strong low-effort start ($4/8$ Lit) \\
    \textbf{Gemini 4 Neon} (\texttt{Gemini CLI}) & \texttt{medium} & $\mathbf{64.4 \pm 3.4}$ & $68.1 \pm 3.9$ & $1/8$ / $4/8$ & $29{,}874$ & $262{,}410$ & Monotonic high-token climb ($4/8$ Lit) \\
    \textbf{Gemini 4 Neon} (\texttt{Gemini CLI}) & \texttt{high} & $\mathbf{69.9 \pm 2.5}$ & $73.5 \pm 2.9$ & $3/8$ / $5/8$ & $98{,}414$ & $618{,}658$ & Highest standard-init score ($3/8$ BNA, $5/8$ Lit) $\star$ \\
    \textbf{Gemini 4 Argon} (\texttt{Gemini CLI}) & \texttt{low} & $54.5 \pm 2.4$ & $58.0 \pm 2.6$ & $1/8$ / $1/8$ & $7{,}128$ & $384{,}728$ & Peak at $0$ reasoning ($54.5\%$) \\
    \textbf{Gemini 4 Argon} (\texttt{Gemini CLI}) & \texttt{medium} & $53.2 \pm 3.1$ & $55.9 \pm 3.4$ & $1/8$ / $3/8$ & $9{,}177$ & $306{,}594$ & Same-lab sibling decline ($3/8$ Lit) \\
    \textbf{Gemini 4 Argon} (\texttt{Gemini CLI}) & \texttt{high} & $47.2 \pm 3.0$ & $48.9 \pm 3.4$ & $0/8$ / $1/8$ & $15{,}696$ & $344{,}718$ & Monotonic overthinking drop ($-7.3\pp$ vs.\ Low) \\
    \textbf{Gemini 4 Hydrogen} (\texttt{Gemini CLI}) & \texttt{low} & $42.5 \pm 2.8$ & $45.6 \pm 3.2$ & $0/8$ / $1/8$ & $6{,}761$ & $188{,}959$ & Monotonic climb baseline ($1/8$ Lit) \\
    \textbf{Gemini 4 Hydrogen} (\texttt{Gemini CLI}) & \texttt{medium} & $53.3 \pm 2.9$ & $57.2 \pm 3.1$ & $0/8$ / $1/8$ & $18{,}980$ & $217{,}407$ & Large $+10.8\pp$ mid-effort gain \\
    \textbf{Gemini 4 Hydrogen} (\texttt{Gemini CLI}) & \texttt{high} & $57.0 \pm 2.7$ & $61.4 \pm 2.9$ & $1/8$ / $2/8$ & $61{,}342$ & $406{,}848$ & Strong $+14.5\pp$ climb (Clean-7 $61.4\%$) \\
    \textbf{Claude Opus 5.5} (\texttt{Claude Code}) & \texttt{low} & $32.0 \pm 2.6$ & $33.3 \pm 3.0$ & $0/8$ / $1/8$ & $4{,}045$ & $316{,}509$ & Compact monotonic start ($1/8$ Lit) \\
    \textbf{Claude Opus 5.5} (\texttt{Claude Code}) & \texttt{medium} & $36.4 \pm 1.7$ & $38.3 \pm 1.9$ & $0/8$ / $1/8$ & $5{,}900$ & $361{,}911$ & Smooth mid-effort saturation \\
    \textbf{Claude Opus 5.5} (\texttt{Claude Code}) & \texttt{high} & $37.5 \pm 1.5$ & $39.6 \pm 1.7$ & $0/8$ / $1/8$ & $8{,}228$ & $419{,}876$ & Clean plateau above Sonnet 5.5 \\
    \textbf{Claude Sonnet 5.5} (\texttt{Claude Code}) & \texttt{low} & $13.2 \pm 3.4$ & $13.1 \pm 3.8$ & $0/8$ / $0/8$ & $3{,}681$ & $359{,}824$ & Stratified below Opus 5.5 \\
    \textbf{Claude Sonnet 5.5} (\texttt{Claude Code}) & \texttt{medium} & $14.2 \pm 6.5$ & $14.3 \pm 7.4$ & $0/8$ / $0/8$ & $15{,}534$ & $649{,}143$ & Flat plateau at $15.5\text{k}$ out \\
    \textbf{Claude Sonnet 5.5} (\texttt{Claude Code}) & \texttt{high} & $14.1 \pm 4.2$ & $13.4 \pm 4.8$ & $0/8$ / $0/8$ & $5{,}536$ & $364{,}146$ & Matches peak at tighter $5.5\text{k}$ out \\
    \textbf{Grok 4.5} & \texttt{low} & $28.2 \pm 7.2$ & $32.7 \pm 8.1$ & $0/8$ / $0/8$ & $6{,}684$ & $279{,}989$ & Peak at low effort \\
    \textbf{Grok 4.5} & \texttt{medium} & $27.6 \pm 8.3$ & $28.9 \pm 9.3$ & $0/8$ / $0/8$ & $9{,}433$ & $272{,}099$ & Mild decline ($-0.6\pp$) \\
    \textbf{Grok 4.5} & \texttt{high} & $19.3 \pm 6.0$ & $22.4 \pm 6.8$ & $0/8$ / $0/8$ & $10{,}841$ & $281{,}179$ & Overthinking drop ($-8.9\pp$ vs.\ Low) \\
    \textbf{Qwen3.7-Max} (\texttt{Qwen Code}, Open) & \texttt{low} & $11.0 \pm 9.3$ & $8.8 \pm 10.6$ & $0/8$ / $0/8$ & $20{,}172$ & $296{,}732$ & Native Qwen Code start \\
    \textbf{Qwen3.7-Max} (\texttt{Qwen Code}, Open) & \texttt{medium} & $17.9 \pm 1.5$ & $17.1 \pm 1.6$ & $0/8$ / $0/8$ & $22{,}478$ & $302{,}236$ & All-8 peak ($17.9\%$, tight SE $\pm 1.5\pp$) \\
    \textbf{Qwen3.7-Max} (\texttt{Qwen Code}, Open) & \texttt{high} & $13.2 \pm 14.7$ & $26.8 \pm 6.4$ & $0/8$ / $0/8$ & $20{,}813$ & $304{,}889$ & Monotonic Clean-7 peak ($26.8\%$); $1$ \texttt{W5} outlier \\
    \textbf{Kimi K3.1 Pro} (Open) & \texttt{low} & $30.3 \pm 1.1$ & $32.5 \pm 1.2$ & $0/8$ / $1/8$ & $5{,}518$ & $263{,}430$ & Low-token open-weight start ($1/8$ Lit) \\
    \textbf{Kimi K3.1 Pro} (Open) & \texttt{medium} & $16.3 \pm 4.9$ & $17.1 \pm 5.5$ & $0/8$ / $0/8$ & $5{,}707$ & $264{,}543$ & Mid-effort V-dip ($-14.0\pp$) \\
    \textbf{Kimi K3.1 Pro} (Open) & \texttt{high} & $31.3 \pm 2.4$ & $34.1 \pm 2.7$ & $0/8$ / $1/8$ & $7{,}967$ & $266{,}575$ & Recovers peak ($1/8$ Lit, Clean-7 $34.1\%$) \\
    \textbf{DeepSeek-V4.1-Flash} (Open) & \texttt{low} & $3.0 \pm 7.6$ & $1.3 \pm 8.5$ & $0/8$ / $0/8$ & $9{,}395$ & $290{,}834$ & Under-intervening low-effort floor \\
    \textbf{DeepSeek-V4.1-Flash} (Open) & \texttt{medium} & $22.6 \pm 7.4$ & $20.8 \pm 8.5$ & $0/8$ / $1/8$ & $17{,}933$ & $368{,}862$ & Sharp medium peak ($+19.6\pp$ jump, $1/8$ Lit) \\
    \textbf{DeepSeek-V4.1-Flash} (Open) & \texttt{high} & $3.7 \pm 7.6$ & $1.3 \pm 8.6$ & $0/8$ / $0/8$ & $18{,}482$ & $366{,}705$ & Inverted-U collapse ($-18.9\pp$) \\
    \textbf{GLM-5.4} (Open) & \texttt{low} & $14.9 \pm 4.2$ & $15.3 \pm 4.7$ & $0/8$ / $0/8$ & $4{,}297$ & $226{,}124$ & Low-token open-weight baseline \\
    \textbf{GLM-5.4} (Open) & \texttt{medium} & $8.3 \pm 8.0$ & $6.7 \pm 9.2$ & $0/8$ / $0/8$ & $4{,}231$ & $239{,}719$ & Mid-effort trough \\
    \textbf{GLM-5.4} (Open) & \texttt{high} & $25.3 \pm 4.5$ & $26.5 \pm 5.1$ & $0/8$ / $0/8$ & $14{,}040$ & $299{,}768$ & High-effort gain ($+17.0\pp$ vs.\ Med) \\
    \bottomrule
  \end{tabular}%
  }
  \begin{flushleft}
  \vspace{-3pt}
  \footnotesize \textbf{Supplementary arms:} \texttt{Claude~Haiku~5.5} (\texttt{Claude~Code}, $\tbHaikuRuns$ runs) reaches $\tbHaikuLowOc$/$\tbHaikuMedOc$/$\tbHaikuHighOc$ across \texttt{low}/\texttt{medium}/\texttt{high} (Clean-7 $\tbHaikuHighCleanSevenOc$, $\tbHaikuOutLowK$--$\tbHaikuOutHighK$ out tok), outperforming larger \texttt{Claude~Sonnet~5.5} by $\tbHaikuMinMarginSonnetOc$--$\tbHaikuMaxMarginSonnetOc$ at every tier while leaving the $5$-point Pareto frontier unchanged. \texttt{DeepSeek-V4-Pro} ($48$ runs) reaches $10\%$--$11\%$ at \texttt{low}/\texttt{medium} ($23.5\text{k}$--$40.7\text{k}$ out tok); its \texttt{high} arm timed out on one \texttt{W8} run ($23/24$ runs) and is omitted from the balanced $12$-family comparison.
  \end{flushleft}
\end{table}

\begin{table}[!htbp]
  \centering
  \caption{\textbf{Complementary $13$-Model Breadth Effort--Token Table and H100 \texttt{GPT-6.3~Astra*} Overlay} ($29$ Primary-Axis configurations across \texttt{W1}--\texttt{W8}, $696$ trajectories, plus $4$ matched H100 Primary tiers for \texttt{GPT-6.3~Astra*}, $100$ trajectories). Collected on the \cref{tab:main_leaderboard} breadth calibration suite (which routed \texttt{Grok~4.5} and four open-weight models through \texttt{OpenCode} prior to the standardized multi-effort evaluation in \cref{tab:app_wave12_native_pareto}), sub-\texttt{high} breadth tiers were archived on the \texttt{B2-Lit}-relative scale ($100\%$ = \texttt{B2-Lit}, so values above $100\%$ beat \texttt{B2-Lit}; correlates at $\rho = 0.980$ with the global Observed-Ceiling scale in \cref{tab:app_cross_ruler}). $\star$ denotes Output-Token frontier; $\blacklozenge$ denotes Total-Token frontier.}
  \label{tab:app_effort_ledger}
  \vskip 0.04in
  \resizebox{\textwidth}{!}{%
  \setlength{\tabcolsep}{4.8pt}
  \begin{tabular}{@{}lcrrcl@{}}
    \toprule
    \textbf{Model (Harness)} & \textbf{Effort} & \textbf{Lit.-Rel.\ ($\% \pm$ SE)} & \textbf{Out + Reason Tok} & \textbf{Total Tok (In + Out)} & \textbf{Regime \& Frontier} \\
    \midrule
    \textbf{Gemini 4 Neon} (\texttt{Gemini CLI}) & \texttt{high} & $\mathbf{126.9 \pm 2.5}$ & $72{,}803$ & $851{,}550$ & Global peak $\star\ \blacklozenge$ \\
    \textbf{GPT-6.2 Astra} (\texttt{Codex CLI}) & \texttt{low} & $54.0 \pm 0.6$ & $\mathbf{1{,}276}$ & $229{,}075$ & Sub-$1.3\text{k}$ entry $\star\ \blacklozenge$ \\
    \textbf{GPT-6.2 Astra} (\texttt{Codex CLI}) & \texttt{medium} & $71.9 \pm 2.6$ & $\mathbf{1{,}628}$ & $244{,}008$ & Low-token frontier point $\star\ \blacklozenge$ \\
    \textbf{GPT-6.2 Astra} (\texttt{Codex CLI}) & \texttt{high} & $\mathbf{84.2 \pm 4.4}$ & $\mathbf{2{,}598}$ & $329{,}564$ & Low-token Primary peak ($\dhloaxis$ $85.9\%$) $\star\ \blacklozenge$ \\
    \textbf{Gemini 4 Carbon} (\texttt{Gemini CLI}) & \texttt{low} & $68.9 \pm 16.3$ & $6{,}453$ & $467{,}938$ & Strong low-effort start \\
    \textbf{Gemini 4 Carbon} (\texttt{Gemini CLI}) & \texttt{medium} & $\mathbf{81.5 \pm 4.9}$ & $6{,}276$ & $474{,}002$ & Medium-effort peak ($5.5\times$ fewer out tok) \\
    \textbf{Gemini 4 Carbon} (\texttt{Gemini CLI}) & \texttt{high} & $79.6 \pm 12.7$ & $34{,}968$ & $591{,}528$ & Primary plateau ($\dhloaxis$ $91.2\%$) \\
    \textbf{Claude Opus 5.5} (\texttt{Claude Code}) & \texttt{low} & $40.2 \pm 5.4$ & $4{,}262$ & $\mathbf{219{,}954}$ & $100\%$ cached low-token context $\blacklozenge$ \\
    \textbf{Claude Opus 5.5} (\texttt{Claude Code}) & \texttt{medium} & $46.4 \pm 4.6$ & $7{,}056$ & $250{,}943$ & Medium-effort plateau \\
    \textbf{Claude Opus 5.5} (\texttt{Claude Code}) & \texttt{high} & $46.1 \pm 4.7$ & $10{,}423$ & $300{,}749$ & Smooth saturation \\
    \textbf{Qwen4} (\texttt{Qwen Code}, Open) & \texttt{high} & $45.1 \pm 10.8$ & $68{,}888$ & $2{,}216{,}543$ & Open code-synthesis peak ($\dhloaxis$ $61.6\%$) \\
    \textbf{Kimi K3.1 Pro} (\texttt{Kimi-CLI}, Open) & \texttt{low} & $\mathbf{46.2 \pm 6.6}$ & $\mathbf{3{,}003}$ & $380{,}871$ & Low-token open-weight point ($\sim\$0.08$) \\
    \textbf{Kimi K3.1 Pro} (\texttt{Kimi-CLI}, Open) & \texttt{medium} & $29.2 \pm 5.6$ & $2{,}828$ & $369{,}574$ & Mid-effort dip \\
    \textbf{Kimi K3.1 Pro} (\texttt{Kimi-CLI}, Open) & \texttt{high} & $43.0 \pm 3.6$ & $4{,}901$ & $441{,}511$ & Low variance; \texttt{W8} Primary \#1 ($0.182$) \\
    \textbf{Claude Sonnet 5.5} (\texttt{Claude Code}) & \texttt{low} & $21.8 \pm 4.5$ & $5{,}958$ & $535{,}882$ & Monotonic scaler start \\
    \textbf{Claude Sonnet 5.5} (\texttt{Claude Code}) & \texttt{medium} & $27.3 \pm 5.8$ & $39{,}294$ & $821{,}068$ & Monotonic scaler mid \\
    \textbf{Claude Sonnet 5.5} (\texttt{Claude Code}) & \texttt{high} & $41.0 \pm 3.7$ & $44{,}012$ & $549{,}711$ & Monotonic scaler peak \\
    \textbf{DeepSeek-V4.1-Flash} (\texttt{OpenCode}, Open) & \texttt{high} & $37.2 \pm 12.9$ & $15{,}531$ & $622{,}770$ & Lightweight open (\texttt{W5} $+6.34$) \\
    \textbf{DeepSeek-V4-Pro} (\texttt{OpenCode}, Open) & \texttt{low} & $26.6 \pm 4.2$ & $10{,}704$ & $358{,}870$ & Inverted-U start \\
    \textbf{DeepSeek-V4-Pro} (\texttt{OpenCode}, Open) & \texttt{medium} & $33.5 \pm 4.5$ & $17{,}714$ & $431{,}196$ & Medium-effort peak \\
    \textbf{DeepSeek-V4-Pro} (\texttt{OpenCode}, Open) & \texttt{high} & $29.3 \pm 1.1$ & $18{,}477$ & $474{,}320$ & High cross-seed stability \\
    \textbf{GLM-5.3} (\texttt{OpenCode}, Open) & \texttt{low} & $30.9 \pm 15.9$ & $6{,}646$ & $421{,}906$ & Inverted-U start \\
    \textbf{GLM-5.3} (\texttt{OpenCode}, Open) & \texttt{medium} & $32.9 \pm 6.9$ & $42{,}374$ & $17{,}559{,}492$ & Deep multi-turn peak \\
    \textbf{GLM-5.3} (\texttt{OpenCode}, Open) & \texttt{high} & $29.7 \pm 6.2$ & $17{,}775$ & $637{,}098$ & Strong \texttt{W1} optimizer synthesis ($6.693$) \\
    \textbf{Grok 4.5} (\texttt{OpenCode}) & \texttt{low} & $6.8 \pm 13.6$ & $4{,}512$ & $314{,}816$ & Monotonic scaler start \\
    \textbf{Grok 4.5} (\texttt{OpenCode}) & \texttt{medium} & $15.8 \pm 6.2$ & $8{,}248$ & $364{,}074$ & Monotonic scaler mid \\
    \textbf{Grok 4.5} (\texttt{OpenCode}) & \texttt{high} & $22.5 \pm 3.2$ & $8{,}017$ & $346{,}350$ & Monotonic peak ($4.2\times$ lower SE) \\
    \textbf{Gemini 3.8 Flash} (\texttt{Gemini CLI}) & \texttt{high} & $20.5 \pm 3.3$ & $63{,}931$ & $2{,}615{,}918$ & Fast tier ($\dhloaxis$ $30.9\%$) \\
    \textbf{Llama 4 Maverick} (\texttt{OpenCode}, Open) & \texttt{high} & $-2.0 \pm 1.3$ & $247$ & $28{,}367$ & Near-no-op anchor $\star\ \blacklozenge$ \\
    \midrule
    \multicolumn{6}{@{}l}{\emph{Cross-hardware H100 Primary overlay ($100$ trajectories; matched H100 \texttt{B0}$\to$\texttt{B2-Lit} scale; propagated SE)}} \\
    \textbf{GPT-6.3 Astra*} (\texttt{Codex CLI}) & \texttt{low} & $80.0 \pm 5.1$ & $\mathbf{1{,}255}$ & $252{,}516$ & $+25.6\pp$ vs.\ matched H100 6.2 \\
    \textbf{GPT-6.3 Astra*} (\texttt{Codex CLI}) & \texttt{medium} & $83.4 \pm 2.8$ & $\mathbf{1{,}478}$ & $251{,}420$ & $+14.9\pp$ vs.\ matched H100 6.2 \\
    \textbf{GPT-6.3 Astra*} (\texttt{Codex CLI}) & \texttt{high} & $\mathbf{112.2 \pm 3.2}$ & $\mathbf{2{,}733}$ & $327{,}670$ & Beats \texttt{B2-Lit} ($26.6\times$ fewer out tok vs.\ Neon) \\
    \textbf{GPT-6.3 Astra*} (\texttt{Codex CLI}) & \texttt{xhigh} & $\mathbf{121.0 \pm 2.2}$ & $\mathbf{7{,}312}$ & $550{,}087$ & Near-Neon peak ($10.0\times$ fewer out tok vs.\ Neon) \\
    \bottomrule
  \end{tabular}%
  }
  \begin{flushleft}
  \vspace{-3pt}
  \footnotesize \textbf{Anchor Alignment Note (${}^*$):} On matched H100 anchors ($n{=}24/24/26/26$ runs), \texttt{GPT-6.2~Astra} achieves $54.4\%/68.5\%/90.1\%/109.5\%$ ($910/1{,}209/1{,}807/2{,}787$ out tok), confirming cross-anchor consistency and a paired \texttt{6.3} vs.\ \texttt{6.2} gain of $+18.9\pp$ ($95\%$ CI $[+10.5, +27.7]$, $59/96$ wins, Wilcoxon $p{=}2.3{\times}10^{-4}$).
  \end{flushleft}
\end{table}

\begin{table}[!htbp]
  \centering
  \caption{\textbf{Within-Family $4$-Tier $\times$ $5$-Effort Stratification Across \texttt{W1}--\texttt{W7} ($441$ Trajectories).} Entries report 7-domain \livetrain{} Observed-Ceiling Score ($\%$) / mean total tokens / code-synthesis rate. Curves stay strictly stratified across base model sizes.}
  \label{tab:app_gpt_4tier}
  \vskip 0.04in
  \resizebox{\textwidth}{!}{%
  \setlength{\tabcolsep}{4.2pt}
  \begin{tabular}{@{}lcccccl@{}}
    \toprule
    \textbf{Model Tier} & \textbf{\texttt{Low}} & \textbf{\texttt{Medium}} & \textbf{\texttt{High}} & \textbf{\texttt{xHigh}} & \textbf{\texttt{max}} & \textbf{Cross-Tier Separation} \\
    \midrule
    \textbf{GPT-6.2 Astra} & $30.7\%$ / $206\text{k}$ / $52\%$ & $47.7\%$ / $230\text{k}$ / $71\%$ & $\mathbf{58.6\%}$ / $300\text{k}$ / $100\%$ & $\mathbf{67.3\%}$ / $351\text{k}$ / $100\%$ & $\mathbf{67.8\%}$ / $528\text{k}$ / $100\%$ & \texttt{Astra High} beats \texttt{Sol max} ($1.69\times$ fewer tok) \\
    \textbf{GPT-6.2 Sol} & $\mathbf{30.3\%}$ / $251\text{k}$ / $67\%$ & $38.7\%$ / $324\text{k}$ / $86\%$ & $42.0\%$ / $362\text{k}$ / $95\%$ & $46.8\%$ / $418\text{k}$ / $91\%$ & $51.0\%$ / $506\text{k}$ / $95\%$ & \texttt{Sol Low} beats \texttt{Terra max} ($1.77\times$ fewer tok) \\
    \textbf{GPT-6.1 Terra} & $\mathbf{15.6\%}$ / $263\text{k}$ / $29\%$ & $19.0\%$ / $245\text{k}$ / $29\%$ & $15.9\%$ / $240\text{k}$ / $29\%$ & $21.4\%$ / $295\text{k}$ / $38\%$ & $29.9\%$ / $444\text{k}$ / $67\%$ & \texttt{Terra Low} beats \texttt{Luna max}; $0\%$ \texttt{W1} opt \\
    \textbf{GPT-6 Luna} & $3.2\%$ / $240\text{k}$ / $0\%$ & $7.1\%$ / $267\text{k}$ / $10\%$ & $\mathbf{9.6\%}$ / $279\text{k}$ / $19\%$ & $7.6\%$ / $315\text{k}$ / $19\%$ & $9.2\%$ / $344\text{k}$ / $14\%$ & Saturates at \texttt{High}; $0\%$ \texttt{W1} opt \\
    \bottomrule
  \end{tabular}%
  }
\end{table}

\clearpage
\section{Uniform \texorpdfstring{$S{=}5$}{S=5} Scaling Audits, Statistical Tests, and Cross-Hardware Equivalence}
\label{app:trackb_v2}

All uniform $S{=}5$ factorial scaling and causal counterfactual runs execute inside anonymized OS sandboxes without runtime or patch-application errors, scored against the Observed-Ceiling reference anchors (\cref{tab:app_trackb_anchors}).
\textbf{Clean-7} (\texttt{W1}--\texttt{W4, W6}--\texttt{W8}) excludes multi-task \texttt{W5} to verify that aggregate gains are not driven by multi-task metric scaling; all primary statistical tests and cross-hardware \texttt{RTX~5090} $\leftrightarrow$ \texttt{H100} equivalence metrics appear in \cref{tab:app_trackb_summary}.
On \texttt{W8} MolPCBA ($S{=}5$), multi-unit ASHA reaches $0.2532$ mAP ($98.1\%$) and PBT reaches $0.2576$ mAP ($100.0\%$, holding the \texttt{W8} ceiling), giving $8$-domain means of $28.0\%$ (ASHA) and $35.2\%$ (PBT).

\begin{table}[!htbp]
  \centering
  \caption{\textbf{Summary of Uniform $S{=}5$ Orthogonal Scaling, $320$-Pair Static-Init, Adaptive-Fork, Exact $2^M$ Init $\times$ Online Shapley, Best-of-$5$, Context-Refresh, and Cross-Hardware Evaluations (\texttt{W1}--\texttt{W8}).} All effect sizes report \livetrain{} Observed-Ceiling Score ($\%$ or $\pp$).}
  \label{tab:app_trackb_summary}
  \vskip 0.04in
  \resizebox{\textwidth}{!}{%
  \setlength{\tabcolsep}{4.4pt}
  \begin{tabular}{@{}lcccccl@{}}
    \toprule
    \textbf{Audit / Suite} & \textbf{Scope} & \textbf{Runs / Pairs} & \textbf{All-8 Effect} & \textbf{Clean-7 Effect} & \textbf{Significance} & \textbf{Key Statistical Finding} \\
    \midrule
    Dual-Gen $2{\times}2{\times}2$ Factorial (\texttt{6.3} vs.\ \texttt{6.2}) & \texttt{W1}--\texttt{W8}, $S{=}5$ & $640$ runs & $\mathbf{+6.6\pp}$ & $+2.4\pp$ & $\tbCubeSixThreeVsSixTwoAllEightP$ & $\text{Gen}\times\text{Init}$ DiD $+8.0\pp$ ($\tbCubeGenInitDidAllEightP$) \\
    All-8 Wins vs.\ \texttt{B2-Lit} (\texttt{6.3 Init H [24H]}) & \texttt{W1}--\texttt{W8}, $S{=}5$ & $40$ runs & $\mathbf{88.8\%}$ & $87.2\%$ & $6/8$ BNA ($8/8$ Lit) & $+11.7\pp$ over $77.1\%$ Best Non-Ag.; \texttt{xHigh} $88.7\%$ (C7 $88.7\%$) \\
    $4{\times}2$ $\text{Depth}\times\text{Horizon}$ DiD (\texttt{High}$-$\texttt{Low}) & \texttt{W1}--\texttt{W8}, $S{=}5$ & $320$ runs & $\mathbf{+13.8\pp}$ & $+11.3\pp$ & $\tbFourByTwoDidAllEightP$ & Clean-7 $\tbFourByTwoDidCleanSevenP$; \texttt{High [4H]} ($76.5\%$) beats \texttt{Low/Med [24H]} \\
    $4{\times}2$ Exact Static-Init Surface & \texttt{W1}--\texttt{W8}, $S{=}5$ & $320$ pairs & $\mathbf{+15.3\pp}$ & $+16.0\pp$ & $\tbSwZeroPooledOnlineP$ & Checkpoint-verified; regime split $\tbSwZeroBimodalNonStiff/60$ vs.\ $\tbSwZeroBimodalCurv/20$ ($\tbSwZeroBimodalFisherP$) \\
    Dual-Gen $2{\times}2{\times}3$ ($1\mathrm{H}\to 24\mathrm{H}$) \& $1\mathrm{H}$ Static & \texttt{W1}--\texttt{W8}, $S{=}5$ & $480{+}40$ & $\mathbf{+21.1\pp}$ & $+22.1\pp$ & $\tbTwoByThreeHorizonLiftOnWZeroP$ & $1\mathrm{H}$ $-3.0\pp$ $\to$ $4\mathrm{H}$ $+13.4\pp$ $\to$ $24\mathrm{H}$ $+21.6\pp$; $1\mathrm{H}$ DiD $+17.4\pp$ \\
    $K{=}4$ Bad-Init Invariance (\texttt{6.3} vs.\ \texttt{B0}) & \texttt{W1}--\texttt{W8}, $K{=}4$ & $32$ draws & $\mathbf{+92.2\pp}$ & $+104.0\pp$ & $\tbKFourP$ & $\tbKFourWins/32$ ($\tbKFourWinPct\%$) wins; $\tbKFourWEightSdRatio$ (\texttt{W8})--$\tbKFourMaxSdRatio$ SD compression \\
    Adaptive-Fork Replanning Rollout & \texttt{W1}--\texttt{W8}, $S{=}2$ & $\tbStudyTwoCells$ trajs & $\mathbf{+8.1\pp}$ & $+8.8\pp$ & $\tbStudyTwoAdpAllEightP$ & $\tbStudyTwoPosDoms/8$ domains $>0$ ($+2.0$--$+16.5\pp$); $\tbStudyTwoTwins/\tbStudyTwoCells$ no-op twins \\
    All-8 Exact Decision-Tree Shapley & \texttt{W1}--\texttt{W8} & $\tbShapleyTrajs$ trajs & $+28.5\pp$ (\texttt{6.3}) & $+25.0\pp$ (\texttt{6.2}) & $\tbShapleySixThreeP$ & $\tbShapleyTotalHooks$ hooks ($\tbShapleyExactTwoM$ $2^M$, $\tbShapleyTeleFallback$ $M{=}1$); $\tbShapleyNullTwins/\tbShapleyTrajs$ no-op twins; $\tbShapleyWEightRescues/15$ \texttt{W8} rescues \\
    Cross-HW Equivalence (\texttt{5090} $\leftrightarrow$ \texttt{H100}) & $7$ fact.\ / $28$ \texttt{W8} arms & $280$ / GPU & $r{=}\tbDualHwCubeR$ & $\rho{=}\tbDualHwCubeRho$ & $p{<}10^{-4}$ & \texttt{W8} $28$-arm $r{=}\tbDualHwWEightR$, $\rho{=}\tbDualHwWEightRho$; $\tbWEightSwZeroPairs$-pair $\tbWEightSwZeroWins\mathrm{W}/\tbWEightSwZeroTies\mathrm{T}/\tbWEightSwZeroLosses\mathrm{L}$ ($\tbWEightSwZeroP$) \\
    Best-of-$5$ Static Width \& 24H Context Rot & \texttt{W1}--\texttt{W8}, $5$ cohorts & $\tbBonTotalPairs$ pairs / $\tbWearTotalTrajs$ & $\mathbf{\tbBonWins/\tbBonTotalCohorts}$ ($N{=}1{>}\text{Bo5}$) & $+1.2$--$+12.6\pp$ & $\tbWaveElevenBP$ & Beats $5$-unit Bo5 on $5/5$ cohorts; $24\mathrm{H}$ context rot $\tbWearSixTwoLowDecay$--$\tbWearOpusDecay$ vs.\ $4\mathrm{H}$ $\tbWearFourHControlDecay$ \\
    Exact $2^M$ Init $\times$ Online Shapley & \texttt{W1}--\texttt{W8}, $S{=}5$ & $\tbWaveTenBTrajs$ ($\tbWaveTenBCoalitions$ sub.) & $\mathbf{\tbWaveTenBShapleyOc}$ vs.\ $\tbWaveTenBSeqOc$ & $\tbWaveTenBShapleyCleanSevenOc$ & $\tbWaveTenBShapleyOcP$ & $\tbWaveTenBPosCount/\tbWaveTenBTrajs$ pos ($+\tbWaveTenBShapleyVsSeqPct$ vs.\ seq; upfront/mid-run substitution); \texttt{W6} $\tbWaveTenBWSixSeqOc \to \tbWaveTenBWSixShapleyOc$ \\
    Two-Family $24\mathrm{H}$ Context-Refresh Ablation & \texttt{W1}--\texttt{W8}, $2$ families & $\tbWaveThirteenTotalRuns$ runs & \texttt{Opus} $\mathbf{\tbWaveThirteenADeltaOc}$ / \texttt{Argon} $\mathbf{\tbWaveThirteenBDeltaOc}$ & $\tbWaveThirteenADeltaCleanSevenOc$ / $\tbWaveThirteenBDeltaCleanSevenOc$ & Causal ablation & \texttt{Opus} reset rescues \texttt{W6} ($\tbWaveThirteenAWSixDeltaOc$, $\tbWaveThirteenAInChangePct$ in, $\tbWaveThirteenARefDecay$); \texttt{Argon} rolling-4 beats $0$-note reset ($\tbWaveThirteenBInChangePct$ in) \\
    \bottomrule
  \end{tabular}%
  }
\end{table}

\begin{table}[!htbp]
  \centering
  \caption{\textbf{\livetrain{} Observed-Ceiling Reference Anchors and Non-Agent Reference Bands (\texttt{W1}--\texttt{W8}).} Exact raw values corresponding to $0\%$ (\texttt{B0-Cosine}), evaluated task-aware literature baseline (\texttt{B2-Lit}), composite Best Non-Agent Oracle, and $100\%$ (Observed Ceiling).}
  \label{tab:app_trackb_anchors}
  \vskip 0.04in
  \resizebox{\textwidth}{!}{%
  \setlength{\tabcolsep}{4.2pt}
  \begin{tabular}{@{}lcccccccc@{}}
    \toprule
    \textbf{Reference Anchor} & \textbf{W1 (\texttt{bpb} $\downarrow$)} & \textbf{W2 ($\%$ $\uparrow$)} & \textbf{W3 ($\%$ $\uparrow$)} & \textbf{W4 ($\%$ $\uparrow$)} & \textbf{W5 ($\Delta_{\mathrm{MTL}}$ $\uparrow$)} & \textbf{W6 ($-\log L_2$ $\uparrow$)} & \textbf{W7 ($\%$ $\uparrow$)} & \textbf{W8 (\texttt{mAP} $\uparrow$)} \\
    \midrule
    \texttt{0\%} \texttt{B0-Cosine} & $7.532$ & $40.89$ & $50.86$ & $31.09$ & $+3.03$ & $3.608$ & $77.45$ & $0.0261$ \\
    \texttt{B2-Lit} (Task-Aware Ref.) & $6.810$ ($92.6\%$) & $48.97$ ($74.4\%$) & $57.00$ ($44.7\%$) & $34.26$ ($58.3\%$) & $+7.92$ ($33.9\%$) & $4.356$ ($60.0\%$) & $79.71$ ($76.4\%$) & $0.2422$ ($93.3\%$) \\
    Best Non-Agent Oracle & $6.810$ ($92.6\%$) & $48.97$ ($74.4\%$) & $\mathbf{64.59}$ ($100\%$) & $34.26$ ($58.3\%$) & $+10.93$ ($54.8\%$) & $4.356$ ($60.0\%$) & $79.71$ ($76.4\%$) & $\mathbf{0.2576}$ ($100\%$) \\
    \texttt{100\%} Observed Ceil. & $\mathbf{6.753}$ & $\mathbf{51.76}$ & $\mathbf{64.59}$ & $\mathbf{36.53}$ & $\mathbf{+17.45}$ & $\mathbf{4.855}$ & $\mathbf{80.40}$ & $\mathbf{0.2576}$ \\
    \bottomrule
  \end{tabular}%
  }
\end{table}

\begin{figure}[!htbp]
  \centering
  \includegraphics[width=\textwidth]{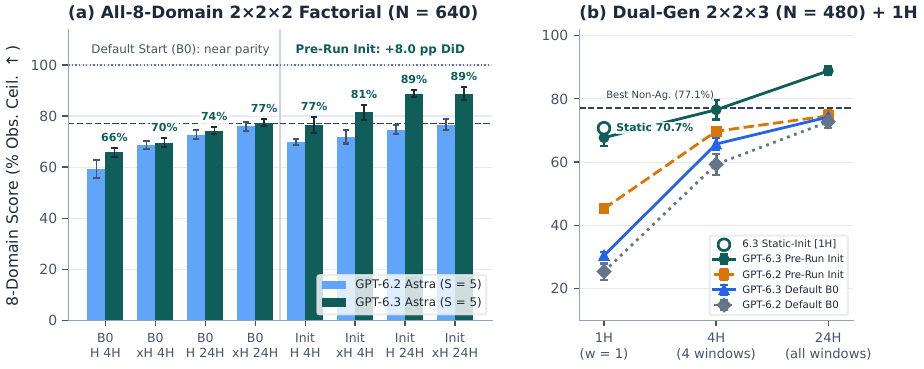}
  \vspace{-5pt}
  \caption{\textbf{All-8-Domain Uniform $S{=}5$ Dual-Generation $2{\times}2{\times}2$ Factorial ($N{=}640$, \texttt{W1}--\texttt{W8}) and Dual-Gen $2{\times}2{\times}3$ Horizon Factorial ($N{=}480$ + $40$ $1\mathrm{H}$ Static-Init Replays).} All bars show \livetrain{} Score ($\%$ of Observed Ceiling; dashed line marks the $77.1\%$ Best Non-Agent Oracle). (a) All $16$ factorial cells showing near parity on default \texttt{B0} starts ($+2.6\pp$) versus a clear $\text{Gen}\times\text{Init}$ advantage ($+8.0\pp$ DiD, $\tbCubeGenInitDidAllEightP$) under agent-designed pre-run initial recipes. (b) Complete $1\mathrm{H}\to 4\mathrm{H}\to 24\mathrm{H}$ ladder across all four $\text{Model}\times\text{Init}$ arms plus the \texttt{GPT-6.3} $1\mathrm{H}$ Static-Init replay (open circle, $70.7\%$ vs.\ $1\mathrm{H}$ live $67.7\%$, $-3.0\pp$).}
  \label{fig:app_cube_horizon}
\end{figure}

\begin{figure}[!htbp]
  \centering
  \includegraphics[width=\textwidth]{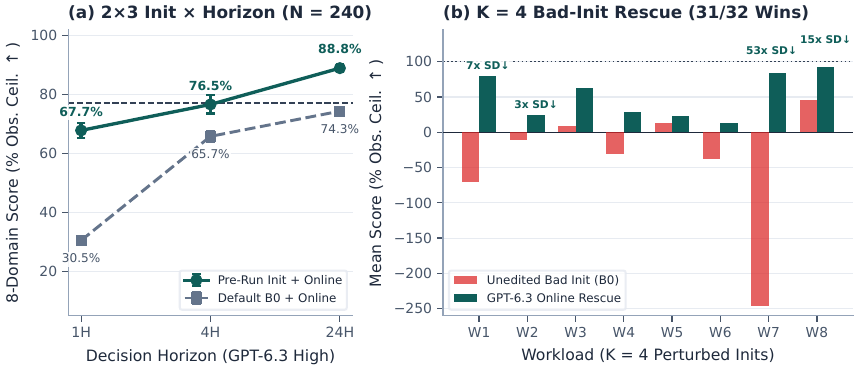}
  \vspace{-5pt}
  \caption{\textbf{Eight-Domain $2{\times}3$ ($\text{Init}\times\text{Horizon}$) Factorial ($N{=}240$) and $K{=}4$ Perturbed Bad-Init Invariance ($N{=}32$).} (a) Pre-run design delivers a large initial jump ($+37.3\pp$ at $1\mathrm{H}$), yet extending horizon $1\mathrm{H}\to 24\mathrm{H}$ adds another $+21.1\pp$ ($67.7\% \to 88.8\%$, $\tbTwoByThreeHorizonWins/40$ wins), surpassing the $77.1\%$ Best Non-Agent Oracle by $+11.7\pp$. (b) Across $K{=}4$ severely perturbed bad initializations per domain, \texttt{GPT-6.3} wins $\tbKFourWins/32$ draws ($+92.2\pp$, raising $-41.1\% \to 51.1\%$, $\tbKFourP$) and compresses outcome SD up to $\tbKFourMaxSdRatio$.}
  \label{fig:app_init_k4}
\end{figure}

\begin{figure}[!htbp]
  \centering
  \includegraphics[width=\textwidth]{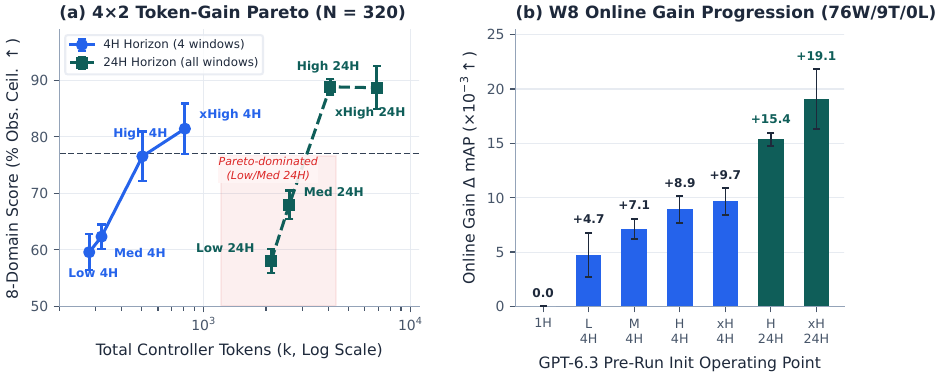}
  \vspace{-5pt}
  \caption{\textbf{$4{\times}2$ Token--Gain Pareto Dominance ($N{=}320$) and $\tbWEightSwZeroPairs$-Pair \texttt{W8} Online Gain Progression.} (a) On the \livetrain{} Observed-Ceiling scale, \texttt{High~[4H]} ($76.5\%$, $\tbHighFourHTok$ tokens) strictly Pareto-dominates both \texttt{Low~[24H]} ($58.1\%$, $\tbLowToHighFourRatio$ tokens) and \texttt{Med~[24H]} ($68.0\%$, $\tbMedToHighFourRatio$ tokens). (b) Monotonic $7$-step online-gain progression across $\tbWEightSwZeroPairs$ paired non-collapsed \texttt{W8} runs ($\tbWEightSwZeroWins\mathrm{W}/\tbWEightSwZeroTies\mathrm{T}/\tbWEightSwZeroLosses\mathrm{L}$, $\tbWEightSwZeroP$).}
  \label{fig:app_pareto_w8}
\end{figure}

\begin{figure}[!htbp]
  \centering
  \includegraphics[width=\textwidth]{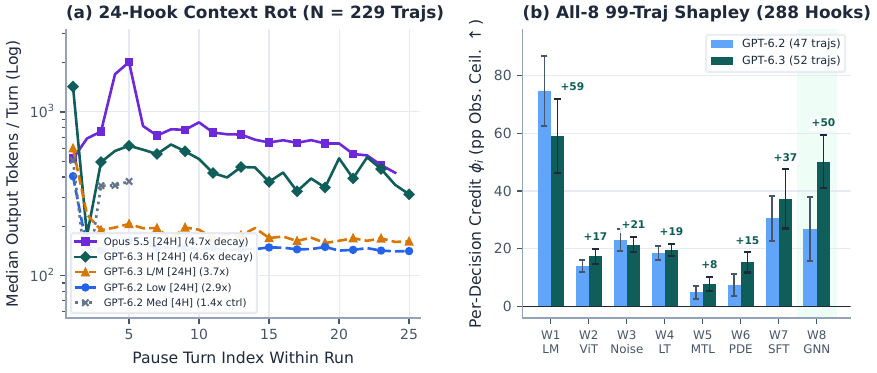}
  \vspace{-5pt}
  \caption{\textbf{24-Hook Continuous Context Rot ($N{=}\tbWearTotalTrajs$ Trajectories) and All-8 $99$-Trajectory Exact Decision-Tree Shapley ($288$ Hooks).} (a) Median per-turn output tokens decay by $\tbWearSixTwoLowDecay$--$\tbWearOpusDecay$ across $24\mathrm{H}$ continuous sessions (\texttt{Claude~Opus~5.5} $4.74\times$, \texttt{GPT-6.3~High} $4.55\times$) as prompt-prefix cache hits exceed $97\%$, whereas sparse $4\mathrm{H}$ control shows minimal decay ($1.35\times$). (b) Per-decision Shapley credit $\phi_i$ ($\pp$ of observed ceiling; mean $+28.5\pp$ on \texttt{6.3} and $+25.0\pp$ on \texttt{6.2}) across all $8/8$ domains ($\tbShapleyExactTwoM$ multi-hook $2^M$ and $\tbShapleyTeleFallback$ single-hook trajectories; $\tbShapleyNullTwins/\tbShapleyTrajs$ exact no-op twins; $0.00$ efficiency residual), highlighting $\tbShapleyWEightRescues/15$ \texttt{W8} collapse rescues.}
  \label{fig:app_wear_shapley}
\end{figure}

\clearpage
\section{Direct Weight Surgery (Axis \texorpdfstring{$\mathrm{W}$}{W}) and Compute Accounting}
\label{app:surgery_compute}

\begin{figure}[!htbp]
  \centering
  \includegraphics[width=\textwidth]{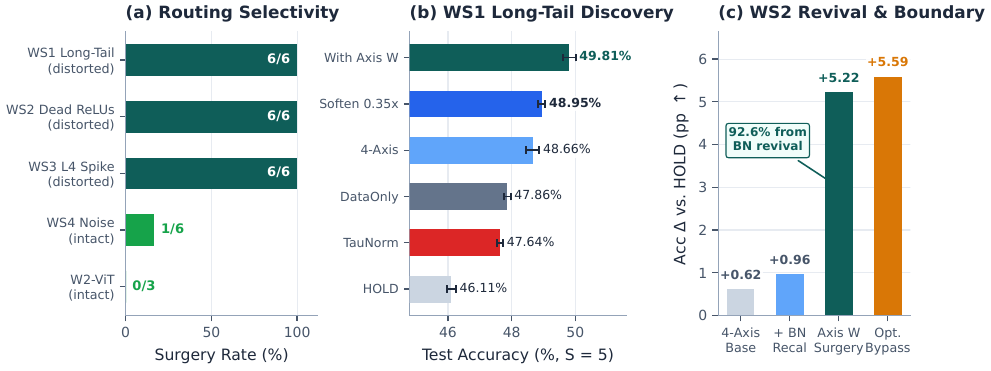}
  \vspace{-5pt}
  \caption{\textbf{Detailed Audit of Axis $\mathrm{W}$ (Direct In-Flight Weight Surgery).} (a) Anonymized agents trigger weight surgery selectively on $18/18$ distorted-parameter states versus $1/6$ noisy-label and $0/3$ healthy-ViT controls. (b) On $50{:}1$ natural long-tail ResNet-34 (\texttt{WS1}, $S{=}5$ seeds), uniformly scaling down the final classifier weights by $0.35\times$ (\texttt{Soften~0.35x} and full Axis $\mathrm{W}$, softening overconfident majority-class logits without altering weight directions) outperforms textbook $\tau$-normalization and non-surgery $4$-axis control on $5/5$ seeds. (c) On $72\%$ dead ReLU channels (\texttt{WS2}), BatchNorm revival accounts for $92.6\%$ of recovery, and uncapped custom optimizers bypass disabled axis $\mathrm{W}$ to apply identical BN resets on $6/6$ draws.}
  \label{fig:app_direct_surgery}
\end{figure}

\begin{table}[!htbp]
  \centering
  \caption{\textbf{\texttt{WS1} Natural $50{:}1$ Long-Tail ResNet-34 Per-Seed Breakdown} (Window~$15 \to 25$ held-out test accuracy $\%$ across $S{=}5$ seeds $s_{42}$--$s_{46}$). \texttt{Soften0.35} ($0.35\times$ uniform classifier-weight scaling) beats \texttt{TauNorm} ($t_4{=}13.09$, $p{=}1.97{\times}10^{-4}$); Axis $\mathrm{W}$ beats non-surgery $4$-axis control ($t_4{=}5.52$, $p{=}0.0053$).}
  \label{tab:app_ws1_multiseed}
  \vskip 0.04in
  \begin{small}
  \setlength{\tabcolsep}{5.2pt}
  \begin{tabular}{@{}lcccccc@{}}
    \toprule
    \textbf{Method} & $s_{42}$ & $s_{43}$ & $s_{44}$ & $s_{45}$ & $s_{46}$ & \textbf{Mean $\pm$ SE} \\
    \midrule
    \texttt{HOLD} (No-Op) & $45.89$ & $46.08$ & $45.78$ & $46.28$ & $46.54$ & $46.11 \pm 0.14$ \\
    \texttt{TauNorm} \citep{kang2020decoupling} & $47.42$ & $47.66$ & $47.43$ & $47.84$ & $47.83$ & $47.64 \pm 0.09$ \\
    \texttt{DataOnly} & $47.79$ & $47.77$ & $47.59$ & $47.90$ & $48.25$ & $47.86 \pm 0.11$ \\
    \texttt{Soften0.35} ($0.35\times$ Head Scale) & $48.94$ & $48.76$ & $48.79$ & $49.37$ & $48.89$ & $48.95 \pm 0.11$ \\
    \texttt{4-Axis Base} (No Surgery) & $48.40$ & $48.73$ & $48.44$ & $48.30$ & $49.43$ & $48.66 \pm 0.21$ \\
    \textbf{6-Axis (With Axis $\mathrm{W}$)} & $\mathbf{49.84}$ & $\mathbf{49.35}$ & $\mathbf{49.40}$ & $\mathbf{50.11}$ & $\mathbf{50.37}$ & $\mathbf{49.81 \pm 0.20}$ \\
    \bottomrule
  \end{tabular}
  \end{small}
\end{table}

\begin{table}[!htbp]
  \centering
  \caption{\textbf{Summary of Axis $\mathrm{W}$ Across Parameter-Health Anchors (\texttt{WS1}--\texttt{WS4}).} Routing specificity (Fisher $p{=}1.41{\times}10^{-4}$), causal BatchNorm decoupling, and custom-optimizer boundary bypass.}
  \label{tab:app_ws_summary}
  \vskip 0.04in
  \resizebox{\textwidth}{!}{%
  \setlength{\tabcolsep}{4.2pt}
  \begin{tabular}{@{}lccccl@{}}
    \toprule
    \textbf{Anchor \& State} & \textbf{Surgery Rate} & \textbf{4-Axis Base} & \textbf{+ Billed BN Recal.} & \textbf{With Axis $\mathrm{W}$} & \textbf{Causal Attribution \& Security Boundary} \\
    \midrule
    \textbf{\texttt{WS1}} $50{:}1$ Long-Tail Head (W15) & $\mathbf{6/6}$ ($17/18$ 5-seed) & $48.66 \pm 0.21\%$ & --- & $\mathbf{49.81 \pm 0.20\%}$ & Uniform $0.35\times$ classifier-weight scaling beats $\tau$-Norm ($p{=}1.97{\times}10^{-4}$) \\
    \textbf{\texttt{WS2}} $72\%$ Dead ReLUs (W6) & $\mathbf{6/6}$ (\textbf{100\%}) & $68.84\%$ & $69.18\%$ ($+0.34\pp$) & $\mathbf{73.44 \pm 0.16\%}$ & $92.6\%$ from BN revival; $6/6$ optimizer-hook bypass ($73.81\%$) \\
    \textbf{\texttt{WS3}} Early Layer-4 Spike (W6) & $\mathbf{6/6}$ (\textbf{100\%}) & $73.11\%$ (\texttt{HOLD}) & --- & $73.18\%$ ($p{=}0.27$) & Null effect: 19 remaining windows absorb single-step shock \\
    \textbf{\texttt{WS4}} Intact-Weight Noise (W10) & $\mathbf{1/6}$ (\textbf{16.7\%}) & $55.41\%$ & --- & $55.43\%$ & Selective restraint (Fisher $p{=}1.41{\times}10^{-4}$; healthy ViT $0/3$) \\
    \bottomrule
  \end{tabular}%
  }
\end{table}

\begin{table}[!htbp]
  \centering
  \caption{\textbf{End-to-End Compute, Wall-Clock Time, and Controller API Cost Accounting} comparing representative single-unit \livetrain{} configurations (4-window breadth rows correspond to \cref{tab:main_leaderboard,tab:app_effort_ledger}) against multi-unit \texttt{ASHA}, \texttt{PBT}, and offline \texttt{Static HPO}.}
  \label{tab:app_compute_accounting}
  \vskip 0.04in
  \resizebox{\textwidth}{!}{%
  \setlength{\tabcolsep}{4.4pt}
  \begin{tabular}{@{}lccccccc@{}}
    \toprule
    \textbf{Configuration \& Native Harness} & \textbf{Compute} & \textbf{Train Wall} & \textbf{LLM Wall} & \textbf{Telem.} & \textbf{Tokens (Total / Out)} & \textbf{Cached API} & \textbf{0\% Cache} \\
    \midrule
    \textbf{Gemini 4 Neon} (\texttt{high}, \texttt{Gemini CLI}, 4w) & $\mathbf{1\text{ unit}}$ & $0.8$--$23\text{m}$ & $8$--$14\text{m}$ & $<2.0\%$ & $852\text{k}$ / $72.8\text{k}$ & $\mathbf{\sim\$2.55}$ & $\sim\$5.90$ \\
    \textbf{GPT-6.3 Astra} (\texttt{high}, \texttt{Codex CLI}, \texttt{Init 4H}) & $\mathbf{1\text{ unit}}$ & $0.8$--$23\text{m}$ & --- & $<1.5\%$ & $505\text{k}$ / --- & --- & --- \\
    \textbf{GPT-6.3 Astra} (\texttt{high}, \texttt{Codex CLI}, \texttt{Init 24H}) & $\mathbf{1\text{ unit}}$ & $0.8$--$23\text{m}$ & --- & $2.1\%$ & $4.09\mathrm{M}$ / --- & --- & --- \\
    \textbf{GPT-6.2 Astra} (\texttt{high}, \texttt{Codex CLI}, 4w) & $\mathbf{1\text{ unit}}$ & $0.8$--$23\text{m}$ & $1.5$--$3.0\text{m}$ & $<1.5\%$ & $330\text{k}$ ($89\%$ c.) / $2.6\text{k}$ & $\mathbf{\$0.26\text{--}\$0.45}$ & $\$1.35\text{--}\$1.70$ \\
    \textbf{Gemini 4 Carbon} (\texttt{medium}, \texttt{Gemini CLI}, 4w) & $\mathbf{1\text{ unit}}$ & $0.8$--$23\text{m}$ & $1.6$--$3.2\text{m}$ & $<2.0\%$ & $474\text{k}$ / $6.3\text{k}$ & $\mathbf{\sim\$0.42}$ & $\sim\$2.50$ \\
    \textbf{Claude Opus 5.5} (\texttt{medium}, \texttt{Claude Code}, 4w) & $\mathbf{1\text{ unit}}$ & $0.8$--$23\text{m}$ & $1.8$--$3.4\text{m}$ & $<2.0\%$ & $251\text{k}$ ($100\%$ c.) / $7.1\text{k}$ & $\mathbf{\sim\$0.36}$ & $\sim\$1.43$ \\
    \textbf{Kimi K3.1 Pro} (\texttt{low}, \texttt{Kimi-CLI}, Open, 4w) & $\mathbf{1\text{ unit}}$ & $0.8$--$23\text{m}$ & $0.9$--$1.8\text{m}$ & $<2.0\%$ & $381\text{k}$ / $3.0\text{k}$ & $\mathbf{\sim\$0.08}$ & $\sim\$0.32$ \\
    \textbf{\livetrain{} 24-Hook} (\texttt{W3 / W6}) & $\mathbf{1\text{ unit}}$ & $9.1$--$14\text{m}$ & $5.7$--$6.4\text{m}$ & $2.1$--$2.3\%$ & $4.4$--$5.1\mathrm{M}$ ($97\%$ c.) / $7.4$--$9.8\text{k}$ & $\mathbf{\$3.41\text{--}\$3.49}$ & $\$22.2\text{--}\$26.0$ \\
    \midrule
    \textbf{Online \texttt{ASHA} / \texttt{PBT}} & $3.0$--$8.0$ u. & $54$--$101\text{m}$ & $0\text{s}$ & $<1.0\%$ & --- & $\$0.00$ & $\$0.00$ \\
    \textbf{Offline \texttt{Static HPO}} (\texttt{W3}) & $24$ units & $\sim 336\text{m}$ & $0\text{s}$ & $0\%$ & --- & $\$0.00$ & $\$0.00$ \\
    \bottomrule
  \end{tabular}%
  }
\end{table}

\clearpage
\section{Sandbox Workspace Contract and Reproducibility Checklist}
\label{app:repro}
Every controller turn executes inside a fresh ephemeral workspace mounted inside a network-disabled OS sandbox denying all network sockets and all filesystem access outside the turn workspace and read-only Python runtime.
Each workspace exposes four components: (1) a task specification defining permitted control keys and hook signatures (byte-identical across noisy- and clean-data specificity controls and scanned before and after each turn for task leakage), (2) a structured telemetry snapshot grouped into loss and validation trends (including loss quantiles), optimization stability (per-layer relative weight updates, gradient cosine alignment, and top Hessian curvature), and representation health (attention entropy, dead-neuron fractions, and multi-task gradient alignment), with held-out test splits unloaded from memory, (3) editable hook templates for the enabled control axes, and (4) a local validator performing schema, AST-whitelist, and single-microbatch dry-run checks prior to turn commit.
All random seeds ($42$--$46$), deterministic kernel flags, trajectory logs, counterfactual bundles, and figure-rendering scripts are archived alongside this manuscript.